\PassOptionsToPackage{bookmarks=false}{hyperref}
\documentclass[9pt,twocolumn,twoside]{pnas-new}
\setboolean{displaywatermark}{false} 
\makeatletter
\def\PNAS@mk@linecount{\savebox{\PNAS@linecount@bx}[4em][t]{\parbox[t]{4em}{}}}
\def\PNAS@mk@linecountsecpage{\savebox{\PNAS@linecount@bxsecpage}[4em][t]{\parbox[t]{4em}{}}}
\makeatother
\templatetype{pnasresearcharticle}

\usepackage{amsthm,mathtools}
\usepackage{bm,bbm}
\usepackage{subcaption}
\usepackage{booktabs,array}
\usepackage{algorithm,algpseudocode} 

\newcommand{\R}{\mathbb{R}}
\newcommand{\N}{\mathcal{N}}
\newcommand{\E}{\mathbb{E}}

\newcommand{\cU}{\mathcal{U}}
\newcommand{\eps}{\varepsilon}

\newcommand{\sign}{\operatorname{sign}}

\theoremstyle{plain}
\newtheorem{theorem}{Theorem}[section]
\newtheorem{proposition}[theorem]{Proposition}
\newtheorem{lemma}[theorem]{Lemma}
\newtheorem{corollary}[theorem]{Corollary}
\theoremstyle{definition}
\newtheorem{remark}[theorem]{Remark}
\newtheorem{assumption}[theorem]{Assumption}

\title{Inference-time noise as a control axis for frozen diffusion models}

\author[a]{Hamidreza Behjoo}
\author[a,b,c,d,1]{Yang Zhang}
\affil[a]{Center for AI and Computational Biology, Institute of Systems Medicine, Chinese Academy of Medical Sciences, 215123, China}
\affil[b]{Department of Computer Science, School of Computing, National University of Singapore, 117417, Singapore}
\affil[c]{Department of Biochemistry, Yong Loo Lin School of Medicine, National University of Singapore, 117596, Singapore}
\affil[d]{Cancer Science Institute of Singapore, National University of Singapore, 117599, Singapore}

\leadauthor{Behjoo}

\significancestatement{Diffusion models generate images, molecules, and protein
	structures, yet the randomness they use while generating is set by convention
	rather than design. We show that this randomness is a control dial that can be
	tuned without retraining, and, for a model that can be solved exactly, the theory
	predicts when to increase it and when to decrease it. For proteins, whose function
	often depends on switching between shapes, this shifts which conformations a model
	produces and brings generated ensembles closer to reference molecular simulations.
	Because the change acts on the sampler rather than the network, it offers a
	principled way to get more from the many powerful generative models already
	trained.}

\authorcontributions{}
\authordeclaration{The authors declare no competing interest.}
\correspondingauthor{\textsuperscript{1}To whom correspondence should be addressed. E-mail: zhang@nus.edu.sg}


\begin{abstract}
	Generative diffusion models synthesize samples by progressively removing noise,
	yet the amount of noise injected at each step is fixed by convention rather than
	chosen for the task. We show that this noise amplitude is a control variable:
	with the trained network frozen, changing it---and compensating the drift so that
	an exact model would be unaffected---reshapes the generated ensemble without
	retraining. An optimal-control formulation yields a solvable Gaussian model in
	which the optimal correction acts late in generation, is directed by the model's
	variance error, and vanishes when the model is exact. The resulting two-parameter
	controller is a two-line change to standard DDPM samplers. In the protein
	structure model Boltz-2, opposite noise settings shift up to 23\% of generated
	structures between the open and closed conformations of two-state proteins, with
	the direction reversing on a fold-switching protein; controls matched on which
	steps are modified attribute the shifts to noise injection itself. A late-noise
	window selected on one peptide transfers to four further fast-folding proteins
	and, with a reference-informed per-system gain, reduces divergence from
	molecular-dynamics reference ensembles by 10--31\%. On a latent-diffusion model of
	disordered proteins, strong gains compact ensembles, improving small-angle
	X-ray-scattering agreement for over-expanded ensembles and degrading it for
	already-compact ones, with no median change detected at any gain. Inference-time
	noise is thus a tunable, theory-guided control axis of frozen generative models.
\end{abstract}

\begin{document}
\addtocontents{toc}{\protect\setcounter{tocdepth}{-10}}

\maketitle
\ifthenelse{\boolean{shortarticle}}{\ifthenelse{\boolean{singlecolumn}}{\abscontentformatted}{\abscontent}}{}

\section{Introduction}

\dropcap{D}iffusion models are the dominant paradigm for generative modeling, producing high-fidelity images, audio, molecular structures, and protein conformations \cite{ho2020denoising,song2021scorebased}. Their success rests on a forward noising process and a learned score network that guides reverse-time denoising. One component, however, is almost never trained: the inference-time noise schedule. It is chosen by heuristic---the variance-preserving (VP) schedule, the variance-exploding (VE) schedule, or minor variants. Even recent sampler improvements such as DDIM \cite{song2021denoising}, stochastic churn \cite{karras2022elucidating}, and restart sampling \cite{xu2023restart} treat the diffusion coefficient as a discretization artifact, not as a control variable to be optimized.

This raises a natural question: Can the inference-time noise schedule itself be optimized? A suboptimal schedule can collapse the diversity of visual styles in text-to-image generation, trap the sampler in a single conformational basin in molecular dynamics, or block the discovery of biologically relevant alternative states in protein structure prediction.

Existing inference-time interventions modify the drift of the reverse process. Classifier guidance \cite{dhariwal2021diffusion}, classifier-free guidance \cite{ho2022classifierfree}, and reward-guided methods \cite{bansal2024universal,ye2024tfg} steer trajectories by adding auxiliary gradients to the score. In the protein domain, ConforMix \cite{richman2025unlocking}, ConforNets \cite{confornets2026}, and \cite{maddipatla2026inference} bias structure predictors toward target states or ensemble likelihoods. With the exception of ConforNets, which act on latent representations, all of these approaches modify the drift; none of these guidance methods addresses the diffusion coefficient as an independent control variable.

The equivalence class of marginal-preserving reverse SDEs contains a diffusion-coefficient axis: DDIM \cite{song2021denoising} spans the deterministic probability-flow ODE and stochastic DDPM and supplies an exact finite-step non-Markovian update, recovering posterior-variance DDPM at $\sigma_t^2=\tilde\beta_t$. Our two-line rule is instead a first-order Euler realization of the compensated SDE, with no arbitrary-noise finite-step equivalence claim (SI Appendix, \ref{app:ddpm}). Stochastic churn \cite{karras2022elucidating} and Restart sampling \cite{xu2023restart} likewise modify inference-time stochasticity for error correction. These methods leave it a heuristic or error-driven device; we formulate it as an optimal-control variable for a frozen score.

Optimal control viewpoints on diffusion modeling have so far targeted training time design or drift learning \cite{berner2022optimal}. Kong et al.\ \cite{kong2026noise} derived closed-form noise schedules minimizing a sampling error bound, but this is an offline noise-schedule design fixed before a sampling run. Closest to our setting is \cite{anita2025nonlocal}, which also treats diffusion as a control degree of freedom, yet differs in the control structure (state-dependent diffusion with linear reward), the objective, the model class, and the deliverable. We make three explicitly separated contributions:

\paragraph{Theory.} We formulate inference-time noise scheduling as a Wasserstein optimal-control problem within a marginal-preserving family of reverse SDEs, with the pretrained score held frozen, and derive formal forward--backward Pontryagin maximum-principle conditions for a general differentiable terminal reward. The exact-score limit makes the control inactive; with an imperfect frozen score, the diffusion coefficient becomes an active control axis.

\paragraph{Computation and structure.} For the single-Gaussian mismatch model, we prove contraction of the fixed-point map above an explicit large-$\lambda$ threshold. We extend the conclusion conditionally to Gaussian mixtures under explicit structural hypotheses, and implement a cross-fitted particle approximation to the fixed point. Gaussian sign and envelope calculations motivate a reduced gain--window controller, implemented by a two-line change to standard DDPM samplers and by a sampler-specific noise-only port for other sampling schemes (SI Appendix, \ref{app:ddpm}).

\paragraph{Empirical scope.} The protein experiments use the reduced ansatz,
not the validated particle solver, and are task-specific: 10--31\% lower
divergence from held-out molecular-dynamics ensembles with reference-informed
gains \cite{arts2023two}, Boltz-2 occupancy redistribution among stock-observed
basins \cite{passaro2025boltz2}, and STARLING ensemble-size control whose
per-protein SAXS responses change sign with the stock size bias while no median
change is detected at any gain \cite{novak2025starling}.

 \section{Results}\label{sec:results}
    
    We first develop the methodological framework: the inference-time diffusion coefficient as a control variable, the marginal-preservation property that defines its exact-score limit, and the optimal-control analysis of when and in which direction noise should be modified. We then validate the computation synthetically and evaluate the resulting reduced controller in distinct protein tasks. Formal theorem statements, assumptions, and all proofs are deferred to the SI Appendix; implementation details and pseudocode are in Materials and Methods.
    
\subsection{A family of noise-controlled reverse processes}
    
    Consider the forward noising process
    \[
    dX_t = f(X_t,t)\,dt + g(t)\,dW_t,\qquad t\in[0,T],
    \]
    and its time-reversal under the exact score $s(x,t)=\nabla\log p_t(x)$. There exists a family of reverse SDEs indexed by a diffusion coefficient $\nu(t)$ that all preserve the forward marginals. For state independent scalar diffusion, the modified reverse SDE is
    \begin{equation}\label{eq:controlled_sde}
    \begin{aligned}
        dY_t ={}& \Bigl(f(Y_t,t) - \frac{g(t)^2+\nu(t)^2}{2}\,s(Y_t,t)\Bigr)dt 
        &+ \nu(t)\,d\bar{W}_t,
    \end{aligned}
    \end{equation}
    with time running backward from $T$ to $0$. The standard reverse SDE is $\nu = g$; the probability flow ODE is $\nu = 0$. When the score is frozen to a pretrained network $s_\theta$, varying $\nu(t)$ actively drives the dynamics and the $-\frac{\nu(t)^2}{2}s_\theta$ ensures the process remains tied to the learned landscape.
    
    Compensating the drift in this way makes the diffusion coefficient \emph{marginal-preserving in the exact-score limit}: whenever the score is exact, the modified reverse SDE \eqref{eq:controlled_sde} generates exactly the same family of marginals $\{p_t\}_{t\in[0,T]}$ as the standard reverse SDE, for any choice of $\nu(t)$ (formal statement and proof in SI Appendix, Theorem~\ref{thm:equivalent_sde}). Different stochastic dynamics preserve the same marginals in the exact-score limit; it is only with a frozen, imperfect score that varying $\nu$ actively reshapes the generated ensemble.
    
    \paragraph{Discrete implementation.}
    Discretizing \eqref{eq:controlled_sde} in the DDPM noise-prediction parameterization changes exactly two quantities in the standard reverse update \cite{ho2020denoising,song2021scorebased}: the score coefficient, $\beta_t\to\beta_t+(\nu_t^2-g_t^2)/2$, with $g_t^2$ the stock injected variance---reducing to $(\beta_t+\nu_t^2)/2$ for the continuous-time reference choice $g_t^2=\beta_t$---and the injected noise standard deviation, which becomes $\nu_t$ (SI Appendix, \ref{app:ddpm}). The network, the schedule grid, and all other sampler components are left untouched.
    
    \subsection{A terminal-reward control formulation}
    
    We treat $\nu(t)$ as a control and maximize a terminal reward functional $F(\rho_0^\nu)$ of the generated ensemble, penalizing deviations from the reference:
    \begin{equation}\label{eq:objective}
        J[\nu] = F(\rho_0^\nu) - \lambda\int_0^T R(\nu(t))\,dt, \qquad R(\nu)=\frac{1}{2}\frac{(\nu^2-g^2)^2}{g^2}.
    \end{equation}
    The control ranges over the admissible set $\cU:=\{\nu:[0,T]\to[\nu_{\min},\nu_{\max}]\  \}$. The state $\rho_t^\nu$ evolves by the controlled Fokker--Planck equation
    \begin{equation}\label{eq:fpe}
        \partial_t\rho_t = -\nabla\cdot(b_\nu \rho_t) - \frac{\nu(t)^2}{2}\Delta\rho_t, \qquad b_\nu = f - \frac{g^2+\nu^2}{2}s_\theta,
    \end{equation}
    with terminal condition $\rho_T = p_{\rm prior}$.
    
    The framework applies to any differentiable terminal reward $F:\mathcal{P}_2(\R^d)\to\R$. In this paper we focus on the Shannon entropy
    \begin{equation}\label{eq:entropy_reward}
        F(\rho) = \mathrm{H}(\rho) = -\int_{\R^d} \rho(x)\log\rho(x)\,dx,
    \end{equation}
    which measures ensemble diversity and is the natural objective for mitigating mode collapse. The PMP derivation below holds for general $F$. The formulation is an instance of mean-field control on $\mathcal{P}_2(\R^d)$, complementary to Schr\"odinger-bridge accounts of generative modeling \cite{chen2021stochastic,leonard2014survey}, which optimize the drift and endpoint coupling rather than the diffusion coefficient of a frozen model.
    
    \paragraph{Wasserstein PMP.} Lifting the finite-dimensional PMP to $\mathcal{P}_2(\R^d)$, we introduce a costate $\psi_t$ paired with the state via the $L^2(dx)$ inner product. The Hamiltonian is
    \begin{equation}\label{eq:hamiltonian}
        \mathcal{H}(\rho,\psi,\nu) = -\int_{\R^d} \psi\,\mathcal{A}_\nu[\rho]\,dx - \lambda R(\nu),
    \end{equation}
    where $\mathcal{A}_\nu[\rho]$ is the right-hand side of \eqref{eq:fpe}. The overall minus sign relative to the forward-time convention reflects the reverse-time direction: the costate transports terminal information from $t=0$ backward to $t=T$. With $u:=\nu^2$ as the control, integration by parts shows that $\mathcal{H}$ is strictly concave in $u$ ($\partial^2\mathcal{H}/\partial u^2=-\lambda/g^2<0$), so pointwise maximization yields the stationarity condition below (the backward-Kolmogorov form and the full derivation are given in SI Appendix, \ref{app:pmp}). The first-order optimality conditions are:

    \paragraph{State.} $\partial_t\rho_t^* = \mathcal{A}_{\nu^*}[\rho_t^*]$, $\rho_T^*=p_{\rm prior}$.

    \paragraph{Costate.} $\partial_t\psi_t^* + b_{\nu^*}\!\cdot\!\nabla\psi_t^* - \frac{\nu^{*2}}{2}\Delta\psi_t^* = 0$, with terminal condition $\psi_0^* = \frac{\delta F}{\delta\rho}(\rho_0^*)$.
    
    \paragraph{Stationarity.} Pointwise maximization of $\mathcal{H}$ over $u=\nu^2$ gives
    \begin{equation}\label{eq:stationarity}
        \nu^*(t)^2 = \Pi_{[\nu_{\min}^2,\nu_{\max}^2]}\Bigl[g(t)^2 + \frac{g(t)^2}{2\lambda}\,S_{\nu^*}(t)\Bigr],
    \end{equation}
    where $\Pi$ denotes projection onto the admissible interval and
    \begin{equation}\label{eq:kernel}
        S_\nu(t) := \int_{\R^d} \nabla\psi_t^\nu(x)\cdot\bigl(s_\theta(x,t)-\nabla\log\rho_t^\nu(x)\bigr)\,\rho_t^\nu(x)\,dx
    \end{equation}
    is the entropy sensitivity kernel.
    
    Together, the state, costate, and stationarity equations form the first-order optimality system of the control problem: for any differentiable terminal reward $F$, an optimal triple $(\rho^*,\psi^*,\nu^*)$ must satisfy them, and for the quadratic penalty the stationarity condition reduces to \eqref{eq:stationarity}, a fixed-point equation through the $\nu$-dependence of the kernel (formal statement and derivation in SI Appendix, Proposition~\ref{prop:pmp}). This is where the theory becomes predictive: the kernel $S_\nu$ measures how sensitively the terminal ensemble responds to a local change of noise, and its sign dictates whether noise should be added or withdrawn. Notably, the stationarity formula \eqref{eq:stationarity} is recovered without any optimal-control machinery by linearizing the controlled Fokker--Planck equation around the controlled trajectory $\rho_t^\nu$ (SI Appendix, \ref{app:fp}): two independent derivations---Wasserstein PMP and controlled-state linearization---produce the same optimality condition, a mutual consistency check.
    
 For the entropy reward \eqref{eq:entropy_reward}, the terminal condition becomes $\psi_0^* = -(1+\log\rho_0^*)$, and the kernel is evaluated by Monte Carlo on controlled trajectories.

\subsection{Solvable analysis and a theory-guided reduced controller}\label{sec:theory}\label{sec:structural}

    The stationarity condition defines a map $\mathcal{T}$ on the admissible set $\cU$ by
    \begin{equation}\label{eq:fixed_point_map}
        \mathcal{T}[\nu](t)^2 = \Pi_{[\nu_{\min}^2,\nu_{\max}^2]}\Bigl[g(t)^2 + \frac{g(t)^2}{2\lambda}\,S_\nu(t)\Bigr].
    \end{equation}
    A fixed point $\nu^*=\mathcal{T}[\nu^*]$ satisfies the first-order optimality system; since the projection is $1$-Lipschitz it does not affect the contraction analysis. The map has a trivial exact-score fixed point: if $s_\theta=\nabla\log p_t$, then $S_\nu = 0$ and $\mathcal{T}[\nu]= g$. For nontrivial mismatch we ask when $\mathcal{T}$ is a contraction. These conditions are necessary first-order conditions. 

    \paragraph{Convergence in exactly solvable models.} For a single Gaussian data distribution and a frozen score with isotropic variance mismatch $\delta(t)$, the controlled density remains Gaussian, the costate remains quadratic, and every object in the fixed-point map is explicit: whenever the penalty $\lambda$ exceeds an explicit threshold, the map $\mathcal{T}$ provably leaves a ball around $\nu=g$ in $\cU$ invariant and is a contraction on it, with constant $\kappa=O(1/\lambda)$ (formal statement and proof in SI Appendix, Theorem~\ref{thm:gaussian}). The same conclusion holds for $K$-component Gaussian mixtures with per-mode mismatched variances $V_{k,t}=\Sigma_t^2+\delta_k(t)$ only under the per-mode frozen-score model and explicit regularity hypotheses (H1)--(H4) on the drift and the controlled density---of which (H3), uniform Hessian and third-derivative bounds, is at present expected but open. Under those hypotheses the kernel is Lipschitz in the schedule, $\|S_{\nu_1}-S_{\nu_2}\|_{L^2([0,T])}\le C_{\rm kernel}\|\nu_1-\nu_2\|_{L^2([0,T])}$, with $C_{\rm kernel}$ independent of the number of modes and their separation, so $\mathcal{T}$ is a contraction for $\lambda$ above an explicit threshold (SI Appendix, Theorem~\ref{thm:kgmm}). The hypotheses are stated, discussed in SI Appendix, \ref{app:energy}.

    \paragraph{Particle approximation.} We approximate the map $\nu\mapsto\mathcal{T}[\nu]$ without forming an explicit density in the ambient space: simulate the controlled SDE under the current schedule, fit an auxiliary score to the particle cloud, regress the costate backward in time, evaluate the entropy-sensitivity kernel by Monte Carlo on controlled trajectories, and update the schedule by the stationarity rule. Two-fold cross-fitting---fitting the auxiliary density and costate regressor on half the particles, evaluating the kernel on the other half, and averaging the two fold orientations---removes the leading same-particle evaluation bias without additional forward simulations. In all reported synthetic experiments the iteration converges within twenty steps, consistent with the predicted geometric rate $\kappa=O(1/\lambda)$. Pseudocode is given in SI Appendix, Algorithm~\ref{alg:particle}; convergence diagnostics and validation against exact solutions are reported in SI Appendix, \ref{app:k1validation} and~\ref{app:dimensions}.

   \paragraph{Gaussian sign and late-reverse envelope.} At the reference control $\nu=g$, the Gaussian benchmark with variance mismatch $\delta(t)$ gives
   \begin{equation}\label{eq:gaussian_kernel}
   	S_g(t) = -\,\frac{d\,m(t)^2\sigma_0^2\,\delta(t)}{\Sigma_t^4\,(1-\delta(t))} + O(\|\delta\|_\infty^2).
   \end{equation}
   For an \emph{over-diffuse} score ($\delta>0$), the kernel is negative and the correction \emph{damps} below $g$; for an \emph{over-sharp} score ($\delta<0$, the trained-network regime at low noise), it is positive and \emph{boosts} the noise. The leading envelope is $m(t)^2\sigma_0^2/\Sigma_t^4$. In the validated $\sigma_0=1$ testbed, $\Sigma_t^2=1$ and the envelope reduces to $m(t)^2$, consistent with the observed late-reverse localization; for $\sigma_0>1$ the $\Sigma_t^{-4}$ factor suppresses the low-$t$ endpoint,
  and beyond $\sigma_0^2=2$ the envelope peak relocates to interior reverse time, so within VP late-reverse localization holds exactly for $\sigma_0^2\le 2$---the regime standard data normalization enforces with a factor-two margin. For variance-exploding (VE) samplers the envelope  is monotone decreasing for every $\sigma_0$, so localization there is unconditional.

   \paragraph{Mixture scope and effective sign.}\label{sec:observations} 
   With per-mode mismatches $\delta_k(t)$ in a $K$-component Gaussian mixture
   with mode weights $\pi_k$, the first-order kernel responds to the
   responsibility-weighted mean $\bar\delta(t)=\sum_k \pi_k\delta_k(t)$ (SI
   Appendix, \ref{app:weighted-mean}). The weights are the true masses because
   the kernel is an expectation over generated trajectories; the surrogate
   weights $\pi_k'$ enter only through the frozen score's responsibilities. The
   expansion is joint and first order in $\{\delta_k\}$ and the weight error
   $\pi'-\pi$; a badly misweighted surrogate lies outside this regime and calls
   for the particle fixed-point computation. With mixed-sign $\delta_k$ the
   kernel can change sign along $t$, and a scalar schedule reads only
   $\bar\delta$ --- motivating state-dependent extensions.
   
   Because the kernel is evaluated against the controlled law, collapsed modes
   contribute negligibly and $\bar\delta$ runs over surviving basins. Within-mode
   variance reduction gives a negative effective mismatch and selects a global
   boost; pure mode loss with correct surviving variances produces no variance
   signal, so no schedule direction is selected. The response sign is therefore a property
   of the frozen model's error structure, not of the gain. These calculations
   make no complexity-scaling claim: more modes or higher barriers need not
   enlarge the kernel or the benefit.

\paragraph{Reduced gain--window controller.} The Gaussian envelope motivates a late window, and the sign law motivates the direction of the correction. We additionally approximate the correction by a constant gain within that window; neither a single-sign mismatch nor the envelope implies that the exact correction has constant magnitude. The resulting practical ansatz is
\begin{equation}\label{eq:piecewise}
        \nu(t) = \begin{cases}
            \alpha\,g(t) & \text{if } t\in[0,t_w],\\
            g(t) & \text{otherwise},
        \end{cases}
    \end{equation}
with gain $\alpha>0$ and window $t_w$: $\alpha>1$ (boost) is the indicated correction for an over-sharp score ($\bar\delta<0$) and $\alpha<1$ (damping) for an over-diffuse one ($\bar\delta>0$). Optimality in this work refers to the full fixed-point solution $\nu^*$ of the control problem; the reduced controller is a theory-guided practical approximation.

\subsection{Synthetic validation of the fixed-point solver}
\label{sec:synthetic}

Exact Gaussian calculations provide ground truth for the one-component kernel and fixed-point map. The $K=8$ experiments below instead evaluate the approximate cross-fitted particle computation in dimension $d=128$; they are not exact solutions of the mixture control problem. Three predictions are at stake: the fixed-point iteration converges at the predicted geometric rate, the computed schedule has the predicted sign structure and late-reverse localization, and the contraction constant does not grow with the number of modes $K$. Lower-dimensional replicates ($d=32,64$) collapse onto the same curves after the natural rescaling and are reported together with the separate exact one-component validation in SI Appendix, \ref{app:k1validation} and~\ref{app:dimensions}.

    \paragraph{Testbed.}
The data law is $p_0=\sum_{k=1}^{8}\pi_k\mathcal N(\mu_k,\sigma_0^2 I_d)$ with $d=128$, $\sigma_0=1$, weights $$\pi=(0.20,0.20,0.15,0.15,0.10,0.10,0.07,0.03)$$ (including a rare mode of mass $0.03$), and centers $\mu_k$ drawn once uniformly from $[-4,4]^d$. The forward process is the VP schedule with $\beta$ linear on $[0.1,20]$ and $T=1$. The frozen score is the exact score of the same mixture with every modal variance offset by a constant $\delta$: $s_\theta(\cdot,t)$ is the score of $\sum_k\pi_k\mathcal N(m(t)\mu_k,(\Sigma_t^2+\delta)I_d)$. We study two scenarios: an over-sharp score ($\delta=-0.1$), for which the theory predicts a boost ($\nu^*>g$), and an over-diffuse score ($\delta=+0.1$), for which it predicts damping ($\nu^*<g$). The entropy reward is extensive in $d$ while the quadratic penalty is not, so the penalty is scaled linearly with dimension, $\lambda=3.2\,(d/128)$ (boost) and $\lambda=64\,(d/128)$ (damp) (SI Appendix, \ref{app:dimensions}). Performance is measured by the entropy gap $H(p_0)-H(\rho_0^\nu)$ and the objective $J[\nu]$; all comparisons use common random numbers.

\begin{figure*}[!t]
	\centering
	\includegraphics[width=0.8\textwidth]{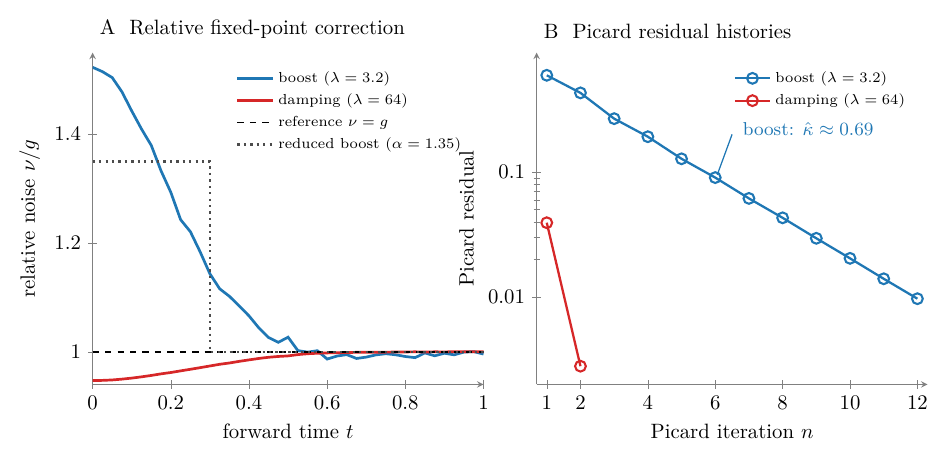}
	\caption{Fixed points and convergence of the particle PMP solver on the $K=8$ testbed in $d=128$. (A)~Relative fixed-point corrections $\nu^*/g$ for boost ($\delta=-0.1$, $\lambda=3.2$) and damping ($\delta=+0.1$, $\lambda=64$) versus forward time $t$. The dashed line marks the uncontrolled reference $\nu=g$; the dotted step shows the reduced boost controller $\nu/g=1.35$ on $[0,0.3]$ and one thereafter. (B)~Picard residual histories $\|\nu^{(n+1)}-\nu^{(n)}\|_{L^2}$ on a common logarithmic scale versus iteration $n$. The boost residuals decay approximately geometrically over $12$ recorded updates, with multiplicative residual factor $\hat\kappa\approx0.69$; the damped iteration meets the stopping tolerance within two recorded updates.}
	\label{fig:synthetic}
\end{figure*}

    \paragraph{Boost scenario ($\delta=-0.1$, $\lambda=3.2$).}
Fig.~\ref{fig:synthetic}A shows the particle fixed point: $\nu^*$ exceeds $g$ on the entire productive window, with peak ratio $\nu^*/g\approx1.52$ at $t=0$ decaying to one by $t\approx0.5$, consistent with the late-reverse localization suggested by the leading $m(t)^2$ envelope in this $\sigma_0=1$ testbed. The resulting schedule closes $20\%$ of the entropy gap relative to the uncontrolled sampler (Table~\ref{tab:highd}). The gain is not bought by distortion of the generated law: the sliced $W_2$ distance to $p_0$ \emph{improves} from $0.080$ to $0.070$ under $\nu^*$ ($-12\%$; the reduced controller gives $-11\%$). Most of the gain is already captured by the reduced controller $\nu=\alpha g$ with $\alpha=1.35$ on $[0,0.3]$, which recovers $88\%$ of the particle fixed point's objective gain. Control does not sacrifice the rare mode: its terminal occupancy is statistically unchanged ($0.0263\pm0.0005$ under $\nu^*$ versus $0.0261\pm0.0004$ uncontrolled; mean $\pm$ standard deviation over three solver seeds, assignment by the true-mixture posterior; true mass $0.03$; SI Appendix, Table~\ref{tab:occupancy}). The Picard residuals decay geometrically (Fig.~\ref{fig:synthetic}B), with empirical rate $\hat\kappa\approx0.69$ at $\lambda=3.2$, consistent with the $\kappa=O(1/\lambda)$ law of SI Appendix, Theorem~\ref{thm:gaussian} and with the exact one-component rates (SI Appendix, \ref{app:k1validation}).

    \paragraph{Damping scenario ($\delta=+0.1$, $\lambda=64$).}
The kernel has the predicted negative sign ($\hat S<0$ throughout). At the boost-scenario penalty $\lambda=3.2$, however, the iteration is degenerate: each damped update widens the already over-diffuse ensemble, the entropy gain exceeds the quadratic penalty, and the schedule runs to the lower admissible boundary (SI Appendix, \ref{app:lamsens}). To exhibit an interior damped solution we report the much larger penalty $\lambda=64$ (Fig.~\ref{fig:synthetic}A): the fixed point mirrors the boost profile with opposite sign. This scenario tests the predicted sign and fixed-point convergence rather than claiming fidelity improvement; the entropy reward is gained at the expense of fidelity to $p_0$ (sliced $W_2$ worsens from $0.088$ to $0.090$, $+2\%$; Table~\ref{tab:highd}). More generally, entropy maximization is not a fidelity objective: when the model is already over-diffuse, further entropy increase can reward dispersion away from the target law, so fidelity must be assessed or constrained separately.

    \paragraph{Convergence and $K$-independence.}
The boost residuals decay geometrically, while the damped iteration converges in two recorded updates (Fig.~\ref{fig:synthetic}B). The finite-difference kernel Lipschitz constant $\widehat C(K)$ shows no growth across a sixteen-fold range of $K$ (SI Appendix, Fig.~\ref{fig:kindependence}), consistent with the $K$-independent contraction of SI Appendix, Theorem~\ref{thm:kgmm}. Dimension-scaling replicates at $d=32$ and $d=64$ and independent checks of the kernel estimator against the exact one-component ground truth are reported in (SI Appendix, \ref{app:k1validation} and~\ref{app:dimensions}).

\begin{table*}[t]
	\centering
	\caption{Performance on the $K=8$ testbed in $d=128$ (boost: $\delta=-0.1$, $\lambda=3.2$; damp: $\delta=+0.1$, $\lambda=64$). $H(p_0)=183.60$. The reduced controller uses $\alpha=1.35$, $t_w=0.3$. Entries are means over the three solver seeds; SI Appendix, Table~\ref{tab:dimension} reports the seed-$0$ record at $d=32$--$128$ ($d=32$: three-seed mean). Parentheses show change relative to uncontrolled. Sliced $W_2$ is the root-mean-square of exact one-dimensional $W_2$ over $256$ random unit projections.}
	\label{tab:highd}
		\begin{tabular}{@{}llccccc@{}}
			\toprule
			Scenario & Schedule & $H(\rho_0^\nu)$ & Entropy gap & Sliced $W_2$ & Objective $J$ \\
			\midrule
			Boost ($\delta=-0.1$) & Uncontrolled $\nu=g$ & 170.49 & 13.11 & 0.080 & 170.49 \\
			& Reduced $\nu=\alpha g$ on $[0,t_w]$ & 172.94 & 10.66 (-2.45) & 0.072 (-11\%) & 172.02 (+1.53) \\
			& Particle $\nu^*$ & 173.10 & 10.50 (-2.61) & 0.070 (-12\%) & 172.22 (+1.73) \\
			\midrule
			Damp ($\delta=+0.1$) & Uncontrolled $\nu=g$ & 197.04 & -13.44 & 0.088 & 197.04 \\
			& Particle $\nu^*$ & 197.41 & -13.81 (-0.37) & 0.090 (+2\%) & 197.19 (+0.15) \\
			\bottomrule
	\end{tabular}
\end{table*}

\subsection{Diffusion-force-field benchmarks}\label{sec:applications}

    These experiments evaluate the reduced controller against held-out molecular-dynamics reference ensembles; they test empirical transfer of the theory-guided ansatz, not protein-scale optimality. We report Jensen--Shannon (JS) divergences on two projections: pairwise $C_\alpha$ distances (PWD JS), measuring local physicality, and slow TICA coordinates (TIC JS), measuring global conformational diversity. The baseline is the diffusion force field (DFF) sampler of Arts et al.\ \cite{arts2023two}.

    \paragraph{Window selection and transfer.} We select the late window on Chignolin and test its transfer to the other systems empirically, while selecting the gain separately for each system. The late-reverse envelope in the solvable Gaussian analysis motivates testing low-noise windows ($t\approx0$), but does not identify an optimal DFF window in advance.

    \emph{Experiment.} On Chignolin, we sweep four disjoint temporal intervals with $\alpha\in\{1.5,2.5\}$. Table~\ref{tab:chignolin} shows three regimes: high noise $[0.8,1.0]$ is catastrophic (TIC JS explodes to $0.1225$); the intermediate windows $[0.2,0.4]$ and $[0.6,0.8]$ are inert; low noise $[0,0.2]$ is constructive (TIC JS drops $\sim 10\%$, PWD JS stable).
    
    \begin{table}[h]
        \centering
        \caption{Temporal ablation on Chignolin (37,432 samples). Only the late-reverse window $[0,0.2]$ yields constructive improvement.}\label{tab:chignolin}
        \begin{tabular}{@{}lllll@{}}
            \toprule
            Window & $\alpha$ & PWD JS & TIC JS & Regime \\
            \midrule
            Baseline (DFF) & --- & 0.0005 & 0.0096 & --- \\
            $[0.8,1.0]$ & 2.5 & 0.6840 & 0.1225 & Catastrophic \\
            $[0.6,0.8]$ & 2.5 & 0.0005 & 0.0096 & Inert \\
            $[0.2,0.4]$ & 2.5 & 0.0005 & 0.0094 & Inert \\
            $[0,0.2]$ & 1.5 & 0.0004 & 0.0091 & Constructive \\
            $[0,0.2]$ & 2.5 & 0.0003 & 0.0086 & Constructive \\
            \bottomrule
        \end{tabular}
    \end{table}
    
    \emph{Conclusion.} Among the tested Chignolin windows, only $[0,0.2]$ yields constructive improvement. We therefore test its empirical transfer to the remaining systems; this is not an exact identification of a universally productive window.

    \paragraph{Per-system gains and benchmark outcomes.} The window $[0,0.2]$ identified on Chignolin is transferred unchanged to the Arts et al.\ \cite{arts2023two} fast-folding benchmark, with the gain $\alpha$ selected separately for each system. Table~\ref{tab:benchmark} shows $10$--$31\%$ reductions in TIC JS, while PWD JS remains stable throughout. Because gains are reference-informed and landscape complexity is not independently controlled or quantified, variation across systems is not evidence for a complexity-scaling law. The larger improvements on some multimodal targets are consistent with that hypothesis, but the experiment does not test it directly.
    
    \begin{table*}[h]
        \centering
        \caption{Modified sampler results on the Arts et al.\ \cite{arts2023two} fast-folding benchmark. Reference: held-out MD test set. Baseline DFF: published i.i.d.\ results. Modified: our method with the window $[0,0.2]$ transferred from Chignolin and per-system gain $\alpha$.}\label{tab:benchmark}
        \begin{tabular}{@{}lccccccc@{}}
            \toprule
            & & \multicolumn{2}{c}{Reference (MD)} & \multicolumn{2}{c}{Baseline DFF} & \multicolumn{2}{c}{Modified $[0,0.2]$} \\
            \cmidrule(lr){3-4}\cmidrule(lr){5-6}\cmidrule(lr){7-8}
            Protein & $\alpha$ & PWD JS & TIC JS & PWD JS & TIC JS & PWD JS & TIC JS \\
            \midrule
            Chignolin  & 2.5 & 0.0002 & 0.0057 & 0.0005 & 0.0096 & 0.0003 & 0.0086 ($-10\%$) \\
            Trp-cage   & 2.0 & 0.0002 & 0.0026 & 0.0007 & 0.0052 & 0.0005 & 0.0047 ($-10\%$) \\
            BBA        & 2.5 & 0.0002 & 0.0040 & 0.0017 & 0.0111 & 0.0015 & 0.0091 ($-18\%$) \\
            Villin     & 3.0 & 0.0004 & 0.0032 & 0.0009 & 0.0073 & 0.0008 & 0.0056 ($-23\%$) \\
            Protein G  & 4.0 & 0.0002 & 0.0014 & 0.0009 & 0.0131 & 0.0009 & 0.0090 ($-31\%$) \\
            \bottomrule
        \end{tabular}
    \end{table*}

 \subsection{Boltz-2: occupancy redistribution and support-matched attribution}\label{sec:pred4}
Here the objective is to study whether changing noise in the late reverse process can redistribute generated particles across basins already represented in the stock ensemble.  We used Boltz-2 sampler (physical-potential steering
disabled) with a noise-only EDM port. This port is not the DDPM discretization
of~\eqref{eq:controlled_sde} and DDPM drift rescaling is not applied (SI Appendix, \ref{app:purekernel}).
Damp ($\alpha=0.5$), full-window boost ($\alpha=2.5$), and churn-support-matched
boost ($\alpha=2.5$) arms use $t_w=0.5$ and common random numbers
(Materials and Methods). On the deployed schedule, damping and matched boosting
modify the same 54 stock-churn updates; full-window boosting adds 45
deterministic-tail updates (SI Appendix, Fig.~\ref{fig:twostate-support}).
Thus the full-window boost--damp contrast mixes gain direction with step
support, whereas the matched contrast isolates gain direction on shared
support. 

\paragraph{Matched estimands and readout.} Every reported arm--stock and arm--arm contrast uses five matched seeds per target, with the mean per-seed contrast and a two-sided 95\% common-random-number (CRN) $t$-interval with four degrees of freedom. Primary occupancies use an exclusive RMSD partition for the five initial targets and an exclusive TM-score partition for KaiB. Exact branch-specific rules and prespecified threshold-sensitivity grids are in Materials and Methods and SI Appendix, \ref{app:basinsplit} and Tables~\ref{tab:rmsd-sensitivity}--\ref{tab:xcl1-sensitivity}; per-target seed assignments are in SI Appendix, Table~\ref{tab:seed-accounting}.

\paragraph{Support-matched gain-direction attribution.} The churn-support-matched boost arm was registered after the complete-arm outcomes were known and reused the same six targets; it therefore strengthens within-cohort attribution, not independent target confirmation. It applied $\alpha=2.5$ only on the same 54 stock-churn updates as damping. At the nominal readout, the matched boost-minus-damp closed-share interval excluded zero on ADK, p00558, p71447, q18a65, and KaiB, with KaiB retaining its opposite orientation; q9z4n6 remained unresolved (Table~\ref{tab:twostate-five-seed}). Complete three-class estimates are in SI Appendix, Table~\ref{tab:supportmatched}. At fixed boost gain, full-window minus churn-support-matched boost contrasts isolate the additional 45 deterministic-tail updates: closed-share shifts ranged from $-0.002$ to $+0.010$ with every five-seed interval including zero, so no closed-share contribution of the additional tail was detected, without establishing exact zero effects.

\begin{figure*}[t]
    \centering
    \includegraphics[width=\textwidth]{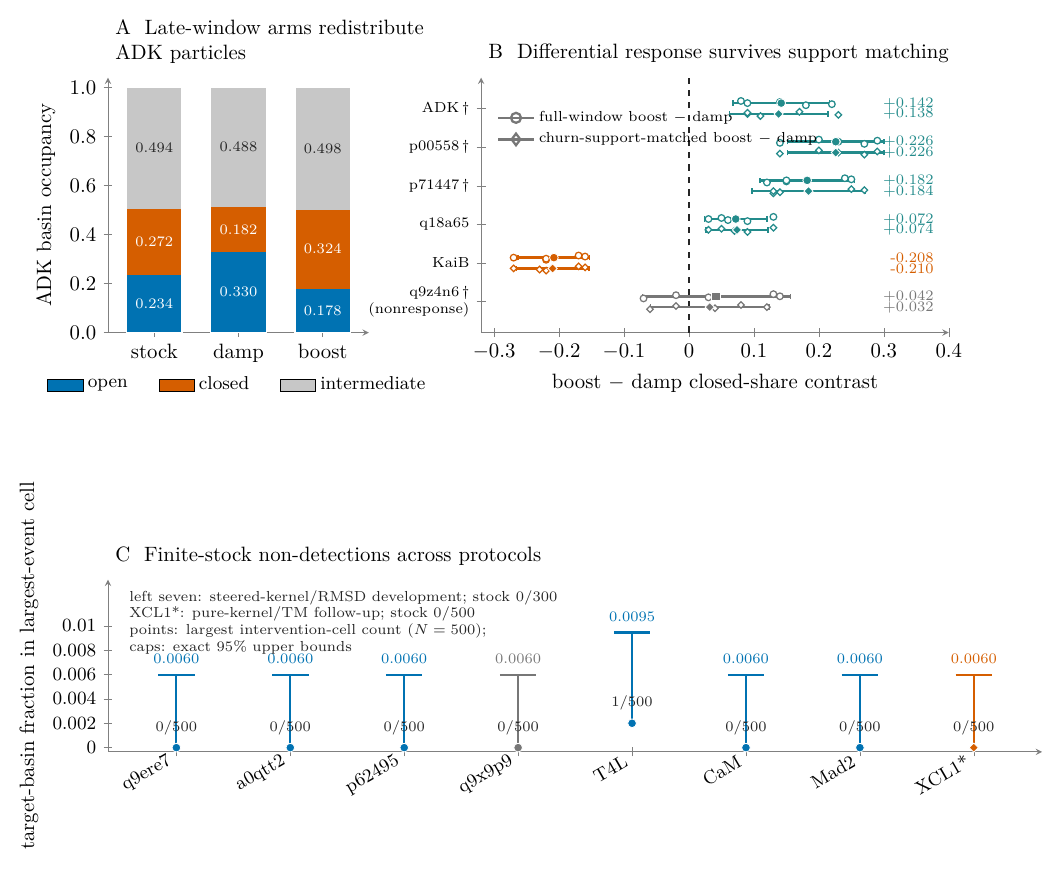}
    \caption{\textbf{Two-state occupancy redistribution and finite-support non-detections.} (\textbf{A}) Absolute ADK occupancies from five matched stock and controlled seeds under the deposited RMSD labels; damping moves mass from closed to open, whereas boosting produces opposite native-basin point shifts. (\textbf{B}) Closed-share differential responses for full-window boost-minus-damp (circles) and churn-support-matched boost-minus-damp (diamonds). Small points show five individual seeds; large points and bars show means and 95\% CRN $t$-intervals. The matched arms modify the same 54 churn-active updates; full-window boost additionally modifies 45 deterministic-tail updates (SI Appendix, Fig.~\ref{fig:twostate-support} and Table~\ref{tab:supportmatched}). Daggers mark targets used to develop the final pure-kernel analysis. q9z4n6 shows no resolved differential native-basin switching at the nominal readout; KaiB is the seed-disjoint, opposite-orientation panel. (\textbf{C}) The left seven points are the steered-kernel/RMSD development cohort with $0/300$ desired-basin stock labels. XCL1* is the distinct pure-kernel/TM follow-up with $0/500$ closed labels in stock, damp, and boost. Points show the largest count in any $N=500$ intervention cell and caps show exact per-cell one-sided 95\% upper bounds. Six development targets have $0/500$ in every cell; T4L has $1/500$ at $\alpha=1.5$. These finite-sample observations establish neither exact zero probability nor physical inaccessibility.}
    \label{fig:twostate-control}
\end{figure*}

\paragraph{Occupancy redistribution on adenylate kinase.} Adenylate kinase (ADK, 214 residues) is a canonical two-state protein whose open (4AKE) and closed (1AKE) conformations lie $\sim7$\AA\ apart and have previously been targeted through MSA subsampling \cite{waymentsteele2024predicting} and Boltz-2 steering \cite{suzuki2026steering}. Under the deposited RMSD labels, its five-seed stock open/closed/intermediate shares are $0.234/0.272/0.494$, becoming $0.330/0.182/0.488$ under damping and $0.178/0.324/0.498$ under full-window boosting (Fig.~\ref{fig:twostate-control}A). Damping therefore produces predominantly closed-to-open redistribution; boosting gives opposite native-basin point shifts, although its boost--stock closed-share interval includes zero (Table~\ref{tab:twostate-five-seed}). ADK contributed to development of the final pure-kernel analysis, so its response calibrates rather than independently confirms the method; cohort-wide development roles are fixed in Materials and Methods. Across the prespecified radius grid, ADK's boost--damp closed-share contrast remains positive at every grid point (means $+0.030$ to $+0.244$) and excludes zero at three of five radii; the two sub-nominal radii include zero (SI Appendix, Table~\ref{tab:rmsd-sensitivity}).

\begin{table*}[t]
    \centering
    \caption{\textbf{Five-seed two-state occupancy contrasts.} Stock O/C/I gives mean open/closed/intermediate occupancy. Other entries are mean per-seed contrasts [two-sided 95\% CRN $t$-intervals, four degrees of freedom], with 100 trajectories per arm and seed. Primary values use deposited evaluator labels at the nominal readout: the exclusive RMSD partition (radius factor $1.0$) for the five initial targets and the nominal TM rule for KaiB. The final two columns are closed-share arm--arm contrasts. The damp $\Delta$open and boost $\Delta$closed columns name the initial cohort's primary directions; KaiB's response orientation is reversed, so its entries in these columns are the mirror contrasts of its boost-open/damp-closed response. Complete three-class accounting and the prespecified threshold-sensitivity grids are in SI Appendix, Tables~\ref{tab:tm-cohort}, \ref{tab:twostate-ledger}, \ref{tab:supportmatched}, \ref{tab:rmsd-sensitivity}, and~\ref{tab:kaib-sensitivity}.}
    \label{tab:twostate-five-seed}
    \scriptsize
    \setlength{\tabcolsep}{3.5pt}
    \resizebox{\textwidth}{!}{%
    \begin{tabular}{@{}llllll@{}}
    \toprule
    Target & Stock O/C/I & damp $\Delta$open & boost $\Delta$closed & boost--damp $\Delta$closed & matched boost--damp $\Delta$closed \\
    \midrule
    ADK & 0.234/0.272/0.494 & $+0.096$ [$+0.075$, $+0.117$] & $+0.052$ [$-0.045$, $+0.149$] & $+0.142$ [$+0.068$, $+0.216$] & $+0.138$ [$+0.062$, $+0.214$] \\
    p00558 & 0.798/0.154/0.048 & $+0.102$ [$+0.029$, $+0.175$] & $+0.120$ [$+0.058$, $+0.182$] & $+0.226$ [$+0.152$, $+0.300$] & $+0.226$ [$+0.152$, $+0.300$] \\
    p71447 & 0.042/0.786/0.172 & $+0.054$ [$+0.009$, $+0.099$] & $+0.080$ [$+0.003$, $+0.157$] & $+0.182$ [$+0.109$, $+0.255$] & $+0.184$ [$+0.097$, $+0.271$] \\
    q18a65 & 0.126/0.794/0.080 & $+0.028$ [$-0.031$, $+0.087$] & $+0.030$ [$+0.004$, $+0.056$] & $+0.072$ [$+0.024$, $+0.120$] & $+0.074$ [$+0.026$, $+0.122$] \\
    q9z4n6 & 0.034/0.892/0.074 & $+0.020$ [$-0.006$, $+0.046$] & $-0.026$ [$-0.109$, $+0.057$] & $+0.042$ [$-0.072$, $+0.156$] & $+0.032$ [$-0.059$, $+0.123$] \\
    KaiB & 0.564/0.422/0.014 & $-0.052$ [$-0.128$, $+0.024$] & $-0.156$ [$-0.212$, $-0.100$] & $-0.208$ [$-0.263$, $-0.153$] & $-0.210$ [$-0.266$, $-0.154$] \\
    \bottomrule
    \end{tabular}%
    }
\end{table*}

\paragraph{Complete-arm differential responses across targets.} At the nominal readout, on ADK, p00558, p71447, and q18a65, every five-seed full-window boost-minus-damp closed-share interval excludes zero and every individual seed contrast is positive (Fig.~\ref{fig:twostate-control}B and Table~\ref{tab:twostate-five-seed}; per-seed values and prespecified radius grid in SI Appendix, Tables~\ref{tab:initial-seeds} and~\ref{tab:rmsd-sensitivity}). q9z4n6 has three positive and two negative seed contrasts, and its interval includes zero. KaiB's separate panel gives the opposite contrast, negative on all five seeds. These arm--arm contrasts establish differential response of the complete controlled arms while incorporating between-seed variability. The reported target and occupancy contrasts nevertheless constitute a multiplicity family. A Holm correction over the six headline boost--damp closed-share contrasts confirms all five zero-excluding contrasts at family-wise level $0.05$ ($p$ values from the CRN $t$-intervals, four degrees of freedom; values and Holm ladder in SI Appendix, \ref{app:pureevidence}); each interval is interpreted target by target, and no pooled, multiplicity-adjusted test across the wider family of contrasts is performed. KaiB's seed-disjoint panel tests the prespecified boost-open orientation on new seeds, but is not a multiple-comparisons correction for the wider target family.

\paragraph{Orientation relative to stock.} The boost--damp contrasts do not by themselves orient either arm relative to stock. With five matched pairs at the nominal readout, p00558 resolves both reported native-basin shifts and p71447's damp-open and boost-closed intervals exclude zero, while ADK's boost-closed and q18a65's damp-open shifts remain unresolved (Table~\ref{tab:twostate-five-seed}). These arm--stock conclusions are nominal-readout results: p71447's damp-open and boost-closed and q18a65's boost-closed intervals each include zero at one or more prespecified off-nominal radii (SI Appendix, Table~\ref{tab:rmsd-sensitivity}). On q9z4n6, damping detects a closed-to-intermediate shift, but its damp-open, boost-closed, and boost--damp closed intervals include zero; this is absence of resolved differential native-basin switching at the nominal readout. KaiB shows the opposite orientation. Complete stock compositions, all matched-arm intervals, and development roles are reported in SI Appendix, Table~\ref{tab:twostate-ledger}. Mirror contrasts provide occupancy accounting rather than independent replications.

\paragraph{Opposite response orientation on KaiB.} After an incomplete diagnostic suggested the boost-open/damp-closed pattern, those data were excluded and a confirmation was registered on disjoint seeds $101$--$105$, requiring positive boost-open and damp-closed shifts with paired-bootstrap intervals excluding zero. Under that registered bootstrap analysis, both orientation intervals excluded zero (boost--stock open $+0.154$ [$+0.126$, $+0.182$]; damp--stock closed $+0.052$ [$+0.030$, $+0.074$]). The primary analysis is the five-seed CRN $t$-interval, which incorporates between-seed variance (Materials and Methods): boosting increased open occupancy by $+0.154$ [$+0.099$, $+0.209$], positive on $5/5$ seeds, while damping's closed-share point shift was $+0.052$ with interval [$-0.016$, $+0.120$] including zero. The seed-disjoint panel therefore confirms the prespecified boost-open orientation; the damp-closed orientation is unresolved, so the registered joint criterion is met under the registered bootstrap analysis but not under the primary between-seed analysis. KaiB supports a reversed, boost-driven native-basin response rather than a universal boost-closed/damp-open rule (SI Appendix, \ref{app:kaibconfirm}). Its full-window boost--damp closed contrast remains negative at all 25 prespecified TM threshold--margin settings, attenuating from $-0.21$ at the nominal rule to $-0.06$ at the strictest margin, with every interval excluding zero (SI Appendix, Table~\ref{tab:kaib-sensitivity}).

\paragraph{Operating boundaries.} Nonresponse occurs even when native basins are populated in stock: q9z4n6 does not resolve differential native-basin switching at the nominal readout, and GlnBP has target occupancy $0.017$ but a negligible high-low-gain change of $+0.008$. Separately, post-hoc steered-kernel/RMSD development interventions produced no substantial or sustained recovery in seven strict stock-zero targets, within nonzero finite-sample bounds (Fig.~\ref{fig:twostate-control}C). The direct XCL1 follow-up supplies a separate pure-kernel/TM test: closed labels were absent in $500$ stock, $500$ damp, and $500$ boost trajectories, giving an exact one-sided 95\% upper bound of $0.00597$ per cell; the same result held across all 25 prespecified TM threshold--margin settings. This single-target non-detection does not convert the seven-target development cohort into pure-kernel evidence. The empirical boundary has a structural analogue in the exact-score theory: if the frozen score is exact for a learned distribution in which a reference component has zero weight, marginal preservation gives $\rho_0^\nu=\rho_0$ for every admissible $\nu$, so no such schedule restores the omitted component to the generated law. For imperfect neural scores, finite stock-zero counts establish neither exact zero probability nor physical inaccessibility. XCL1 illustrates the same boundary within a single target: its populated open basin responds strongly under both the steered-kernel development protocol and the pure-kernel follow-up (boost--damp open shift $+0.22$), while its absent closed basin remains unoccupied in every arm of either protocol. The supported claim is therefore target-specific redistribution among stock-observed basins, not creation of states absent from finite stock samples (SI Appendix, \ref{app:development}, \ref{app:basinsplit}, and \ref{app:supportmatched}).

\subsection{STARLING: size control under an exact-null controller with no detected median SAXS response}

  \emph{Setup.} STARLING \cite{novak2025starling} is a pretrained latent-diffusion
    model that generates conformational ensembles of intrinsically disordered
    proteins (IDPs) from sequence and is validated against small-angle X-ray
    scattering (SAXS). Because its sampler is trained once and frozen, ensemble
    changes are attributable to inference-time control alone. We replicate the
    published benchmark with the stock sampler, then apply the reduced controller
    on the late-reverse window $[0,t_w]$, $t_w=0.2$, at gains
    $\alpha\in\{0.5,1.0,2.5,4.0\}$, anchored to the stock posterior variance so that
    $\alpha=1$ is exactly the stock sampler. Two pre-registered gates confirmed this
    bit-for-bit, and all arms are paired to stock by common random numbers
    (Materials and Methods).

\begin{figure*}[t]
    \centering
    \includegraphics[height=4.7cm]{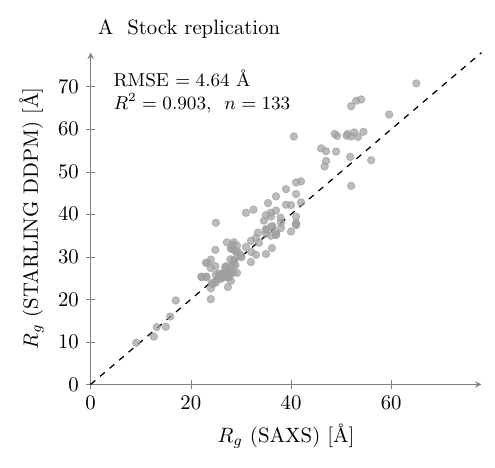}\hfill
    \includegraphics[height=4.7cm]{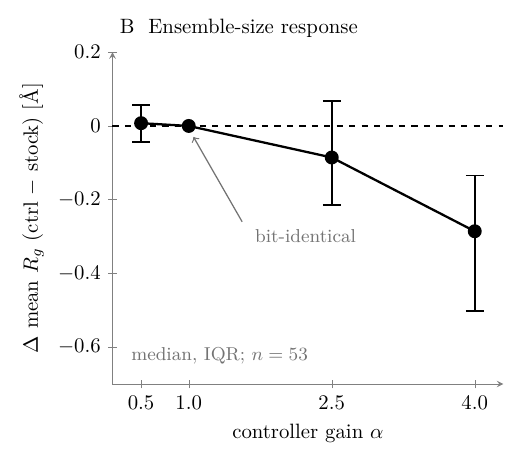}\hfill
    \includegraphics[height=4.7cm]{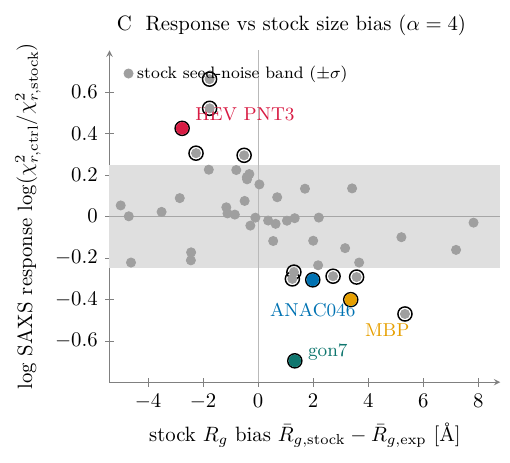}
    \caption{\textbf{Inference-time noise control of STARLING on SAXS-validated IDP ensembles.} (\textbf{A}) Replication of the stock model on the 133-protein SAXS radius-of-gyration benchmark (RMSE $=4.64$\AA; benchmark squared-Pearson $R^2=0.903$). (\textbf{B}) Median per-protein shift in mean Rg with interquartile range over $n=53$ proteins under the anchored controller on $[0,0.2]$; $\alpha=1$ is bit-identical to the stock sampler. (\textbf{C}) Per-protein log SAXS response versus stock $R_g$ bias at $\alpha=4$ over the $n=48$ proteins with usable experimental uncertainties; negative values indicate improvement. Shading marks the $\pm\sigma$ independent-seed stock band ($\sigma=0.2497$); ringed markers lie outside the band, and the four colored proteins are the examples named in the text. Spearman $\rho=-0.543$, nominal $p=6.7\times10^{-5}$. Per-gain response distributions and the $\alpha=2.5$ panel are in SI Appendix, Figs.~\ref{fig:starling-strip} and~\ref{fig:starling-scatter25}.}
    \label{fig:starling}
\end{figure*}

    \emph{Replication.} With the unmodified sampler we recover the benchmark-level validation (pipeline and records in SI Appendix, \ref{app:starling-signlaw}): on the 133-protein SAXS radius-of-gyration benchmark, RMSE $=4.64$\AA\ and the benchmark's squared-Pearson $R^2=0.903$ against experiment (published: $4.53$\AA, $R^2=0.90$ \cite{novak2025starling,holehouse2026starlingdata}); on the 53-protein curve benchmark with MFF-reanalysed experimental reference radii, $R^2=0.952$ (published: $R^2=0.95$ on the same 53 sequences), RMSE $=2.77$\AA, and mean bias $+0.40$\AA. Per-protein reduced $\chi^2$ values correlate with the authors' reference FoXS \cite{schneidman2010foxs} analysis at Pearson $r=0.977$ over the 48 proteins with experimental error bars. The offset in absolute level (median $\chi^2_r$ $3.94$ stock versus $4.47$ reference) is consistent with the residue-level approximation (Fig.~\ref{fig:starling}A).

    \emph{Dose response.} The median per-protein shift in mean radius of gyration over the 53 curve-benchmark proteins is $+0.008$\AA\ at $\alpha=0.5$, exactly $0$ at $\alpha=1$ by construction, $-0.086$\AA\ at $\alpha=2.5$, and $-0.286$\AA\ at $\alpha=4$ (Wilcoxon $p=0.311$, ---, $2.03\times10^{-3}$, and $3.76\times10^{-8}$, respectively; Fig.~\ref{fig:starling}B). Low gain thus leaves global size unchanged, and the strong boosts compact ensembles on average. Ensemble-spread changes are small and detected only at $\alpha=2.5$ (median $+0.055$\AA, $p=0.024$, non-monotone in gain and reported descriptively; SI Appendix, Table~\ref{tab:starling-rg}).

    \emph{Fit response: no detected median change; beyond-noise responses track stock size bias.} No arm produces a detectable median change in SAXS agreement. Improved/degraded counts are $23/25$, $0/0$, $24/24$, and $26/22$ at $\alpha=0.5,1,2.5,4$, with 48 exact ties at $\alpha=1$ (exact sign $p=0.885$, ---, $1.0$, and $0.665$; Wilcoxon $p=0.142$, ---, $0.384$, and $0.330$). Median log responses are $+0.004$, $0$, $-0.002$, and $-0.008$ with BCa 95\% intervals $[-0.005,+0.019]$, $[0,0]$, $[-0.047,+0.028]$, and $[-0.109,+0.032]$, each covering zero (SI Appendix, Fig.~\ref{fig:starling-strip} and Table~\ref{tab:starling-paired}). A second stock ensemble generated at an independent base seed quantifies pure Monte Carlo variability: its per-protein log responses have standard deviation $\sigma=0.2497$, and we use the symmetric $\pm\sigma$ band $[-0.250,+0.250]$ as the seed-noise reference. Because all controlled-arm responses are paired to stock under common random numbers, the paired noise floor is tighter than this unpaired band, which we use only as a conservative reference, not as a null distribution: $0/48$, $0/48$, $4/48$, and $13/48$ responses fall outside it at the four gains, against $11/48$ for the seed panel itself, so the strong-gain count is not a detectable excess over the seed-noise outside rate (one-sided binomial $p=0.30$). The band instead certifies individual beyond-noise responders. A per-protein Spearman dose response across the four gains is likewise not detected (median $\rho=-0.3$; exact sign $p=0.771$). The pre-registered cross-arm analysis (SI Appendix, Table~\ref{tab:starling-cross-arm}) finds the two strong-gain responses positively associated (Spearman $\rho=+0.898$) and the low-gain response anti-correlated with both ($\rho=-0.625$ and $-0.453$); both signs match the mechanical expectation under the pairing design, so the cross-arm panel is retained as a design diagnostic, not as evidence of protein-specific structure. Representative individual proteins make the mixed signs concrete (Fig.~\ref{fig:starling}C): MBP and ANAC046, whose stock ensembles are oversized relative to experiment, improve under strong-gain compaction ($\chi^2_r$ $89.4\to59.8$ and $16.6\to12.2$ at $\alpha=4$), while HEV PNT3, whose stock ensemble is undersized, degrades ($27.7\to42.3$); all three lie outside the $\pm\sigma$ band, and the largest-magnitude response in the cohort is likewise an improvement (gon7, oversized by $+1.3$~\AA, $\chi^2_r$ $5.5\to2.7$) (SI Appendix, Table~\ref{tab:starling-examples}).

    \emph{Stock-bias association at strong gains.} Stock $\chi^2_r$ has no detected Spearman association with the log response at $0.05$ in any arm. The stock radius-of-gyration bias $R_g^{\rm stock}-R_g^{\rm exp}$ instead shows an association that emerges with gain: not detected at $\alpha=0.5$ ($\rho=-0.017$, $p=0.910$), degenerate at $\alpha=1$ where the response is identically zero, and negative at $\alpha=2.5$ ($\rho=-0.410$, $p=3.76\times10^{-3}$) and $\alpha=4$ ($\rho=-0.543$, $p=6.68\times10^{-5}$) (Fig.~\ref{fig:starling}C; SI Appendix, \ref{app:starling-signlaw}, Table~\ref{tab:starling-bias}, and Figs.~\ref{fig:starling-signlaw}--\ref{fig:starling-scatter25}). The association survives leave-one-out removal ($\rho$ in $[-0.60,-0.52]$ at $\alpha=4$), bootstrap resampling (95\% interval $[-0.73,-0.30]$), collapse of variant constructs to 40 sequence families ($\rho=-0.506$, $p=8.6\times10^{-4}$), and every bias-cutoff subset at $\alpha=4$ ($\rho$ between $-0.72$ and $-0.52$); removing the 13 beyond-band responders attenuates it below detection ($\rho=-0.299$, $p=0.081$), as expected when a rank association's largest responses are removed; the subset is reported, not excluded (SI Appendix, Table~\ref{tab:starling-robustness}). The independent-seed stock panel shows no such orientation ($\rho=+0.017$, $p=0.906$), so the strong-gain association reflects structure beyond seed noise even where median responses do not. The ordering among large responses also exceeds seed noise: all $13$ beyond-band responses at $\alpha=4$ follow the bias sign ($8$ oversized improve, $5$ undersized degrade), versus $5$ of $11$ beyond-band responses in the seed panel (Fisher exact $p=0.003$). Its negative sign is compatible with compaction benefiting over-expanded stock ensembles and degrading already compact ones. 

    \emph{Rg-matched mechanical control.} To test whether global size change alone accounts for these associations, we multiply each paired stock distance map by $c_{p,\alpha}=\overline R_{g,p,\alpha}^{\rm ctrl}/\overline R_{g,p}^{\rm stock}$ and rescore it without new sampling. At $\alpha=4$ the rescaled stock-bias association is $-0.547$, essentially the actual $-0.543$, and the residual association is not detected ($\rho=+0.037$, $p=0.805$); at $\alpha=2.5$ neither the rescaled ($-0.135$, $p=0.360$) nor the residual ($-0.244$, $p=0.095$) association is detected. Individual responses remain only partially mechanical (residual RMS $75$--$94\%$ of actual RMS across gains). Of the two detected stock-bias associations, the strongest-gain ($\alpha=4$) instance is fully accounted for by global size rescaling, while at $\alpha=2.5$ the mechanical null neither reproduces nor contradicts the actual association at the available sample size (SI Appendix, Fig.~\ref{fig:starling-rescaling} and Tables~\ref{tab:starling-rescaling}--\ref{tab:starling-rescaling-association}).

\section{Discussion}

    \paragraph{An inference-time control axis distinct from steering.} Guidance methods modify the drift or intermediate representations to steer trajectories toward a reward or target; training-time schedule design fixes the noise schedule before inference. The present controller instead modifies only the diffusion coefficient of a frozen sampler at inference time. It controls how much the sampler explores rather than adding a target-directed drift, and is therefore complementary to, and potentially combinable with, guidance.

    \paragraph{Broader applicability.} The modification acts on the sampler rather than the model, so the implementation principle extends to other frozen diffusion models. Possible applications include mode-commitment problems in image generation, enhanced exploration of conformational landscapes, and posterior sampling with learned priors. 

    \paragraph{Limitations: theory and computation.} The optimality condition is implicit because the kernel depends on the controlled density, and the particle method is an approximation to the resulting self-consistency loop. Closing that loop with quantified error for neural-network scores remains open. The Gaussian contraction result is proved within its stated model, whereas the Gaussian-mixture extension is conditional on (H1)--(H4), including the presently open Hessian/third-derivative hypothesis (H3). Neither result establishes convergence for arbitrary neural scores, and the PMP system supplies necessary first-order conditions rather than a general global-optimality certificate. All contraction statements are at fixed $\nu_{\min}>0$, with the threshold degenerating as $\nu_{\min}\to0$, so the contraction theory does not cover the deterministic probability-flow-ODE endpoint; the marginal-preserving equivalence class itself is defined for every bounded schedule, including $\nu=0$ (SI Appendix, Remark~\ref{rem:nu-min}).

    \paragraph{Controller selection across applications.} The reduced controller's gain and window are application-specific rather than universal. The theory supplies structural motivation but does not predict exact magnitudes without knowledge of $\delta(t)$ and $\lambda$. In the diffusion-force-field benchmarks, the late window is selected on Chignolin and transferred empirically, while gains are selected per system against reference metrics. In the Boltz-2 cohort, $\alpha=0.5$ and $2.5$ with $t_w=0.5$ were fixed from development runs rather than tuned per target. STARLING instead maps several gains, with no single default gain shared with Boltz-2. The entropy controller itself uses no target structure, but its application-specific diagnostics require external references: an experimental or sequence-predicted size reference for SAXS and two reference conformations for two-state occupancy analysis. On STARLING, the response-direction association emerges only at strong gains, is benchmark-specific, and is mechanically reproducible at the strongest gain; response magnitude and held-out response direction are not predicted.

\paragraph{Conclusion.} We formulate inference-time diffusion as a control
variable for a frozen score, derive formal first-order optimality conditions,
and establish large-$\lambda$ contraction for the single-Gaussian mismatch
model and, conditionally, for Gaussian mixtures. Solvable structure motivates
a reduced gain--window controller that requires no retraining. Synthetic
experiments validate the computation; protein experiments demonstrate
task-specific ensemble improvement, redistribution among stock-observed
basins, and ensemble-size control with no detected median SAXS-agreement
change at any gain. No detected median change coexists with substantial
per-protein responses of both signs, whose direction tracks the stock size
bias: oversized stock ensembles tend to improve under strong-gain compaction
and already-compact ones to degrade. Inference-time noise is thus a useful control axis with explicitly delimited
theoretical and empirical scope.

\matmethods{
\subsection*{Controlled DDPM sampling}
The DDPM experiments use the two-line modification of the standard DDPM reverse update derived in the main text: with the frozen pretrained score network held fixed, the score coefficient $\beta_t$ is replaced by $\beta_t+(\nu_t^2-g_t^2)/2$, where $g_t^2$ is the stock injected variance, and the injected noise standard deviation by $\nu_t$. The coefficient reduces to $(\beta_t+\nu_t^2)/2$ for the continuous-time reference choice $g_t^2=\beta_t$ and, with $\nu_t=\alpha\sqrt{g_t^2}$, to $\beta_t+(\alpha^2-1)g_t^2/2$, so $\alpha=1$ is exactly the stock update. The reduced controller sets $\nu(t)=\alpha\,g(t)$ (clamped below by a small $\nu_{\min}$) on the late-reverse window $[0,t_w]$ and reverts to the reference posterior-variance noise $\sqrt{\tilde\beta_t}$ outside the window, so controlled and stock samplers coincide bit-for-bit outside $[0,t_w]$. Discretization details and the DDPM derivation are in SI Appendix, \ref{app:ddpm}.

\subsection*{Synthetic testbed and particle PMP solver}
The controlled testbed is a $K=8$ Gaussian mixture in $d\in\{32,64,128\}$ with an explicit frozen surrogate score and calibrated mismatch $\delta(t)$. The fixed-point schedule is approximated by the particle-based Picard iteration of Algorithm~\ref{alg:particle}.

Unless otherwise stated, all synthetic experiments use $N=2\times10^{4}$ particles, a uniform time grid with $M=40$ schedule cells on $[0,T]$, and $800$ Euler--Maruyama steps. The controlled score $s_{\rm ctrl}$ is a diagonal Gaussian mixture fit by expectation--maximization at each grid time; in dimension $d\ge 32$ the costate regressor $\hat\psi$ is a mixture of per-mode quadratics, one quadratic per mixture component, fit by weighted least squares. The kernel Monte Carlo estimate uses two-fold cross-fitting as described in the main text. Iteration starts from $\nu^{(0)}=g$ and stops when $\|\nu^{(n+1)}-\nu^{(n)}\|_{L^2([0,T])}<10^{-3}\|\nu^{(0)}\|_{L^2([0,T])}$; in all reported experiments this occurs within $N_{\mathrm{iter}}\le 20$ iterations, consistent with the geometric rate $\kappa=O(1/\lambda)$ of SI Appendix, Theorem~\ref{thm:gaussian}. The projection is inactive in the boost scenario of Section~\ref{sec:results}\ref{sec:synthetic} and active in the damping scenario at small penalties. Convergence diagnostics and validation against the exact one-component solution are reported in SI Appendix, \ref{app:k1-motivation}--\ref{app:dimensions}.

\subsection*{Protein conformational benchmarks}
The diffusion force field (DFF) baseline and held-out molecular dynamics references follow Arts \emph{et al.}\ \cite{arts2023two} (Chignolin, Trp-cage, BBA, Villin, Protein G); the Chignolin ablation uses 37{,}432 generated samples. Ensemble quality is measured by Jensen--Shannon divergence on two projections: pairwise C$_\alpha$ distances (PWD JS) and slow TICA coordinates (TIC JS). The window $[0,0.2]$ is used throughout; the gain $\alpha$ is set per system (Table~\ref{tab:benchmark}).

    \subsection*{Two-state protein ensemble control}
Apo adenylate kinase (214 residues) ensembles are generated with Boltz-2 v2.2.1 \cite{passaro2025boltz2} (200 sampling steps, ColabFold MSA server). The controller is ported noise-only to Boltz-2's EDM/Karras sampler (SI Appendix, \ref{app:purekernel}), and every initial-cohort arm runs on the \emph{unsteered} sampler configuration with physical-potential steering hardwired off (\texttt{NU\_NO\_STEERING=1}). The primary controlled arms are damp $\alpha=0.5$ and full-window boost $\alpha=2.5$ on the nominal late window $t_w=0.5$, with common random numbers on five seeds $\{42,1,2,7,13\}$ and 100 trajectories per arm and seed. The EDM schedule uses $\rho=7$, $\sigma_{\max}=160$, $\sigma_{\min}=4\times10^{-4}$, and the code's additional $\sigma_{\rm data}=16$ multiplier. Under the deployed checkpoint, damping and churn-support-matched boosting modify the same 54 stock-churn updates $j=100$--$153$; full-window boosting additionally modifies 45 deterministic-tail updates $j=154$--$198$ (SI Appendix, Fig.~\ref{fig:twostate-support} and \ref{app:purekernel}).

The primary endpoint uses the basin labels for analysis (full digest in SI Appendix, \ref{app:basinsplit}). For ADK, p00558, p71447, q18a65, and q9z4n6, let $r_o$ and $r_c$ be Kabsch-aligned C$_\alpha$ RMSDs to the target's open and closed references (4AKE and 1AKE for ADK), and define $r_0=\min\{3.5\,\text{\AA},\tfrac12\mathrm{RMSD}_{\rm ref1,ref2}\}$. A trajectory is open if $r_o\le r_0$ and $r_o<r_c$, closed if $r_c\le r_0$ and $r_c<r_o$, and intermediate otherwise. For KaiB and XCL1, with TM scores $T_o$ and $T_c$, the nominal rule is open if $T_o\ge0.5$ and $T_o-T_c\ge0.15$, closed if $T_c\ge0.5$ and $T_c-T_o\ge0.15$, and intermediate otherwise. These are operational readout choices, not theoretically universal thresholds. The evaluator applied the same branch-specific rules to every run throughout. Before inspecting sensitivity outcomes, the RMSD radius factors $\{0.8,0.9,1.0,1.1,1.2\}$ and the TM grid $T_{\rm min}\in\{0.40,0.45,0.50,0.55,0.60\}$, $\Delta T_{\rm min}\in\{0.05,0.10,0.15,0.20,0.25\}$ were fixed; every grid point is reported and none is selected from outcomes.

For class $c$ and seed $s$, arm--stock contrasts are $d_s(c)=\hat p_{{\rm arm},s}(c)-\hat p_{{\rm stock},s}(c)$; boost--damp and support-matched contrasts are defined analogously. Every headline interval is the two-sided 95\% CRN $t$-interval of the five per-seed contrasts with four degrees of freedom, thereby incorporating between-seed variance. KaiB's confirmation uses five complete matched pairs on disjoint seeds $101$--$105$. The direct XCL1 follow-up reuses the existing pure-kernel damp and boost panels on $\{42,1,2,7,13\}$ and completes the two missing stock seeds, giving 500 trajectories in each of stock, damp, and boost.

The churn-support-matched follow-up added only the $\alpha=2.5$ churn-support-matched boost arm, restricted to the 54 stock-churn updates numerically modified by damping, and preserved every primary arm and analysis. All six targets used the same five seed values as their corresponding primary arms, with 100 new pure-kernel trajectories per seed. For target class $c$ and seed $s$, the primary estimand was $\hat p_{{\rm matched\ boost},s}(c)-\hat p_{{\rm damp},s}(c)$; the direct tail estimand was $\hat p_{{\rm full\text{-}window\ boost},s}(c)-\hat p_{{\rm matched\ boost},s}(c)$. Both use five-seed means and two-sided 95\% CRN $t$-intervals with four degrees of freedom (SI Appendix, \ref{app:supportmatched} and Table~\ref{tab:supportmatched}).

\paragraph{Design and analysis provenance.} ADK, p00558, p71447, and q9z4n6 contributed to development of the final pure-kernel analysis; q18a65 underwent held-out controlled-arm evaluation within that analysis. KaiB's incomplete diagnostic was excluded from confirmation, which used disjoint seeds $101$--$105$. The churn-support-matched arm was registered after the initial controlled-arm outcomes were known and before new generation; it reused the same six targets and is not independent target confirmation. The stock-zero synthesis is post hoc and uses the earlier steered-kernel/RMSD development configuration, without numerical pooling with the pure-kernel analysis. The XCL1 pure-kernel follow-up tests the closed-basin endpoint directly under the final kernel and readout and is reported separately as a single-target test. The five-seed CRN intervals and the fixed sensitivity grids are computed from the same trajectories and deposited labels throughout. Development target lists, references, seeds, endpoints, and analysis code were pre-specified; registrations and integrity records are archived with the code (Data, Materials, and Software Availability).

As a development control, damping the no-churn window $[0,0.2]$---inside Boltz-2's deterministic tail---reproduced stock bit-for-bit in the earlier steered-kernel/RMSD configuration. That null is not a pure-kernel cohort measurement. Development roles and the complete steered-kernel/RMSD record are reported separately in SI Appendix, \ref{app:devhistory}.

\subsection*{STARLING SAXS validation}
Conformational ensembles are generated with STARLING v2.0.0 \cite{novak2025starling} using the published benchmark data \cite{holehouse2026starlingdata}: the 133-protein SAXS radius-of-gyration set (sequences $\leq384$ amino acids; 600 stock conformers per protein) and the 53-protein SAXS curve set with experimental radii of Riback \emph{et al.}\ \cite{riback2017mff} (400 conformers per protein in each of one canonical stock and four controlled arms). Sampling uses the full 1000-step DDPM chain with cosine schedule $s=0.008$, float32 arithmetic, batch size 100, and ionic strength 150~mM. Controlled arms use $\alpha\in\{0.5,1.0,2.5,4.0\}$ with $t_w=0.2$: within the window the noise is $\nu_t=\alpha\sqrt{\tilde\beta_t}$ and the score coefficient is $\beta_t+(\alpha^2-1)\tilde\beta_t/2$, and outside the window the update is the stock one. At $\alpha=1$ this coincides with the stock sampler bit-for-bit. Base seed 0 and per-protein seeds guarantee that stock and controlled samplers consume identical Gaussian draws at every reverse step, so all comparisons are exactly paired. A second stock ensemble at base seed 1 (same 53 proteins, 400 conformers) estimates seed-level Monte Carlo variability as a $\pm1$-s.d.\ band ($\sigma=0.2497$ in log response). Simulated SAXS curves are computed from generated distance maps with the Debye formula evaluated at the residue (C$_\alpha$) level, using pair-distance histograms at $0.25$\AA\ resolution, $dq=0.001$, and $q_{\max}=0.4$; the resulting stock per-protein reduced $\chi^2$ values correlate with the authors' reference FoXS \cite{schneidman2010foxs} analysis at Pearson $r=0.977$ over the 48 proteins with usable uncertainties, and the median stock-versus-reference curve RMSD is $0.0523$ in $\log_{10} I$ over all 53 curves. Simulated curves are scale-aligned to experiment by $\sigma^{-2}$-weighted least squares over $q\in[0.01,0.25]$\AA$^{-1}$ and scored by reduced $\chi^2$ over $q\leq0.15$\AA$^{-1}$, following the published protocol \cite{holehouse2026starlingdata}; the five curve records without reported experimental uncertainties (construct record names in SI Appendix, \ref{app:starling-signlaw}) are excluded from $\chi^2$ analyses, leaving $n=48$. Benchmark $R^2$ denotes squared Pearson correlation. Statistical tests are two-sided Wilcoxon signed-rank tests on paired per-protein differences, exact two-sided binomial sign tests, and two-sided Spearman rank-correlation tests; median log responses carry BCa 95\% confidence intervals ($10{,}000$ replicates, seed 20261117), and a per-protein Spearman statistic across the four gains tests monotone dose response. Spearman association of $\log(\chi^2_{r,\rm ctrl}/\chi^2_{r,\rm stock})$ is primary for cross-arm and stock-bias analyses; raw Pearson cross-arm correlations are diagnostics only. The four gains are repeated measurements on the same proteins, and nominal $p$-values are reported without introducing a post-hoc multiplicity procedure. For the mechanical null, each paired stock distance map is multiplied by $c_{p,\alpha}=\overline R_{g,p,\alpha}^{\rm ctrl}/\overline R_{g,p}^{\rm stock}$ and rescored with the identical forward model; the residual log response is actual minus rescaled response, and no new sampling is performed.

}

\showmatmethods 

\section*{Data, Materials, and Software Availability}
Molecular-dynamics reference ensembles and the fast-folding benchmark are from Arts \emph{et al.}\ \cite{arts2023two}. The STARLING model and SAXS benchmarking data are from Novak \emph{et al.}\ and the associated supporting-data repository \cite{novak2025starling,holehouse2026starlingdata}; experimental radii are from Riback \emph{et al.}\ \cite{riback2017mff}. Boltz-2 v2.2.1 and STARLING are used with their published weights, without retraining \cite{passaro2025boltz2,novak2025starling}. ADK ensembles are evaluated against the public open (4AKE) and closed (1AKE) reference structures. Generated ensemble-level analysis outputs are reported in the article and SI Appendix. Code implementing the experiments is available at \url{https://zhanggroup.org/DiffusionControl} and \url{https://github.com/hamidrezabehjoo/DiffusionControl}.

\acknow{This work was supported in part by the Ministry of Education, Singapore (MOE-T1251RES2309, MOE-T2EP20125-0014, and MOE-T2EP20225-0028), the Agency for Science, Technology and Research (A*STAR), Singapore (IAF-PP H25J6a0034), and the National Research Foundation, Singapore (NRF-CRP33-2025-0003 and AI4SCT\_2025-0014). The computational work for this article was fully performed on the ASPIRE~2B resources of the National Supercomputing Centre, Singapore (\url{https://www.nscc.sg}).}

\showacknow

\bibliography{ref,si_refs}

\begin{thebibliography}{10}

\bibitem{ho2020denoising}
J Ho, A Jain, P Abbeel, Denoising diffusion probabilistic models in {\em
  Advances in Neural Information Processing Systems}.
\newblock Vol.{}~33, pp. 6840--6851 (2020).

\bibitem{song2021scorebased}
Y Song, et~al., Score-based generative modeling through stochastic differential
  equations in {\em International Conference on Learning Representations}.
\newblock (2021).

\bibitem{song2021denoising}
J Song, C Meng, S Ermon, Denoising diffusion implicit models in {\em
  International Conference on Learning Representations}.
\newblock (2021).

\bibitem{karras2022elucidating}
T Karras, M Aittala, T Aila, S Laine, Elucidating the design space of
  diffusion-based generative models in {\em Advances in Neural Information
  Processing Systems}.
\newblock Vol.{}~35, pp. 26565--26577 (2022).

\bibitem{xu2023restart}
Y Xu, et~al., {Restart Sampling for Improving Generative Processes} in {\em
  Advances in Neural Information Processing Systems}.
\newblock (2023).

\bibitem{dhariwal2021diffusion}
P Dhariwal, AQ Nichol, Diffusion models beat {GAN}s on image synthesis in {\em
  Advances in Neural Information Processing Systems}.
\newblock (2021).

\bibitem{ho2022classifierfree}
J Ho, T Salimans, Classifier-free diffusion guidance in {\em NeurIPS 2021
  Workshop on Deep Generative Models and Downstream Applications}.
\newblock (2021).

\bibitem{bansal2024universal}
A Bansal, et~al., Universal guidance for diffusion models in {\em International
  Conference on Learning Representations}, eds.{} B Kim, et~al.
\newblock Vol.{} 2024, pp. 51304--51323 (2024).

\bibitem{ye2024tfg}
H Ye, et~al., {TFG}: Unified training-free guidance for diffusion models in
  {\em The Thirty-eighth Annual Conference on Neural Information Processing
  Systems}.
\newblock (2024).

\bibitem{richman2025unlocking}
DD Richman, J Karaguesian, CM Suomivuori, R Dror, Unlocking hidden biomolecular
  conformational landscapes in diffusion models at inference time in {\em
  Advances in Neural Information Processing Systems}.
\newblock Vol.{} 38, Main Conference, pp. 167662--167682 (2025).

\bibitem{confornets2026}
M Lee, et~al., {ConforNets}: Latents-based conformational control in
  {OpenFold3}.
\newblock {\em\protect\JournalTitle{arXiv preprint arXiv:2604.18559}} (2026).

\bibitem{maddipatla2026inference}
SA Maddipatla, et~al., Inference-time optimization for experiment-grounded
  protein ensemble generation in {\em Forty-third International Conference on
  Machine Learning}.
\newblock (2026).

\bibitem{berner2022optimal}
J Berner, L Richter, K Ullrich, An optimal control perspective on
  diffusion-based generative modeling.
\newblock {\em\protect\JournalTitle{Transactions on Machine Learning Research}}
  (2024).

\bibitem{kong2026noise}
ST Kong, W Wang, R Srikant, Noise schedule design for diffusion models: An
  optimal control perspective.
\newblock {\em\protect\JournalTitle{arXiv preprint arXiv:2605.21911}} (2026).

\bibitem{anita2025nonlocal}
{\c{S}}L Ani{\c{t}}a, L Di~Persio, Nonlocal stochastic optimal control for
  diffusion processes: existence, maximum principle and financial applications.
\newblock {\em\protect\JournalTitle{Communications on Pure and Applied
  Analysis}} \textbf{38}, 18--34 (2027).

\bibitem{arts2023two}
M Arts, et~al., Two for one: diffusion models and force fields for
  coarse-grained molecular dynamics.
\newblock {\em\protect\JournalTitle{Journal of Chemical Theory and
  Computation}} \textbf{19}, 6151--6159 (2023).

\bibitem{passaro2025boltz2}
S Passaro, et~al., Boltz-2: towards accurate and efficient binding affinity
  prediction.
\newblock {\em\protect\JournalTitle{bioRxiv}} p. 2025.06.14.659707 (2025).

\bibitem{novak2025starling}
B Novak, JM Lotthammer, RJ Emenecker, AS Holehouse, Accurate predictions of
  disordered protein ensembles with {STARLING}.
\newblock {\em\protect\JournalTitle{Nature}} \textbf{652}, 240--250 (2026).

\bibitem{chen2021stochastic}
Y Chen, TT Georgiou, M Pavon, Stochastic control liaisons: {Richard Sinkhorn}
  meets {Gaspard Monge} on a {Schr{\"o}dinger} bridge.
\newblock {\em\protect\JournalTitle{SIAM Review}} \textbf{63}, 249--313 (2021).

\bibitem{leonard2014survey}
C L{\'e}onard, A survey of the {Schr{\"o}dinger} problem and some of its
  connections with optimal transport.
\newblock {\em\protect\JournalTitle{Discrete and Continuous Dynamical Systems}}
  \textbf{34}, 1533--1574 (2014).

\bibitem{waymentsteele2024predicting}
HK Wayment-Steele, et~al., Predicting multiple conformations via sequence
  clustering and {AlphaFold2}.
\newblock {\em\protect\JournalTitle{Nature}} \textbf{625}, 832--839 (2024).

\bibitem{suzuki2026steering}
S Suzuki, T Amagasa, Biasing conformational sampling in {AlphaFold 3} and
  {Boltz-2} via pair representation scaling.
\newblock {\em\protect\JournalTitle{Journal of Chemical Information and
  Modeling}} (2026).

\bibitem{holehouse2026starlingdata}
{Holehouse Lab}, Supporting data for: Accurate predictions of disordered
  protein ensembles with {STARLING}
  (\url{https://github.com/holehouse-lab/supportingdata/tree/master/2026/starling_2026})
  (2026) Accessed November 12, 2026.

\bibitem{schneidman2010foxs}
D Schneidman-Duhovny, M Hammel, A Sali, {FoXS}: a web server for rapid
  computation and fitting of {SAXS} profiles.
\newblock {\em\protect\JournalTitle{Nucleic Acids Research}} \textbf{38},
  W540--W544 (2010).

\bibitem{riback2017mff}
JA Riback, et~al., Innovative scattering analysis shows that hydrophobic
  disordered proteins are expanded in water.
\newblock {\em\protect\JournalTitle{Science}} \textbf{358}, 238--241 (2017).

\bibitem{ho2020ddpm}
J Ho, A Jain, P Abbeel, Denoising diffusion probabilistic models in {\em
  Advances in Neural Information Processing Systems}.
\newblock Vol.{}~33, pp. 6840--6851 (2020).

\bibitem{song2021sde}
Y Song, et~al., Score-based generative modeling through stochastic differential
  equations in {\em International Conference on Learning Representations}.
\newblock (2021).

\bibitem{song2021ddimSI}
J Song, C Meng, S Ermon, Denoising diffusion implicit models in {\em
  International Conference on Learning Representations}.
\newblock (2021).

\bibitem{karatzasshreve}
I Karatzas, SE Shreve, {\em Brownian Motion and Stochastic Calculus}, Graduate
  Texts in Mathematics.
\newblock (Springer, New York) Vol.{} 113, 2 edition, (1991).

\bibitem{aronson1967}
DG Aronson, Bounds for the fundamental solution of a parabolic equation.
\newblock {\em\protect\JournalTitle{Bull. Amer. Math. Soc.}} \textbf{73},
  890--896 (1967).

\bibitem{aronson1968}
DG Aronson, Non-negative solutions of linear parabolic equations.
\newblock {\em\protect\JournalTitle{Ann. Scuola Norm. Sup. Pisa (3)}}
  \textbf{22}, 607--694 (1968).

\bibitem{bkrs2015}
VI Bogachev, NV Krylov, M R{\"o}ckner, SV Shaposhnikov, {\em
  Fokker--{P}lanck--{K}olmogorov Equations}, Mathematical Surveys and
  Monographs.
\newblock (American Mathematical Society, Providence, RI) Vol.{} 207, (2015).

\bibitem{bgl2014}
D Bakry, I Gentil, M Ledoux, {\em Analysis and Geometry of {M}arkov Diffusion
  Operators}, Grundlehren der mathematischen Wissenschaften.
\newblock (Springer, Cham) Vol.{} 348, (2014).

\bibitem{holleystroock1987}
R Holley, DW Stroock, Logarithmic {S}obolev inequalities and stochastic {I}sing
  models.
\newblock {\em\protect\JournalTitle{Journal of Statistical Physics}}
  \textbf{46}, 1159--1194 (1987).

\bibitem{bgmz2018}
JB Bardet, N Gozlan, F Malrieu, PA Zitt, Functional inequalities for {G}aussian
  convolutions of compactly supported measures: explicit bounds and dimension
  dependence.
\newblock {\em\protect\JournalTitle{Bernoulli}} \textbf{24}, 333--353 (2018).

\bibitem{gross1975}
L Gross, Logarithmic {S}obolev inequalities.
\newblock {\em\protect\JournalTitle{American Journal of Mathematics}}
  \textbf{97}, 1061--1083 (1975).

\bibitem{friedman1964}
A Friedman, {\em Partial Differential Equations of Parabolic Type}.
\newblock (Prentice-Hall, Englewood Cliffs, NJ), (1964).

\bibitem{holehouse2026starlingdataSI}
{Holehouse Lab}, Supporting data for: Accurate predictions of disordered
  protein ensembles with {STARLING}
  (\url{https://github.com/holehouse-lab/supportingdata/tree/master/2026/starling_2026})
  (2026) Accessed November 12, 2026.

\bibitem{riback2017mffSI}
JA Riback, et~al., Innovative scattering analysis shows that hydrophobic
  disordered proteins are expanded in water.
\newblock {\em\protect\JournalTitle{Science}} \textbf{358}, 238--241 (2017).

\end{thebibliography}

\clearpage
\onecolumn
\setcounter{section}{0}
\setcounter{figure}{0}
\setcounter{table}{0}
\setcounter{equation}{0}
\setcounter{algorithm}{0}
\renewcommand{\thesection}{S\arabic{section}}
\renewcommand{\thefigure}{S\arabic{figure}}
\renewcommand{\thetable}{S\arabic{table}}
\renewcommand{\theequation}{S\arabic{equation}}
\renewcommand{\thealgorithm}{S\arabic{algorithm}}
\renewcommand{\thesubsection}{S\arabic{section}.\arabic{subsection}}
\makeatletter
\providecommand{\l@matmethods@section}[2]{}
\makeatother
\providecommand{\theHsection}{}\renewcommand{\theHsection}{S\arabic{section}}
\providecommand{\theHsubsection}{}\renewcommand{\theHsubsection}{S\arabic{section}.\arabic{subsection}}
\providecommand{\theHsubsubsection}{}\renewcommand{\theHsubsubsection}{S\arabic{section}.\arabic{subsection}.\arabic{subsubsection}}
\providecommand{\theHparagraph}{}\renewcommand{\theHparagraph}{S\arabic{section}.\arabic{paragraph}}
\providecommand{\theHequation}{}\renewcommand{\theHequation}{S\arabic{equation}}
\providecommand{\theHfigure}{}\renewcommand{\theHfigure}{S\arabic{figure}}
\providecommand{\theHtable}{}\renewcommand{\theHtable}{S\arabic{table}}
\providecommand{\theHtheorem}{}\renewcommand{\theHtheorem}{S\arabic{section}.\arabic{theorem}}
\providecommand{\theHalgorithm}{}\renewcommand{\theHalgorithm}{S\arabic{algorithm}}
\addtocontents{toc}{\protect\setcounter{tocdepth}{3}}

\begin{center}
{\Large\bfseries Supporting Information\\[4pt]}
{\large Inference-time noise as a control axis for frozen diffusion models\\[4pt]}
{Hamidreza Behjoo and Yang Zhang\par}
\end{center}
\vspace{8pt}

\tableofcontents

\section*{Notation}
    \begin{table}[h]
        \centering
        \scriptsize
        \begin{tabular}{@{}ll@{}}
            \toprule
            symbol & meaning \\
            \midrule
            $\nu(t)$, $u=\nu^2$ & controlled noise amplitude; the control variable (squared schedule) \\
            $g(t)=\sqrt{\beta(t)}$ & reference (uncontrolled) amplitude, VP schedule \\
            $T$ & time horizon \\
            $\mathcal{T}$ & fixed-point (Picard) map on schedules \\
            $m(t)$, $v(t)$ & VP decay $\exp(-\frac12\int_0^t\beta)$ and accumulated noise \\
            $\Sigma_t^2$, $\Sigma_t'^2=\Sigma_t^2+\delta(t)$ & true forward / frozen scalar isotropic variance ($\Sigma_t=\Sigma_t^2 I$) \\
            $\Sigma_t^{\nu,2}$ & controlled reverse variance ($\Sigma_t^\nu=\Sigma_t^{\nu,2}I$) \\
            $\delta(t)$, $\delta_k(t)$, $\bar\delta=\sum_k\pi_k\delta_k$ & variance mismatch: global / per-mode / weighted mean \\
            $\pi_k$, $\pi_k'$ & data / frozen mode weights \\
            $w_k'(x,t)$ & frozen posterior responsibility of mode $k$ \\
            $\mathsf{P}$, $\bar\mu_{\mathsf{P}}$ & softmax mixing measure and its mean \\
            $\tau_k=V_{k,t}^{-1}$ & per-mode precision \\
            $\Lambda_\pi=\log(\pi'_{\max}/\pi'_{\min})$ & extremal log-weight ratio \\
            $\psi_t^\nu$, $\tilde\psi_t$ & controlled / reference costate \\
            $S_\nu$, $S_g$ & PMP kernel (controlled law); at $\nu=g$ \\
            $\mathfrak{m}_t^\nu$, $\mathfrak{m}_t$ & score-mismatch fields $s_\theta-\nabla\log\rho_t^\nu$ / $s_\theta-\nabla\log p_t$ \\
            $\lambda$, $R(\nu)=\frac12(\nu^2-g^2)^2/g^2$ & penalty weight and running cost \\
            $\kappa$ & Picard contraction rate \\
            \bottomrule
        \end{tabular}
    \end{table}
    \newpage
    
    \section{The equivalent modified reverse SDE: statement and proof}
    \label{app:equivalence}
    
    Consider the forward noising process
    \begin{equation}\label{eq:forward_sde}
        dX_t = f(X_t,t)\,dt + g(t)\,dW_t, \qquad t\in[0,T],
    \end{equation}
    and its time-reversal, the standard reverse SDE
    \begin{equation}\label{eq:reverse_sde}
        dY_t = \bigl(f(Y_t,t) - g(t)^2 s(Y_t,t)\bigr)\,dt + g(t)\,d\bar W_t,
        \qquad t\in[T\to0],
    \end{equation}
    where $s(x,t)=\nabla_x\log p_t(x)$ is the exact score and $\bar W_t$ is a backward Wiener process. Anderson's time-reversal guarantees that $Y_t$ and $X_t$ share the same marginal distributions $\{p_t\}_{t\in[0,T]}$ provided $Y_T\sim p_T$.
    
    \begin{theorem}[Equivalent modified reverse SDE]\label{thm:equivalent_sde}
        Let $V:\mathbb{R}^d\times[0,T]\to\mathbb{R}^{d\times d}_{\succeq0}$ be symmetric positive semi-definite with factorization $V(t,x)=\nu(t,x)\nu(t,x)^\top$. Assume sufficient regularity for a unique weak solution. Then the modified reverse SDE
        \begin{equation}\label{eq:reverse_sde_modified}
            dY_t = \Bigl(f(Y_t,t) - \tfrac{g(t)^2I+V(Y_t,t)}{2}\,s(Y_t,t) - \tfrac12\nabla\!\cdot\!V(Y_t,t)\Bigr)\,dt + \nu(Y_t,t)\,d\bar W_t
        \end{equation}
        generates exactly the same family of marginal distributions $\{p_t\}_{t\in[0,T]}$ as the standard reverse SDE \eqref{eq:reverse_sde}.
    \end{theorem}
    This is the marginal-preservation property stated in the main text: in the exact-score limit, every admissible choice of the diffusion coefficient generates the same marginals.
    
    \begin{proof}
        The standard reverse SDE \eqref{eq:reverse_sde} has marginal density $p_t$ satisfying the Fokker--Planck equation
        \[
        \partial_t p + \nabla\cdot\bigl[(f - g^2 s)\,p\bigr] = -\frac{g^2}{2}\Delta p.
        \]
        Add $-\frac{1}{2}\nabla\cdot(\nabla\cdot(V p))$ to both sides:
        \begin{align}
            \partial_t p + \nabla\cdot\bigl[(f - g^2 s)\,p\bigr] - \tfrac{1}{2}\nabla\cdot(\nabla\cdot(V p))
            = -\tfrac{g^2}{2}\Delta p - \tfrac{1}{2}\nabla\cdot(\nabla\cdot(V p)).
        \end{align}
        Because $g$ depends only on time, $-\frac{g^2}{2}\Delta p = -\frac{1}{2}\nabla\cdot(g^2\nabla p) = -\frac{1}{2}\nabla\cdot(g^2s\,p)$. Grouping the two divergence terms on the left-hand side yields
        \begin{align}
            \nabla\cdot\bigl[(f - g^2s)\,p\bigr] + \tfrac{1}{2}\nabla\cdot(g^2s\,p) - \tfrac{1}{2}\nabla\cdot(\nabla\cdot(V p))
            = \nabla\cdot\Bigl[\bigl(f - \tfrac{g^2}{2}s\bigr)p - \tfrac{1}{2}\nabla\cdot(V p)\Bigr].
        \end{align}
        Expanding the matrix-vector divergence $\nabla\cdot(V p)$ component-wise,
        \begin{align}
            [\nabla\cdot(V p)]_i = \sum_{j}\partial_j(V_{ij}p)
            = \sum_{j}(\partial_j V_{ij})p + \sum_{j}V_{ij}s_j p
            = [\nabla\!\cdot\!V + Vs]_i\,p,
        \end{align}
        so that
        \begin{align}
            \nabla\cdot\Bigl[\bigl(f - \tfrac{g^2}{2}s\bigr)p - \tfrac{1}{2}\nabla\cdot(V p)\Bigr]
            &= \nabla\cdot\Bigl[\Bigl(f - \tfrac{g^2}{2}s - \tfrac{1}{2}Vs - \tfrac{1}{2}\nabla\!\cdot\!V\Bigr)p\Bigr] \nonumber\\
            &= \nabla\cdot\Bigl[\Bigl(f - \tfrac{g^2 I + V}{2}\,s - \tfrac{1}{2}\nabla\!\cdot\!V\Bigr)p\Bigr].
        \end{align}
        Hence the density satisfies
        \begin{align}
            \partial_t p + \nabla\cdot\Bigl[\Bigl(f - \tfrac{g^2 I + V}{2}\,s - \tfrac{1}{2}\nabla\!\cdot\!V\Bigr)p\Bigr] = -\tfrac{1}{2}\nabla\cdot(\nabla\cdot(V p)),
        \end{align}
        which is the Fokker--Planck equation corresponding to the modified SDE \eqref{eq:reverse_sde_modified}. Since the standard reverse SDE and the modified SDE share the same marginal density evolution, they generate the same family of marginal distributions.
        For state-independent $V(t)=\nu(t)^2I_d$,  $\nabla\!\cdot\!V = 0$ and \eqref{eq:reverse_sde_modified} reduces to
    \begin{equation}\label{eq:reverse_sde_time_only}
        dY_t = \Bigl(f(Y_t,t) - \tfrac{g(t)^2+\nu(t)^2}{2}\,s(Y_t,t)\Bigr)\,dt + \nu(t)\,d\bar W_t.
    \end{equation} 
    \end{proof}

\section{Discrete DDPM formulation and the two-line implementation}
\label{app:ddpm}

    This section translates the continuous-time controller of the main text into the
    discrete DDPM framework \cite{ho2020ddpm} and its SDE formulation \cite{song2021sde}, and shows that the
    modification reduces to a two-line change of the standard sampler.

    \subsection{Forward and reverse processes}
    Let $x_0\sim q(x_0)$ be data. The forward Markov chain adds Gaussian noise over
    $t=1,\dots,T$:
    \begin{equation}\label{eq:ddpm-forward}
        q(x_t\mid x_{t-1})=\N\bigl(x_t;\sqrt{1-\beta_t}\,x_{t-1},\,\beta_t I\bigr),
        \qquad
        q(x_t\mid x_0)=\N\bigl(x_t;\sqrt{\bar\alpha_t}\,x_0,\,(1-\bar\alpha_t)I\bigr),
    \end{equation}
    where $\alpha_t:=1-\beta_t$ and $\bar\alpha_t:=\prod_{s=1}^t\alpha_s$. The reverse
    posterior $q(x_{t-1}\mid x_t,x_0)$ is Gaussian with mean
    $\tilde\mu_t(x_t,x_0)=\frac{\sqrt{\bar\alpha_{t-1}}\,\beta_t}{1-\bar\alpha_t}\,x_0
    +\frac{\sqrt{\alpha_t}\,(1-\bar\alpha_{t-1})}{1-\bar\alpha_t}\,x_t$
    and variance $\tilde\beta_t=\frac{1-\bar\alpha_{t-1}}{1-\bar\alpha_t}\,\beta_t$.
    Using the reparameterization
    $x_0=(x_t-\sqrt{1-\bar\alpha_t}\,\eps)/\sqrt{\bar\alpha_t}$ and a learned noise
    network $\eps_\theta(x_t,t)$, the reverse step becomes
    \begin{equation}\label{eq:ddpm-reverse}
        x_{t-1}=\frac{1}{\sqrt{\alpha_t}}\Bigl(x_t-\frac{\beta_t}{\sqrt{1-\bar\alpha_t}}\,
        \eps_\theta(x_t,t)\Bigr)+\sigma_t z,\qquad z\sim\N(0,I).
    \end{equation}
    Two variance choices are standard: $\sigma_t^2=\beta_t$, which matches the
    continuous-time SDE directly, and $\sigma_t^2=\tilde\beta_t$, the exact posterior
    variance. Ho \emph{et al.}\ found similar experimental sample quality for these two
    fixed-variance choices \cite{ho2020ddpm}; that empirical result does not imply
    equality of their finite-step updates. Note $\tilde\beta_t<\beta_t$ strictly for every $t$ with $\beta_t>0$, since
    $1-\bar\alpha_t=(1-\bar\alpha_{t-1})+\bar\alpha_{t-1}\beta_t$ implies
    $\tilde\beta_t/\beta_t=(1-\bar\alpha_{t-1})/(1-\bar\alpha_t)<1$ whenever
    $\bar\alpha_{t-1}>0$; moreover $\tilde\beta_1=0$, and $\tilde\beta_t/\beta_t\to1$
    as $\bar\alpha_{t-1}\to0$ (large $t$). Our
    reference schedule $\nu=g$ corresponds to the first choice.

    \subsection{DDPM as Euler--Maruyama discretization of the VP-SDE}
    In continuous time the forward process is the It\^o SDE
    \begin{equation}\label{eq:ddpm-vpsde}
        dX_t=f(X_t,t)\,dt+g(t)\,dW_t,\qquad f(x,t)=-\tfrac12\beta(t)\,x,\qquad g(t)=\sqrt{\beta(t)},
    \end{equation}
    and Anderson's time reversal gives the reverse SDE
    $dY_t=\bigl[f(Y_t,t)-g(t)^2\nabla_y\log p_t(Y_t)\bigr]dt+g(t)\,d\bar W_t$. Writing the
    score in the noise-prediction parameterization,
    \begin{equation}\label{eq:ddpm-score}
        \nabla_x\log p_t(x)=-\frac{\eps_\theta(x,t)}{\sqrt{1-\bar\alpha_t}},
    \end{equation}
    one Euler--Maruyama step of the reverse SDE with $\Delta t=-1$ (i.e.\ $t\to t-1$) and
    $g^2=\beta_t$ gives
    \begin{align}
        x_{t-1}
        &=x_t+\Bigl[-\tfrac12\beta_t\,x_t-\beta_t\Bigl(-\frac{\eps_\theta(x_t,t)}
        {\sqrt{1-\bar\alpha_t}}\Bigr)\Bigr](-1)+\sqrt{\beta_t}\,z \notag\\
        &=x_t+\tfrac12\beta_t\,x_t-\frac{\beta_t}{\sqrt{1-\bar\alpha_t}}\,\eps_\theta(x_t,t)
        +\sqrt{\beta_t}\,z \notag\\
        &=\frac{1}{\sqrt{\alpha_t}}\Bigl(x_t-\frac{\beta_t}{\sqrt{1-\bar\alpha_t}}\,
        \eps_\theta(x_t,t)\Bigr)+\sqrt{\beta_t}\,z+O(\beta_t^2),
        \label{eq:ddpm-em}
    \end{align}
    where the last line absorbs $1+\tfrac12\beta_t$ into
    $1/\sqrt{\alpha_t}=1/\sqrt{1-\beta_t}\approx 1+\tfrac12\beta_t$ to first order. This
    recovers the DDPM update \eqref{eq:ddpm-reverse} up to higher-order terms in $\beta_t$,
    confirming that DDPM is the first-order discretization of the reverse VP-SDE.

    \subsection{Discretization of the controlled SDE}
    Applying the same discretization to the controlled reverse SDE
    \eqref{eq:controlled_sde} of the main text, with the frozen score
    $s_\theta(x,t)=-\eps_\theta(x,t)/\sqrt{1-\bar\alpha_t}$ and the modified drift
    coefficient $\tfrac12(g^2+\nu^2)=\tfrac12(\beta_t+\nu_t^2)$, gives
    \begin{align}
        x_{t-1}
        &=x_t+\Bigl[-\tfrac12\beta_t\,x_t-\frac{\beta_t+\nu_t^2}{2}
        \Bigl(-\frac{\eps_\theta(x_t,t)}{\sqrt{1-\bar\alpha_t}}\Bigr)\Bigr](-1)+\nu_t z \notag\\
        &=\frac{1}{\sqrt{\alpha_t}}\Bigl(x_t-\frac{\beta_t+\nu_t^2}{2\sqrt{1-\bar\alpha_t}}\,
        \eps_\theta(x_t,t)\Bigr)+\nu_t z+O(\beta_t^2).
        \label{eq:ddpm-controlled}
    \end{align}
    For $\nu_t=\sqrt{\beta_t}$ we have $(\beta_t+\nu_t^2)/2=\beta_t$ and noise standard
    deviation $\sqrt{\beta_t}$, so \eqref{eq:ddpm-controlled} reduces exactly to the
    standard DDPM update \eqref{eq:ddpm-reverse} with the continuous-time variance choice.

    \paragraph{The two-line modification.}
    To implement the controlled sampler in a DDPM codebase, change only two lines of the
    reverse step:
    \begin{enumerate}
        \item replace the score coefficient $\beta_t$ by
        $\beta_t+\dfrac{\nu_t^2-g_t^2}{2}$, where $g_t^2$ is the stock injected
        variance: $g_t^2=\beta_t$ for the continuous-time reference choice of
        \eqref{eq:ddpm-controlled}, giving $(\beta_t+\nu_t^2)/2$, and
        $g_t^2=\tilde\beta_t$ for the anchored finite-step form;
        \item replace the noise standard deviation $\sqrt{\beta_t}$ (or
        $\sqrt{\tilde\beta_t}$) by $\nu_t$.
    \end{enumerate}
    All other components ($\alpha_t$, $\bar\alpha_t$, and the noise-prediction network)
    remain unchanged. For the reduced two-parameter controller with $\nu_t^2=\alpha^2 g_t^2$ on
    $[0,t_w]$, the score coefficient becomes $\beta_t+(\alpha^2-1)g_t^2/2$---a pure
    $(1+\alpha^2)/2$ multiplier of $\beta_t$ when $g_t^2=\beta_t$, and
    $\beta_t+(\alpha^2-1)\tilde\beta_t/2$ in the anchored finite-step form, for which
    $\alpha=1$ is exactly the stock update---and the injected noise is multiplied by
    $\alpha$ on the window steps $t\le t_w T$. If a codebase uses
    $\sqrt{\tilde\beta_t}$ as its stock injected noise, the reference
    $\nu_t^2=\beta_t$ in \eqref{eq:ddpm-controlled} remains the continuous-time
    variance-choice reference but is not identical to that stock finite-step sampler;
    the anchored form is the exact-null choice there, as used in the STARLING
    experiments (Section~\ref{app:starling-signlaw}).

    \subsection{Relation to the exact DDIM family}
    DDIM provides an exact discrete non-Markovian realization of the same noise axis
    \cite{song2021ddimSI}. With
    $\hat x_0=(x_t-\sqrt{1-\bar\alpha_t}\,\eps_\theta)/\sqrt{\bar\alpha_t}$, its update is
    \begin{equation}\label{eq:ddim-exact}
        x_{t-1}=\sqrt{\bar\alpha_{t-1}}\,\hat x_0
        +\sqrt{1-\bar\alpha_{t-1}-\sigma_t^2}\,\eps_\theta(x_t,t)
        +\sigma_t z ,
    \end{equation}
    where $\sigma_t^2\le 1-\bar\alpha_{t-1}$. Substituting $\hat x_0$ shows that
    $\sigma_t^2=\tilde\beta_t$ recovers the posterior-variance DDPM update
    \eqref{eq:ddpm-reverse} exactly. For $\sigma_t^2=O(\beta_t)$, expanding
    \eqref{eq:ddim-exact} to first order in $\beta_t$, away from the singular terminal
    step, yields the controlled Euler update \eqref{eq:ddpm-controlled} with
    $\nu_t=\sigma_t$. Thus DDIM is an exact finite-step realization of its non-Markovian
    family, whereas the two-line update used here is a first-order Euler--Maruyama
    realization of the compensated continuous-time SDE; finite-step equivalence at
    arbitrary noise is not claimed.

\section{Derivation of the Wasserstein PMP}
\label{app:pmp}

\begin{proposition}[Formal PMP for frozen-score diffusion control]\label{prop:pmp}
    At a formal level, let $F$ be differentiable on $\mathcal{P}_2(\mathbb{R}^d)$. If $\nu^*$ is optimal and $(\rho^*,\psi^*)$ are the corresponding state and costate, then the triple satisfies the state, costate, and stationarity equations stated in the main text. For the quadratic penalty, stationarity reduces to a fixed-point equation for $\nu^*$ through the $\nu$-dependence of the entropy-sensitivity kernel.
\end{proposition}

This section derives the state, costate, and stationarity conditions of
Proposition~\ref{prop:pmp} by the Pontryagin maximum principle for mean-field
control on $\mathcal{P}_2(\mathbb{R}^d)$. The derivation treats the law
$\rho_t^\nu$ as the state and $u(t):=\nu(t)^2$ as the control; no perturbation
analysis of the Fokker--Planck equation is needed beyond the transport form
below.

\subsection{Transport form of the dynamics}
In the reverse-time convention of the main text, the controlled density
satisfies $\partial_t\rho=-\nabla\cdot(b_u\rho)-\tfrac{u}{2}\Delta\rho$ with
$b_u=f-\tfrac{g(t)^2+u}{2}s_\theta$. Using
$\Delta\rho=\nabla\cdot(\rho\nabla\log\rho)$, this is the continuity equation
\begin{equation}\label{eq:transport}
    \partial_t\rho=-\nabla\cdot\!\bigl(\rho\,v_u[\rho]\bigr),
    \qquad
    v_u[\rho](x,t):=f(x,t)-\tfrac{g(t)^2+u}{2}s_\theta(x,t)+\tfrac{u}{2}\nabla\log\rho(x,t),
\end{equation}
whose velocity is \emph{affine in the control}:
\begin{equation}\label{eq:velocity-affine}
    v_u[\rho]=v_0[\rho]+u\,w[\rho],
    \qquad
    w[\rho]:=-\tfrac12\bigl(s_\theta-\nabla\log\rho\bigr)=-\tfrac12\,\mathfrak{m}_t,
\end{equation}
with $\mathfrak{m}_t$ the score-mismatch field. The problem is therefore a standard
mean-field control problem: maximize
$J=F(\rho_0)-\lambda\int_0^T R(u(t))\,\mathrm{d}t$ with running cost
$R(u)=\tfrac{(u-g(t)^2)^2}{2g(t)^2}$, subject to \eqref{eq:transport}.

\subsection{Costate equation}
Let $\psi_t$ solve
\begin{equation}\label{eq:adjoint-pde}
    \partial_t\psi_t + b_u\cdot\nabla\psi_t - \tfrac{u}{2}\,\Delta\psi_t = 0,
    \qquad
    \psi_0(x) = \frac{\delta F}{\delta\rho}\!\bigl(\rho_0,\,x\bigr),
\end{equation}
the $L^2(dx)$ adjoint of the linearized state operator
$\mathcal{A}_u[\rho]:=-\nabla\cdot(b_u\rho)-\tfrac{u}{2}\Delta\rho$, with
terminal condition at $t=0$ (the terminal time of the reverse process).
Indeed, any density $\sigma$ and any path $\psi_t$,
\[
\int_0^T\!\!\int \psi\,\bigl(\partial_t\sigma-\mathcal{A}_u[\sigma]\bigr)\,dx\,dt
=\Bigl[\int\psi\sigma\,dx\Bigr]_{0}^{T}
-\int_0^T\!\!\int \sigma\,\bigl(\partial_t\psi+b_u\cdot\nabla\psi-\tfrac{u}{2}\Delta\psi\bigr)\,dx\,dt,
\]
by integration by parts in $t$ and twice in $x$. Hence \eqref{eq:adjoint-pde} is precisely the
condition that the first variation of the objective admits the Hamiltonian
representation below, and the terminal layer at $t=0$ contributes
$\psi_0=\delta F/\delta\rho$.

\subsection{Pointwise maximization}
The PMP Hamiltonian is
\begin{equation}\label{eq:hamiltonian-si}
    \mathcal{H}(\rho,\psi,u,t):=-\bigl\langle\psi,\,\mathcal{A}_u[\rho]\bigr\rangle-\lambda\,R(u),
\end{equation}
where the overall minus sign relative to the forward-time convention reflects
that the costate transports information from $t=0$ backward to $t=T$. The
optimal control maximizes $\mathcal{H}$ pointwise in $u$ along the optimal
state--costate trajectory. Integration by parts gives
\begin{equation}\label{eq:ibp}
    -\bigl\langle\psi,\mathcal{A}_u[\rho]\bigr\rangle
    =-\int b_u\cdot\nabla\psi\,\rho\,\mathrm{d}x+\frac{u}{2}\int\psi\,\Delta\rho\,\mathrm{d}x
    =-\int b_u\cdot\nabla\psi\,\rho\,\mathrm{d}x-\frac{u}{2}\int\nabla\log\rho\cdot\nabla\psi\,\rho\,\mathrm{d}x.
\end{equation}
Substituting $b_u=f-\tfrac{g^2+u}{2}s_\theta$, the $u$-dependent part is
\begin{equation}\label{eq:u-dependent}
    \frac{u}{2}\int s_\theta\cdot\nabla\psi\,\rho\,\mathrm{d}x-\frac{u}{2}\int\nabla\log\rho\cdot\nabla\psi\,\rho\,\mathrm{d}x
    =\frac{u}{2}\int\nabla\psi\cdot\bigl(s_\theta-\nabla\log\rho\bigr)\,\rho\,\mathrm{d}x
    =\frac{u}{2}\,S_\nu(t),
\end{equation}
with $S_\nu(t)$ the entropy sensitivity kernel \eqref{eq:kernel}. Hence, up to
$u$-independent terms,
\begin{equation}\label{eq:hamiltonian-reduced}
    \mathcal{H}(\rho,\psi,u,t)=\frac{u}{2}\,S_\nu(t)-\lambda\,\frac{\bigl(u-g(t)^2\bigr)^2}{2g(t)^2},
\end{equation}
which is strictly concave in $u$
($\partial^2\mathcal{H}/\partial u^2=-\lambda/g(t)^2<0$). Pointwise
maximization over $u\in[\nu_{\min}^2,\nu_{\max}^2]$ gives
\begin{equation}\label{eq:stationarity-si}
    u^*(t)=g(t)^2+\frac{g(t)^2}{2\lambda}\,S_{\nu^*}(t),
\end{equation}
projected onto $[\nu_{\min}^2,\nu_{\max}^2]$; this is \eqref{eq:stationarity}.
Since the kernel is evaluated along the controlled state $\rho^{\nu^*}$ and
costate $\psi^{\nu^*}$, stationarity is a fixed-point equation
$\nu^*=\mathcal{T}[\nu^*]$ with $\mathcal{T}$ as in \eqref{eq:fixed_point_map}.
\hfill$\square$

\begin{remark}[From formal stationarity to first-order fixed points]
    The computation above is a formal first-order stationarity derivation and
    does not by itself prove existence or global optimality of a maximizer.
    Under the additional large-$\lambda$ hypotheses of
    Sections~\ref{app:gaussian} and~\ref{app:energy}, the fixed-point map has
    a unique fixed point in the contraction region, attained by Picard
    iteration. This establishes convergence to a first-order fixed point, not
    by itself a global-optimality certificate. An independent first-order
    derivation of the same stationarity formula, by Fokker--Planck
    perturbation around the reference schedule, is given in
    Section~\ref{app:fp}.
\end{remark}

    \section{Fokker--Planck linearization: an exact derivation of the PMP kernel}
    \label{app:fp}

       Fix an admissible schedule $\nu$ and a perturbation direction $h$, set
    $\nu_\eps(t):=\nu(t)+\eps h(t)$, and define the density response
    $\delta\rho_t:=\frac{d}{d\eps}\rho_t^{\nu_\eps}\big|_{\eps=0}$. Because the frozen
    score makes the Fokker--Planck operator affine in the density, $\delta\rho_t$
    satisfies a closed linear equation, derived next; pairing it with the costate then
    yields the exact PMP kernel $S_\nu$ directly, without any Wasserstein geometry.

    \paragraph{Drift term.} Since $b^{\nu_\eps}=f-\frac{g^2+(\nu+\eps h)^2}{2}s_\theta$,
    differentiation at $\eps=0$ gives
    \[
    \partial_\eps b^{\nu_\eps}|_{\eps=0}=-\nu(t)h(t)\,s_\theta(y,t),
    \]
    so the linearized drift contribution to $\partial_t\delta\rho_t$ is
    \[
    -\nabla\cdot(b^\nu\,\delta\rho_t)
    +\nabla\cdot\!\bigl(\nu h\,s_\theta\,\rho_t^\nu\bigr).
    \]

    \paragraph{Diffusion term.}
    \[
        \frac{d}{d\eps}\Bigl[-\frac{(\nu+\eps h)^2}{2}\Delta\rho^{\nu_\eps}\Bigr]_{\eps=0}
        =-\nu h\,\Delta\rho_t^\nu-\frac{\nu^2}{2}\Delta\delta\rho_t .
    \]

    \paragraph{Collecting the forcing.} The $\delta\rho_t$-homogeneous terms constitute
    $\mathcal{A}_{\nu^2}[\delta\rho_t]$; the remainder is the forcing. Using
    $\Delta\rho_t^\nu=\nabla\cdot(\rho_t^\nu\nabla\log\rho_t^\nu)$, the forcing becomes
    \begin{equation}\label{eq:fp-forcing}
        \mathcal{F}_t=\nu h\,\nabla\cdot\!\bigl(s_\theta\,\rho_t^\nu\bigr)
        -\nu h\,\nabla\cdot\!\bigl(\rho_t^\nu\nabla\log\rho_t^\nu\bigr)
        =\nu(t)h(t)\,\nabla\cdot\!\bigl(\mathfrak{m}_t^\nu(y)\,\rho_t^\nu(y)\bigr),
        \qquad \mathfrak{m}_t^\nu:=s_\theta-\nabla\log\rho_t^\nu ,
    \end{equation}
    giving the linearized Fokker--Planck equation
    \begin{equation}\label{eq:fp-linearized-controlled}
        \partial_t\delta\rho_t=\mathcal{A}_{\nu^2}[\delta\rho_t]
        +\nu(t)h(t)\,\nabla\cdot\!\bigl(\mathfrak{m}_t^\nu\,\rho_t^\nu\bigr),
        \qquad \delta\rho_T=0 .
    \end{equation}

    \paragraph{Duality.} Pair \eqref{eq:fp-linearized-controlled} with the costate
    $\psi_t^\nu$ of \eqref{eq:adjoint-pde} at control $u=\nu^2$. With the formal adjoint
    $\mathcal{A}_{\nu^2}^*[\psi]=b^\nu\cdot\nabla\psi-\frac{\nu^2}{2}\Delta\psi$,
    integration by parts gives
    $\int\psi\,\mathcal{A}_{\nu^2}[\delta\rho]\,dy=\int\delta\rho\,\mathcal{A}_{\nu^2}^*[\psi]\,dy$,
    and the temporal product rule yields
    \[
        \frac{d}{dt}\int\psi_t^\nu\,\delta\rho_t\,dy
        =\int\bigl(\partial_t\psi_t^\nu+\mathcal{A}_{\nu^2}^*[\psi_t^\nu]\bigr)\delta\rho_t\,dy
        +\int\psi_t^\nu\,\mathcal{F}_t\,dy .
    \]
    The backward Kolmogorov equation \eqref{eq:adjoint-pde} was chosen precisely to
    annihilate the first term. Integrating from $0$ to $T$, applying $\delta\rho_T=0$ and
    $\int\psi_0^\nu\,\delta\rho_0\,dy=\frac{d}{d\eps}F(\rho_0^{\nu_\eps})|_{\eps=0}$, and
    integrating the forcing term by parts in space
    ($\int\psi\,\nabla\cdot(\mathfrak{m}_t^\nu\rho_t^\nu)\,dy=-\int\nabla\psi\cdot \mathfrak{m}_t^\nu\rho_t^\nu\,dy$):
    \[
        \frac{d}{d\eps}F(\rho_0^{\nu_\eps})\Big|_{\eps=0}
        =-\int_0^T\!\!\int\psi_t^\nu\,\mathcal{F}_t\,dy\,dt
        =\int_0^T h(t)\,\nu(t)\int_{\R^d}\nabla\psi_t^\nu(y)\cdot \mathfrak{m}_t^\nu(y)\,
        \rho_t^\nu(y)\,dy\,dt .
    \]
    Since $h$ is arbitrary, the $L^2$-gradient of $F$ with respect to $\nu$ is
    $\nu(t)\,S_\nu(t)$, with the PMP kernel
    $S_\nu(t)=\int\nabla\psi_t^\nu\cdot(s_\theta-\nabla\log\rho_t^\nu)\,\rho_t^\nu\,dy$ of
    Proposition~\ref{prop:pmp}; stationarity of $J=F-\lambda\int R$ then yields exactly
    \eqref{eq:stationarity-si}.

\section{The Gaussian case ($K=1$): exact solution, contraction, and validation}
    \label{app:gaussian}

    This section treats the one-component Gaussian model completely and in
    closed form. Section~\ref{app:k1-motivation} explains why $K=1$ is the
    exact laboratory of the paper; Section~\ref{app:k1-setup} fixes the
    model, the notation, and the time convention;
    Section~\ref{app:k1-gaussian} derives the controlled mean and variance;
    Section~\ref{app:k1-kernel} derives the costate and the exact kernel;
    Section~\ref{app:k1-contraction} proves Theorem~\ref{thm:gaussian}
    (contraction of the Picard map) with fully explicit constants;
    Section~\ref{app:riccati} integrates the scalar system in closed form
    and derives the true PMP kernel at the reference control, isolating its
    sign law and its late-reverse envelope; and
    Section~\ref{app:k1validation} validates the particle solver of
    Algorithm~\ref{alg:particle} against the exact solution.

    \begin{algorithm}[!t]
        \caption{Iterative particle fixed point (Picard iteration on the schedule)}\label{alg:particle}
        \begin{algorithmic}[1]
            \Require Frozen score $s_\theta$, reference $g(t)$, penalty $\lambda$, admissible bounds $\nu_{\min},\nu_{\max}$, particle count $N$, iteration budget $N_{\mathrm{iter}}$, time grid $0=t_0<\dots<t_M=T$, tolerance $\mathrm{tol}$.
            \State Initialize $\nu^{(0)}(t_j)=g(t_j)$. Partition the particle indices into two halves $\mathcal I_1,\mathcal I_2$; let $\mathcal I_{-a}$ denote the complement of $\mathcal I_a$.
            \For{$n=0,1,\dots,N_{\mathrm{iter}}-1$}
            \State \textbf{Forward (controlled).} Simulate $N$ trajectories of \eqref{eq:controlled_sde} with schedule $\nu^{(n)}$.
            \For{$a\in\{1,2\}$}
            \State \textbf{Fit fold.} Fit auxiliary density $\hat\rho_t^{(n,a)}$ on particles $i\in\mathcal I_a$; set $s_{\rm ctrl}^{(n,a)}=\nabla\log\hat\rho_t^{(n,a)}$.
            \State \textbf{Backward regression.} On $i\in\mathcal I_a$, train $\hat\psi^{(n,a)}(x,t_j)$ by least squares on $\bigl(X_{t_j}^{(i)},Y_0^{(i)}\bigr)$, where $Y_0^{(i)}=-(1+\log\hat\rho_0^{(n,a)}(X_0^{(i)}))$, representing $\psi_{t_j}(x)=\E[Y_0\mid X_{t_j}=x]$.
            \State \textbf{Evaluation fold.} Estimate
            \[
            \hat S_{\nu^{(n)}}^{(a)}(t_j) = \frac{1}{|\mathcal I_{-a}|}\sum_{i\in\mathcal I_{-a}} \nabla\hat\psi^{(n,a)}(X_{t_j}^{(i)},t_j)\cdot\bigl(s_\theta-s_{\rm ctrl}^{(n,a)}\bigr)(X_{t_j}^{(i)},t_j).
            \]
            \EndFor
            \State \textbf{Fold average.} $\hat S_{\nu^{(n)}}(t_j)=\frac12\bigl[\hat S_{\nu^{(n)}}^{(1)}(t_j)+\hat S_{\nu^{(n)}}^{(2)}(t_j)\bigr]$.
            \State \textbf{Projected stationarity update.} $\bigl(\nu^{(n+1)}(t_j)\bigr)^2 = \Pi_{[\nu_{\min}^2,\nu_{\max}^2]}\!\left[g(t_j)^2 + \frac{g(t_j)^2}{2\lambda}\hat S_{\nu^{(n)}}(t_j)\right]$.
            \State \textbf{Convergence check.} If $\|\nu^{(n+1)}-\nu^{(n)}\|_{L^2}<\mathrm{tol}$, break.
            \EndFor
            \State \Return $\nu^*(t_j)=\nu^{(n+1)}(t_j)$.
        \end{algorithmic}
    \end{algorithm}

    \subsection{Motivation: why $K=1$ is the exact laboratory}\label{app:k1-motivation}
    The general results of this paper---the PMP stationarity condition, the
    fixed-point solver, and the contraction guarantee---are proved under
    structural hypotheses. The single-Gaussian model is the one place where
    every object of the theory can be computed \emph{exactly}, with no
    particle approximation and no closure assumption: the controlled law
    stays Gaussian, the costate stays quadratic, and the entropy-sensitivity
    kernel reduces to a scalar formula. This serves three purposes. First,
    it is the ground truth against which the particle solver is validated
    (Section~\ref{app:k1validation}). Second, it exhibits the two central
    structural phenomena of the paper---the boost/damp sign law and the leading
    $m(t)^2\sigma_0^2/\Sigma_t^4$ envelope, which reduces to $m(t)^2$ in the
    validated $\sigma_0=1$ testbed---in closed form, so the reader can
    see \emph{where they come from} rather than taking them on faith.

    \subsection{Setup: model, frozen score, and conventions}\label{app:k1-setup}
    Assume $p_0(y)=\mathcal N(y;\mu_0,\sigma_0^2 I)$. For the VP schedule
    with $f(x,t)=-\frac12\beta(t)x$ and $g(t)=\sqrt{\beta(t)}$, the forward
    marginal is Gaussian with covariance $\Sigma_t=\Sigma_t^2 I$, where
    \begin{equation}\label{eq:vp-variance}
        \Sigma_t^2=m(t)^2\sigma_0^2+v(t),\qquad
        m(t)=\exp\!\Bigl(-\frac12\int_0^t\beta(s)\,ds\Bigr),\qquad
        v(t)=\int_0^t\beta(s)\Bigl(\frac{m(t)}{m(s)}\Bigr)^{\!2}ds .
    \end{equation}
    The frozen score is the exact score of the same Gaussian with a
    mismatched variance $\Sigma_t'^2=\Sigma_t^2+\delta(t)$:
    \begin{equation}\label{eq:frozen-score-k1}
        s_\theta(x,t)=-\Sigma_t'^{-1}\bigl(x-m(t)\mu_0\bigr),\qquad
        \Sigma_t':=\Sigma_t+\delta(t)I .
    \end{equation}
    The controlled reverse SDE with noise amplitude $\nu(t)$ is
    \begin{equation}\label{eq:controlled-sde-k1}
        dY_t=\Bigl(f(Y_t,t)-\frac{\beta(t)+\nu^2(t)}{2}\,s_\theta(Y_t,t)\Bigr)\,dt+\nu(t)\,d\bar W_t,
        \qquad Y_T\sim p_T ,
    \end{equation}
    and because both $f$ and $s_\theta$ are affine in $x$, its drift is
    affine:
    \begin{equation}\label{eq:affine-drift}
        b_\nu(x,t)=A_\nu(t)x+c_\nu(t),
    \end{equation}
    with
    \begin{equation}\label{eq:A-c-defs}
        A_\nu(t)=-\frac12\beta(t)I+\frac{\beta(t)+\nu^2(t)}{2}\Sigma_t'^{-1},\qquad
        c_\nu(t)=-\frac{\beta(t)+\nu^2(t)}{2}\Sigma_t'^{-1}m(t)\mu_0.
    \end{equation}

    \paragraph{Conventions.} Throughout this section the dot denotes
    $d/dt$ in the noising time $t\in[0,T]$. The controlled dynamics runs
    backward, so every ODE below carries its datum at $t=T$ (density
    variables) or $t=0$ (costate variables) and is integrated inward from
    the datum; where the forward clock $\tau=T-t$ is used for numerical
    integration, the time-reversed object is given its own name
    (Section~\ref{app:riccati}). As for notation,
    $\Sigma_t,\Sigma_t',\Sigma_t^\nu$ are covariance matrices and the
    squared symbols $\Sigma_t^2,\Sigma_t'^2,\Sigma_t^{\nu,2}$ are scalar
    isotropic variances, with $\Sigma_t=\Sigma_t^2 I$,
    $\Sigma_t'=\Sigma_t'^2 I$, $\Sigma_t^\nu=\Sigma_t^{\nu,2}I$; primes mark
    the frozen/surrogate model and the superscript $\nu$ the controlled law.
    In particular $\Sigma_t'^{-1}$ in the frozen score is the inverse
    covariance, i.e.\ $(\Sigma_t'^2)^{-1}I$.

    \subsection{Gaussian preservation: the controlled mean and variance}\label{app:k1-gaussian}
    \begin{lemma}[Gaussian preservation and exact mean]\label{lem:gauss_pres}
        For any bounded measurable $\nu:[0,T]\to\mathbb{R}_+$ the controlled reverse density
        $\rho_t^\nu$ is Gaussian, $\rho_t^\nu=\mathcal N(\mu_t^\nu,\Sigma_t^\nu)$, with
        \begin{equation}\label{eq:mean_cov_ode}
            \dot\mu_t^\nu=A_\nu(t)\mu_t^\nu+c_\nu(t),\qquad
            \dot\Sigma_t^\nu=A_\nu(t)\Sigma_t^\nu+\Sigma_t^\nu A_\nu(t)^\top-\nu^2(t)I,
        \end{equation}
        and terminal condition $\mu_T^\nu=m(T)\mu_0$, $\Sigma_T^\nu=\Sigma_T^2I$ (or the prior).
        Moreover, since $\dot m(t)=-\frac12\beta(t)m(t)$ for the VP schedule,
        the mean is independent of the control:
        $\mu_t^\nu=m(t)\mu_0$ for every $t\in[0,T]$.
    \end{lemma}
    \begin{proof}
        Affine drift with constant diffusion preserves Gaussianity: substituting the
        Gaussian ansatz into the Fokker--Planck equation and matching the first two
        moments gives \eqref{eq:mean_cov_ode}. For the mean,
        $A_\nu(t)m(t)\mu_0+c_\nu(t)=-\frac12\beta(t)m(t)\mu_0=\dot m(t)\mu_0$, so
        $m(t)\mu_0$ solves the same linear ODE with the same terminal condition, and
        uniqueness gives $\mu_t^\nu=m(t)\mu_0$.
    \end{proof}

    In the isotropic scalar case $\Sigma_t^\nu=\Sigma_t^{\nu,2}I$, the
    covariance ODE reduces to the scalar \emph{controlled variance ODE}
    \begin{equation}\label{eq:variance_ode}
        \dot\Sigma_t^{\nu,2}=2A_\nu(t)\Sigma_t^{\nu,2}-\nu^2(t)
        =\Bigl(-\beta(t)+\frac{\beta(t)+\nu^2(t)}{\Sigma_t'^2}\Bigr)\Sigma_t^{\nu,2}-\nu^2(t),
        \qquad \Sigma_T^{\nu,2}=\Sigma_T^2 .
    \end{equation}
    At $\nu=g$ and $\delta=0$ this reduces to the forward VP variance ODE
    $\dot\Sigma_t^2=\beta(t)(1-\Sigma_t^2)$, as it must: at zero mismatch the
    controlled law at $\nu=g$ \emph{is} the forward marginal $p_t$.
    For constant mismatch $\delta$ the ratio
    $y(t):=\Sigma_t^{\nu,2}/\Sigma_t'^2$ satisfies a scalar linear ODE,
    derived as \eqref{eq:ratio-ode} below.

    \subsection{Costate and kernel}\label{app:k1-kernel}
    For the entropy reward, the terminal condition is
    $\psi_0^\nu(x)=-(1+\log\rho_0^\nu(x))$. By Lemma~\ref{lem:gauss_pres},
    $\rho_t^\nu$ is Gaussian for every $t$; in particular $\log\rho_0^\nu$
    is quadratic, and the backward equation preserves
    quadraticity, with scalar $a_\nu(t)$, vector
    $e_\nu(t)\in\mathbb{R}^d$, and symmetric matrix
    $Q^\nu(t)\in\mathbb{R}^{d\times d}$:
    \begin{equation}\label{eq:quadratic-ansatz}
        \psi_t^\nu(x)=a_\nu(t)+e_\nu(t)^\top x-\frac12x^\top Q^\nu(t)x,
        \qquad Q^\nu(t)\prec0 .
    \end{equation}
    Inserting the ansatz into the backward Kolmogorov equation---the costate
    equation \eqref{eq:adjoint-pde} of Section~\ref{app:pmp}
    \cite[Ch.~5, \S7, Theorem~7.6]{karatzasshreve}---and matching
    coefficients of the quadratic form yields the backward Riccati equation
    \begin{equation}\label{eq:riccati-ode}
        \dot Q^\nu + A_\nu^\top Q^\nu + Q^\nu A_\nu = 0,\qquad Q^\nu(0)=-(\Sigma_0^\nu)^{-1},
    \end{equation}
    which is linear in $Q^\nu$ and solved by conjugation with the
    fundamental matrix $\Phi_\nu$ of the affine drift,
    \begin{equation}\label{eq:riccati-solution}
        Q^\nu(t)=\Phi_\nu(0,t)^\top Q^\nu(0)\,\Phi_\nu(0,t),\qquad
        \partial_t\Phi_\nu(t,s)=A_\nu(t)\Phi_\nu(t,s),\quad \Phi_\nu(s,s)=I .
    \end{equation}
    In the scalar isotropic case $Q^\nu(t)=q_\nu(t)I$ with
    $\dot q_\nu+2A_\nu(t)q_\nu=0$ and $q_\nu(0)=-1/\Sigma_0^{\nu,2}$; in
    particular $q_\nu(t)<0$ for all $t$, since the sign is preserved by the
    scalar linear flow.
    The spatial gradient is linear, $\nabla\psi_t^\nu(x)=e_\nu(t)-Q^\nu(t)x$,
    and a crucial identity collapses it to a centered form:
    \begin{equation}\label{eq:b-Q-mu}
        e_\nu(t)=Q^\nu(t)\mu_t^\nu\quad\Longrightarrow\quad
        \nabla\psi_t^\nu(x)=-Q^\nu(t)\bigl(x-\mu_t^\nu\bigr).
    \end{equation}
    The score-mismatch field is likewise centered,
    \begin{equation}\label{eq:mismatch-field-k1}
        \mathfrak{m}_t^\nu(x):=s_\theta(x,t)-\nabla\log\rho_t^\nu(x)
        =\bigl((\Sigma_t^\nu)^{-1}-\Sigma_t'^{-1}\bigr)\bigl(x-m(t)\mu_0\bigr),
    \end{equation}
    so the kernel $S_\nu(t)=\int\nabla\psi_t^\nu\cdot \mathfrak{m}_t^\nu\,\rho_t^\nu\,dx$
    is a Gaussian expectation of a quadratic form, evaluated by the trace
    rule:
    \[
        S_\nu(t)=\operatorname{tr}\!\Bigl[Q^\nu(t)\bigl(\Sigma_t'^{-1}-(\Sigma_t^\nu)^{-1}\bigr)\Sigma_t^\nu\Bigr].
    \]
    In the scalar isotropic case this gives the exact kernel in closed
    form:
    \begin{equation}\label{eq:scalar_kernel}
        \boxed{\;S_\nu(t)=d\cdot q_\nu(t)\cdot\frac{\Sigma_t^{\nu,2}-\Sigma_t'^2}{\Sigma_t'^2}\;}
    \end{equation}
    \subsection{Contraction of the Picard map}\label{app:k1-contraction}
    \begin{theorem}[Gaussian contraction]\label{thm:gaussian}
        There exists $\lambda_0>0$, depending on $\sigma_0,T$, $\|\delta\|_\infty$, and the admissible bounds $(\nu_{\min},\nu_{\max})$, such that for all $\lambda>\lambda_0$ the map $\mathcal{T}$ leaves a ball around $\nu=g$ in $\mathcal U$ invariant and is a contraction on it, with constant $\kappa=O(1/\lambda)<1$.
    \end{theorem}
    We prove Theorem~\ref{thm:gaussian}: for $\lambda$ above an explicit
    threshold, the fixed-point map \eqref{eq:fixed_point_map} is a
    contraction on the admissible set $\mathcal U$ in $L^2([0,T])$. The
    proof chains three sensitivities---variance, costate, kernel---each
    obtained from the explicit solution formulas of
    Sections~\ref{app:k1-gaussian}--\ref{app:k1-kernel}, and then closes
    with the projection and the square root. All constants are explicit.

    \paragraph{Step 0: nondegeneracy constants.}
    The estimates need a uniform positive floor under the frozen variance.
    With $\delta_{\max}:=\|\delta\|_\infty$ and
    $\underline\Sigma^2:=\inf_{t\in[0,T]}\Sigma_t^2$, define
    \begin{equation}\label{eq:sigmaprime-def}
        \underline\sigma'^2:=\underline\Sigma^2-\delta_{\max}>0,\qquad
        M_A:=\frac{\beta_{\max}+\nu_{\max}^2}{2}
        \max\Bigl\{1,\frac{1}{\underline\sigma'^2}\Bigr\}.
    \end{equation}
    Here $\underline\Sigma^2$ is explicit:
    integrating the forward variance ODE
    $\dot\Sigma_t^2=\beta(t)(1-\Sigma_t^2)$ gives
    $\Sigma_t^2=1+(\sigma_0^2-1)m(t)^2$ exactly, so
    \begin{equation}\label{eq:Sigma-underline}
        \underline\Sigma^2=\min\{\sigma_0^2,\Sigma_T^2\}\ge\min\{\sigma_0^2,1\}.
    \end{equation}
    Also define
    \begin{equation}\label{eq:sigma-max-min}
        \sigma_{\max}^2:=e^{2M_AT}\bigl(\max\{1,\sigma_0^2,\Sigma_T^2\}+\nu_{\max}^2T\bigr),\qquad
        \sigma_{\min,0}^2:=\min\Bigl\{\lambda_{\min}(\Sigma_T^\nu),\,\frac{\nu_{\min}^2}{2M_A}\Bigr\}.
    \end{equation}
    Then $M_A$ bounds $\|A_\nu(t)\|$ uniformly: since
    $\Sigma_t'^2=\Sigma_t^2+\delta(t)\ge\underline\Sigma^2-\delta_{\max}
    =\underline\sigma'^2$,
    \[
        |A_\nu(t)|=\Bigl|{-}\frac{\beta(t)}{2}+\frac{\beta(t)+\nu^2(t)}{2\Sigma_t'^2}\Bigr|
        \le\max\Bigl\{\frac{\beta_{\max}}{2},\,
        \frac{\beta_{\max}+\nu_{\max}^2}{2\,\underline\sigma'^2}\Bigr\}
        \le M_A
    \]
    (whichever of the two terms dominates). Consequently the fundamental
    matrix obeys $\|\Phi_\nu(t,s)\|\le e^{M_A|t-s|}$, and the variance
    ODE integrated in the forward clock $s=T-t$ gives the two-sided
    sandwich: $\|\Sigma_t^\nu\|\le\sigma_{\max}^2$ (Gr\"onwall upward from
    the terminal datum), and
    \[
        \Sigma_t^\nu\succeq\Bigl[\lambda_{\min}(\Sigma_T^\nu)\,e^{-2M_A(T-t)}
        +\frac{\nu_{\min}^2}{2M_A}\bigl(1-e^{-2M_A(T-t)}\bigr)\Bigr]I
        \succeq\sigma_{\min,0}^2 I ,
    \]
    a convex combination of $\lambda_{\min}(\Sigma_T^\nu)$ and
    $\nu_{\min}^2/(2M_A)$. For the exact forward terminal marginal
    $\lambda_{\min}(\Sigma_T^\nu)=\Sigma_T^2=m(T)^2\sigma_0^2+v(T)$
    ($=1$ when $\sigma_0=1$), and for a standard Gaussian prior it is $1$.
    All three constants of \eqref{eq:sigmaprime-def}--\eqref{eq:sigma-max-min}
    depend only on $(T,\sigma_0,\|\delta\|_\infty,\nu_{\min},\nu_{\max},
    \beta_{\max})$.

    \paragraph{Step 1: variance sensitivity (Gr\"onwall).}
    Fix $\nu_1,\nu_2\in\mathcal U$ and write
    $\Delta\Sigma_t:=\Sigma_t^{\nu_1}-\Sigma_t^{\nu_2}$. Subtracting the
    variance ODEs \eqref{eq:variance_ode}, the difference satisfies the
    linear equation
    \[
        \dot{\Delta\Sigma}_t=2A_{\nu_1}(t)\Delta\Sigma_t
        +2\bigl(A_{\nu_1}(t)-A_{\nu_2}(t)\bigr)\Sigma_t^{\nu_2}
        -\bigl(\nu_1^2(t)-\nu_2^2(t)\bigr)I,\qquad \Delta\Sigma_T=0 ,
    \]
    and variation of constants gives the integral form
    \[
        \Delta\Sigma_t=\int_t^T\Phi_{\nu_1}(t,s)\Bigl[
        \bigl(\nu_1^2(s)-\nu_2^2(s)\bigr)I
        -2\bigl(A_{\nu_1}(s)-A_{\nu_2}(s)\bigr)\Sigma_s^{\nu_2}\Bigr]\Phi_{\nu_1}(t,s)^\top ds .
    \]
    Since
    $\|A_{\nu_1}-A_{\nu_2}\|=\frac{|\nu_1^2-\nu_2^2|}{2\Sigma_t'^2}
    \le\frac{\|\nu_1^2-\nu_2^2\|_{L^\infty}}{2\,\underline\sigma'^2}$,
    taking norms and using $\|\Phi_{\nu_1}\|\le e^{M_AT}$,
    $\|\Sigma^{\nu_2}\|\le\sigma_{\max}^2$ yields, in both $L^\infty$ and
    $L^1$ form,
    \[
        \|\Delta\Sigma_t\|\le
        \frac{e^{2M_AT}-1}{2M_A}\Bigl(\frac{\sigma_{\max}^2}{\underline\sigma'^2}+1\Bigr)
        \|\nu_1^2-\nu_2^2\|_{L^\infty}
        =:C_\Sigma^{(0)}\|\nu_1^2-\nu_2^2\|_{L^\infty},
    \]
    \[
        \|\Delta\Sigma_t\|\le
        e^{2M_AT}\Bigl(\frac{\sigma_{\max}^2}{\underline\sigma'^2}+1\Bigr)
        \|\nu_1^2-\nu_2^2\|_{L^1}
        =:C_\Sigma^{(1)}\|\nu_1^2-\nu_2^2\|_{L^1}.
    \]
    $C_\Sigma^{(0)},C_\Sigma^{(1)}$ depend only on
    $(T,\sigma_0,\|\delta\|_\infty,\nu_{\max},\beta_{\max})$ through the
    Step-0 constants.

    \paragraph{Step 2: costate sensitivity (fundamental matrix).}
    By the Riccati solution \eqref{eq:riccati-solution},
    $\|Q^\nu(t)\|\le e^{2M_AT}/\sigma_{\min,0}^2=:\bar q$. The sensitivity
    of $Q^\nu$ has two channels. First, the fundamental matrices differ by
    variation of constants:
    \[
        \|\Phi_{\nu_1}(0,t)-\Phi_{\nu_2}(0,t)\|
        \le\frac{e^{2M_AT}}{2\,\underline\sigma'^2}\,\|\nu_1^2-\nu_2^2\|_{L^1}
    \]
    (and the same bound with $T\|\cdot\|_{L^\infty}$ in place of
    $\|\cdot\|_{L^1}$). Second, the terminal covariances differ: the
    inverse map $X\mapsto X^{-1}$ is Lipschitz on
    $X\succeq\sigma_{\min,0}^2 I$ with constant
    $1/(\sigma_{\min,0}^2)^2$, so
    \[
        \|Q^{\nu_1}(0)-Q^{\nu_2}(0)\|
        =\|(\Sigma_0^{\nu_1})^{-1}-(\Sigma_0^{\nu_2})^{-1}\|
        \le\frac{\|\Sigma_0^{\nu_1}-\Sigma_0^{\nu_2}\|}{(\sigma_{\min,0}^2)^2}
        \le\frac{C_\Sigma^{(1)}\,\|\nu_1^2-\nu_2^2\|_{L^1}}{(\sigma_{\min,0}^2)^2}.
    \]
    Collecting both channels through \eqref{eq:riccati-solution},
    \[
        \|Q^{\nu_1}(t)-Q^{\nu_2}(t)\|\le
        \Bigl(\frac{e^{3M_AT}}{\underline\sigma'^2\,\sigma_{\min,0}^2}
        +\frac{e^{2M_AT}C_\Sigma^{(1)}}{(\sigma_{\min,0}^2)^2}\Bigr)
        \|\nu_1^2-\nu_2^2\|_{L^1}
        =:C_Q^{(1)}\|\nu_1^2-\nu_2^2\|_{L^1},
    \]
    \[
        \|Q^{\nu_1}(t)-Q^{\nu_2}(t)\|\le
        \Bigl(\frac{e^{3M_AT}T}{\underline\sigma'^2\,\sigma_{\min,0}^2}
        +\frac{e^{2M_AT}C_\Sigma^{(0)}}{(\sigma_{\min,0}^2)^2}\Bigr)
        \|\nu_1^2-\nu_2^2\|_{L^\infty}
        =:C_Q^{(0)}\|\nu_1^2-\nu_2^2\|_{L^\infty}.
    \]
    $C_Q^{(0)},C_Q^{(1)}$ depend only on the Step-0 constants. Note that
    the $C_\Sigma^{(i)},C_Q^{(i)}$ are Lipschitz constants with respect to
    the \emph{squared} schedules; the conversion to $\|\nu_1-\nu_2\|$ is
    carried out explicitly in Step 4.

    \paragraph{Step 3: kernel sensitivity (product rule).}
    Write the kernel \eqref{eq:scalar_kernel} as $S_\nu(t)=d\,F_1(\nu)\,F_2(\nu)$ with
    \[
        F_1(\nu):=q_\nu(t),\qquad
        F_2(\nu):=\frac{\Sigma_t^{\nu,2}-\Sigma_t'^2}{\Sigma_t'^2},
    \]
    and set $\sigma_{p,\max}^2:=\sup_t\Sigma_t'^2\le\sigma_0^2+\sup_t v(t)+\delta_{\max}$. Then
    uniformly in $\nu\in\mathcal{U}$ and $t\in[0,T]$,
    \[
        |F_1(\nu)|\le\bar q,\qquad
        |F_2(\nu)|\le R_2:=\frac{\sigma_{\max}^2+\sigma_{p,\max}^2}{\underline\sigma'^2},
    \]
    and the two factors are Lipschitz in the squared schedule by Steps 1--2:
    $|F_1(\nu_1)-F_1(\nu_2)|\le C_Q^{(i)}\|\nu_1^2-\nu_2^2\|_{L^i}$ and
    $|F_2(\nu_1)-F_2(\nu_2)|\le (C_\Sigma^{(i)}/\underline\sigma'^2)\,
    \|\nu_1^2-\nu_2^2\|_{L^i}$ for $i\in\{1,\infty\}$. The product rule
    $|F_1F_2-G_1G_2|\le|F_1||F_2-G_2|+|G_2||F_1-G_1|$ therefore gives,
    pointwise in $t$,
    \[
        |S_{\nu_1}(t)-S_{\nu_2}(t)|
        \le d\Bigl(C_Q^{(0)}R_2+\frac{\bar q\,C_\Sigma^{(0)}}{\underline\sigma'^2}\Bigr)
        \|\nu_1^2-\nu_2^2\|_{L^\infty}
        =:D_0\,\|\nu_1^2-\nu_2^2\|_{L^\infty},
    \]
    \[
        |S_{\nu_1}(t)-S_{\nu_2}(t)|
        \le d\Bigl(C_Q^{(1)}R_2+\frac{\bar q\,C_\Sigma^{(1)}}{\underline\sigma'^2}\Bigr)
        \|\nu_1^2-\nu_2^2\|_{L^1}
        =:D_1\,\|\nu_1^2-\nu_2^2\|_{L^1}.
    \]
    $D_0,D_1$ depend only on $d$ and the Step-0 constants. Converting the
    squared-schedule differences via
    $|\nu_1(t)^2-\nu_2(t)^2|\le 2\nu_{\max}|\nu_1(t)-\nu_2(t)|$ and
    $\|\nu_1^2-\nu_2^2\|_{L^1}\le 2\nu_{\max}\sqrt{T}\,\|\nu_1-\nu_2\|_{L^2}$
    yields the pointwise Lipschitz bound
    $|S_{\nu_1}(t)-S_{\nu_2}(t)|\le C_{pt}\,\|\nu_1-\nu_2\|_{L^\infty}$
    with $C_{pt}:=2\nu_{\max}D_0$, and, crucially for the $L^2$ theory,
    \begin{equation}\label{eq:cpt-assembly}
        |S_{\nu_1}(t)-S_{\nu_2}(t)|
        \le C_{pt}^{(2)}\,\|\nu_1-\nu_2\|_{L^2([0,T])},
        \qquad
        C_{pt}^{(2)}:=2\nu_{\max}\sqrt{T}\,D_1,
    \end{equation}
    pointwise in $t$. (The kernel at time $t$ depends on the whole schedule
    tail through $\Sigma_t^\nu$ and $Q^\nu(t)$, so no bound by
    $|\nu_1(t)-\nu_2(t)|$ alone is possible; the $L^1$ form of the
    Gr\"onwall bound is what makes the $L^2$--$L^2$ estimate below valid.)
    Integrating the square over $[0,T]$,
    \[
        \|S_{\nu_1}-S_{\nu_2}\|_{L^2([0,T])}\le C_{pt}^{(2)}\sqrt{T}\,\|\nu_1-\nu_2\|_{L^2([0,T])}.
    \]

    \paragraph{Step 4: invariant ball.}
    The same factorization gives a uniform kernel bound: with
    \begin{equation}\label{eq:CS-bound}
        C_S:=d\,\bar q\,R_2,
        \qquad
        \|S_\nu\|_{L^\infty}\le C_S\quad\text{for all }\nu\in\mathcal{U},
    \end{equation}
    the update formula \eqref{eq:fixed_point_map} implies
    \begin{equation}\label{eq:invariance-gaussian}
        \|\mathcal{T}[\nu]^2-g^2\|_{L^\infty}
        =\Bigl\|\frac{g(t)^2}{2\lambda}S_\nu(t)\Bigr\|_{L^\infty}
        \le\frac{g_{\max}^2 C_S}{2\lambda}=O(1/\lambda),
    \end{equation}
    so $\mathcal{T}$ maps the whole admissible set $\mathcal{U}$ into the ball
    $\{\nu:\|\nu^2-g^2\|_{L^\infty}\le g_{\max}^2C_S/(2\lambda)\}$, which is
    therefore invariant.

    \paragraph{Step 5: contraction and threshold.}
    From \eqref{eq:fixed_point_map}, the projection being $1$-Lipschitz,
    \[
        \|\mathcal{T}[\nu_1]^2-\mathcal{T}[\nu_2]^2\|_{L^2}
        \le\frac{g_{\max}^2}{2\lambda}\,C_{pt}^{(2)}\sqrt{T}\,\|\nu_1-\nu_2\|_{L^2}.
    \]
    The square-root map is Lipschitz on $[\nu_{\min}^2,\infty)$ with constant
    $1/(2\nu_{\min})$, since
    $|\sqrt a-\sqrt b|=|a-b|/(\sqrt a+\sqrt b)\le|a-b|/(2\nu_{\min})$. Chaining the two,
    \[
        \|\mathcal{T}[\nu_1]-\mathcal{T}[\nu_2]\|_{L^2}\le
        \frac{g_{\max}^2C_{pt}^{(2)}\sqrt{T}}{4\lambda\nu_{\min}}\|\nu_1-\nu_2\|_{L^2},
    \]
    a contraction whenever
    \begin{equation}\label{eq:lambda0}
        \boxed{\;\lambda>\lambda_0:=\frac{g_{\max}^2\,C_{pt}^{(2)}\sqrt{T}}{4\nu_{\min}}\;}
        \qquad\text{with rate }\kappa=\frac{\lambda_0}{\lambda}=O(1/\lambda),
    \end{equation}
    and $C_{pt}^{(2)}$ the fully explicit constant of
    \eqref{eq:cpt-assembly}. This is an explicit, computable threshold.
    Choosing $\lambda>\lambda_0$ yields the contraction claimed in
    Theorem~\ref{thm:gaussian}.
    \begin{remark}[The threshold is not uniform as $\nu_{\min}\to0$]
        Since $\lambda_0\propto 1/\nu_{\min}$ through the square-root step, the contraction
        guarantee degenerates as the lower admissible bound approaches zero. All statements
        of Theorem~\ref{thm:gaussian} are at fixed $\nu_{\min}>0$.
    \end{remark}
    \qed

    \subsection{Exact closed-form solution and the sign law}\label{app:riccati}\label{app:envelope}
    This subsection specializes the matrix system of
    Sections~\ref{app:k1-gaussian}--\ref{app:k1-kernel} to the scalar
    equations used in the sign-law analysis below and in the solver
    validation of Section~\ref{app:k1validation}. Assume
    constant mismatch $\delta$, so $\Sigma_t'^2=\Sigma_t^2+\delta$.

    \paragraph{The three scalar equations.} \emph{(i) Variance.} For
    numerical integration we run the variance forward in the clock
    $\tau=T-t$; to avoid writing $d\Sigma_t^{\nu,2}/d\tau$ we give the
    time-reversed variance its own name,
    $\widetilde\Sigma(\tau):=\Sigma_{T-\tau}^{\nu,2}$. Since
    $d\widetilde\Sigma/d\tau=-\dot\Sigma_{T-\tau}^{\nu,2}$, equation
    \eqref{eq:variance_ode} becomes the forward initial-value problem
    \begin{equation}\label{eq:riccati-v}
        \frac{d\widetilde\Sigma}{d\tau}
        =\beta_\tau\,\widetilde\Sigma
        -\frac{\beta_\tau+\nu_\tau^2}{\Sigma_\tau'^2}\,\widetilde\Sigma+\nu_\tau^2,
        \qquad \widetilde\Sigma(0)=\Sigma_T^2 ,
    \end{equation}
    with the shorthand $\beta_\tau:=\beta(T-\tau)$,
    $\nu_\tau:=\nu(T-\tau)$, $\Sigma_\tau'^2:=\Sigma_{T-\tau}'^2$.
    \emph{(ii) Ratio.} For constant $\delta$, the ratio
    $y(t):=\Sigma_t^{\nu,2}/\Sigma_t'^2$ satisfies the scalar linear ODE
    \begin{equation}\label{eq:ratio-ode}
        \Sigma_t'^2\,\dot y = \nu^2(t)\,(y-1)-\beta(t)\,\delta\, y,
        \qquad y(T)=\frac{\Sigma_T^2}{\Sigma_T'^2},
    \end{equation}
    obtained from \eqref{eq:variance_ode} by the product rule and the
    forward variance ODE $\dot\Sigma_t^2=\beta(t)(1-\Sigma_t^2)$.
    \emph{(iii) Costate.} The Riccati equation \eqref{eq:riccati-ode} reads,
    in the scalar case,
    \begin{equation}\label{eq:costate-q}
        \dot q_\nu=\Bigl(\beta(t)-\frac{\beta(t)+\nu^2(t)}{\Sigma_t'^2}\Bigr)q_\nu,
        \qquad q_\nu(0)=-\frac{1}{\Sigma_0^{\nu,2}},
    \end{equation}
    with the dot denoting $d/dt$: the datum sits at $t=0$, so
    \eqref{eq:costate-q} is integrated forward in $t$. Substituting into
    the kernel \eqref{eq:scalar_kernel} reproduces it in integrated form:
    \begin{equation}\label{eq:kernel-k1}
        S_\nu(t)=-\,d\,q_\nu(t)\,
        \frac{\Sigma_t'^2-\Sigma_t^{\nu,2}}{\Sigma_t'^2} .
    \end{equation}

    \paragraph{Reading off the sign law.}
    Two consequences are immediate. First, since $q_\nu<0$, the sign of the
    kernel is the sign of $\Sigma_t'^2-\Sigma_t^{\nu,2}$; at the
    uncontrolled schedule $\nu=g$ the ratio $y(t)$ relaxes from
    $y(T)=\Sigma_T^2/\Sigma_T'^2$ toward the quasi-stationary limit
    \begin{equation}\label{eq:y-eq}
        y_{\rm eq}=\frac{g^2(t)}{g^2(t)-\beta(t)\delta}=\frac{1}{1-\delta}
    \end{equation}
    of the ratio ODE \eqref{eq:ratio-ode}, so over the bulk of the
    trajectory $\Sigma_t'^2-\Sigma_t^{g,2}\approx-\delta\,\Sigma_t'^2/(1-\delta)$
    has the sign of $-\delta$, and $\sign S_g=-\sign\delta$: the exact
    one-component model already exhibits the boost/damp sign law of
    Section~\ref{sec:results}\ref{sec:structural} (the boundary layer near $t=T$ is analysed
    below). Second, the dimension enters only
    through the explicit factor $d$ in \eqref{eq:kernel-k1}: the $K=1$
    solution is exact in every dimension, and we evaluate it at the testbed
    dimension $d=128$.

    \paragraph{The kernel at the reference control.}
    We now isolate the conceptual crux of the section: the PMP
    kernel evaluated on the controlled law, computed in closed form at the
    reference control $\nu=g$. We first compute the costate factor at
    $\nu=g$, then the kernel itself. For the sign and envelope
    analysis we only need $\nu=g$, and only to first order in $\delta$, so
    the costate factor may be evaluated at zero mismatch, where
    $\Sigma_t^{g,2}=\Sigma_t^2$ and $2A_g(t)=-\beta(t)+2\beta(t)/\Sigma_t^2$.

    \paragraph{The costate factor in closed form.}
    The integrating factor of the scalar Riccati equation
    \eqref{eq:costate-q} is a total derivative: by the forward variance ODE
    $\dot\Sigma_s^2=\beta(s)(1-\Sigma_s^2)$,
    \[
        \frac{d}{ds}\log\frac{m(s)^2}{\Sigma_s^4}
        = \beta(s)-\frac{2\beta(s)}{\Sigma_s^2},
    \]
    whence
    \begin{equation}\label{eq:riccati_sol}
        \boxed{\;q_g(t)=-\frac{m(t)^2\sigma_0^2}{\Sigma_t^4}+O(\|\delta\|_\infty)\;}
    \end{equation}
    The two $O(\delta)$ discrepancies---the Riccati generator $A_g$ contains
    the frozen variance $\Sigma_t'^2$ rather than $\Sigma_t^2$, and the
    terminal condition is $q_g(0)=-1/\Sigma_0^{g,2}$ (the controlled
    terminal variance) rather than $-1/\sigma_0^2$---enter the kernel only
    at $O(\delta^2)$, because the second factor of \eqref{eq:scalar_kernel}
    is already $O(\delta)$; they are absorbed in the remainder of
    \eqref{eq:true_kernel_app} below.

    \paragraph{The true kernel.}
    A tempting shortcut sets $\Sigma_t^{g,2}=\Sigma_t^2$ in the kernel
    \eqref{eq:scalar_kernel}, giving
    $(\Sigma_t^{g,2}-\Sigma_t'^2)/\Sigma_t'^2=-\delta/\Sigma_t^2$. This is
    wrong whenever $\delta\neq0$: the frozen score is not the score of the
    controlled law even at $\nu=g$, so the controlled variance obeys its own
    ODE. Solving the ratio ODE \eqref{eq:ratio-ode} with constant $\delta$
    gives the quasi-stationary limit
    \[
        y^*(t)=\frac{g^2(t)}{g^2(t)-\beta(t)\delta(t)},\qquad
        \frac{\Sigma_t^{g,2}-\Sigma_t'^2}{\Sigma_t'^2}=y^*(t)-1=\frac{\delta(t)}{1-\delta(t)}+O(\delta^2).
    \]
    This is an instantaneous-equilibrium (adiabatic) evaluation: when
    $\beta(t)$ and $\delta(t)$ vary in time, the solution $y(t)$ of the
    ratio ODE tracks $y^*(t)$ with a lag of order
    $|\dot y^*|\,\Sigma_t'^2/(\nu^2-\beta\delta)$, so the identification is
    accurate over the bulk of the trajectory but not in the boundary layer
    near $t=T$ (where $y(T)=\Sigma_T^2/\Sigma_T'^2$ is pinned by the
    terminal condition) or wherever $\nu^2-\beta\delta$ is small.
    Multiplying the two factors \eqref{eq:riccati_sol} and $y^*-1$:
    \begin{equation}\label{eq:true_kernel_app}
        \boxed{\;S_g(t)=d\cdot\Bigl(-\frac{m(t)^2\sigma_0^2}{\Sigma_t^4}\Bigr)\cdot
        \frac{\delta(t)}{1-\delta(t)}+O(\|\delta\|_{\infty}^2)
        = -\frac{d\,m(t)^2\sigma_0^2\,\delta(t)}{\Sigma_t^4(1-\delta(t))}+O(\|\delta\|_{\infty}^2).\;}
    \end{equation}
    Thus the true PMP kernel is negative for $\delta>0$ and carries the leading
    $m(t)^2\sigma_0^2/\Sigma_t^4$ envelope. In the validated $\sigma_0=1$ testbed,
    $\Sigma_t^2=1$ identically, so this envelope reduces to $m(t)^2$. The
    $\Sigma_t^{-4}$ factor alone does not generically explain late-reverse
    localization; for $\sigma_0>1$ the $\Sigma_t^{-4}$ factor suppresses the low-$t$ endpoint,
    and beyond $\sigma_0^2=2$ the envelope peak relocates to interior reverse time, $m(t_\ast)^2=1/(\sigma_0^2-1)$, so within VP late-reverse localization holds exactly for $\sigma_0^2\le 2$---the regime standard data normalization enforces with a factor-two margin. 

\subsection{First-order kernel loads in a mixture: origin of the weighted mean \texorpdfstring{$\bar\delta$}{delta-bar}}
    \label{app:weighted-mean}
    Write the frozen mixture score as
    $\nabla\log\rho_t'=\sum_k w_k'(x,t)\,s_k(x,t)$ with responsibilities
    $w_k'$ \eqref{eq:kgmm-resp} and per-mode scores $s_k$, and let the
    per-mode variance mismatches $\delta_k(t)$ be small,
    $\|\delta\|_\infty:=\max_k\|\delta_k\|_\infty$. The controlled
    Fokker--Planck equation is linear in the score error, so at the
    reference control the kernel is linear in $\{\delta_k\}$ to first
    order:
    \[
        S_g(t)=\sum_{k=1}^K \delta_k(t)\,L_k(t)+O(\|\delta\|_\infty^2),
        \qquad
        L_k(t):=\frac{\partial S_g(t)}{\partial\delta_k(t)}\Big|_{\delta=0},
    \]
    with no zeroth-order term: at $\delta\equiv0$ the frozen score is exact
    and $S_g\equiv0$ (exact-score triviality in the main text). The load $L_k$ is the kernel's
    response to a unit mismatch confined to mode $k$; two facts evaluate
    it.

    First, for well-separated modes the responsibility $w_k'(x,t)$ equals
    one on basin $k$ and vanishes off it, up to corrections
    $O(e^{-\mathrm{gap}_t})$ in the scaled squared mode separation
    $\mathrm{gap}_t:=\min_{k\ne l}m(t)^2\|\mu_k-\mu_l\|^2/\Sigma_t^2$; a
    perturbation of mode $k$ therefore acts only on trajectories in that
    basin, whose mass under the controlled law---the
    responsibility-averaged mass $\int w_k'\,d\rho_t^\nu$---equals
    $\pi_k+O(e^{-\mathrm{gap}_t})$ at the matching-weight expansion point
    $\pi_k'=\pi_k$, before any mode collapses. This gives
    $L_k(t)=\pi_k\,L_{\rm common}(t)+O(e^{-\mathrm{gap}_t})$. Second, at
    equal nominal per-mode variance $\Sigma_t^2$ the costate factor is
    the closed form \eqref{eq:riccati_sol}, independent of $k$, so
    $L_{\rm common}$ is common to all modes. Combining,
    \[
        S_g(t)=L_{\rm common}(t)\,\bar\delta(t)
        +O\bigl(\|\delta\|_\infty^2+e^{-\mathrm{gap}_t}\|\delta\|_\infty\bigr),
    \]
    where $\bar\delta(t):=\sum_k\pi_k\delta_k(t)$ is the
    responsibility-weighted mean mismatch of the main-text Observations.
    The same loads govern the fixed point to first order: the update map
    gives $\nu^*=g+O(\|\delta\|_\infty)$, so $S_{\nu^*}$ differs from
    $S_g$ only at second order in $\|\delta\|_\infty$.

    Two qualifications delimit the regime of validity. The load weights
    are the \emph{true} mode masses $\pi_k$ (equivalently, the
    controlled-law basin masses pre-collapse), not the surrogate weights
    $\pi_k'$: the $\pi_k'$ enter only inside the frozen score through the
    responsibilities, and any discrepancy $\pi_k'\neq\pi_k$ is a separate
    weight-mismatch error of the same first-order type as the $\delta_k$,
    not a re-weighting of $\bar\delta$. Both contributions are pieces of a
    single first-order expansion in $\{\delta_k\}$ and $\pi'-\pi$ jointly,
    so the weighted-mean formula is meaningful only when the weight error
    is itself first-order small; a badly misweighted surrogate exits this
    regime and calls for the exact particle solver of the main text.
    Once a mode has collapsed, its
    controlled-law basin mass vanishes and the surviving-basin weighting
    of the effective-sign remark in the main text takes over.

\subsection{Validation of the particle solver against the exact solution}
    \label{app:k1validation}
\begin{figure}[h]
        \centering
        \includegraphics[width=0.75\textwidth]{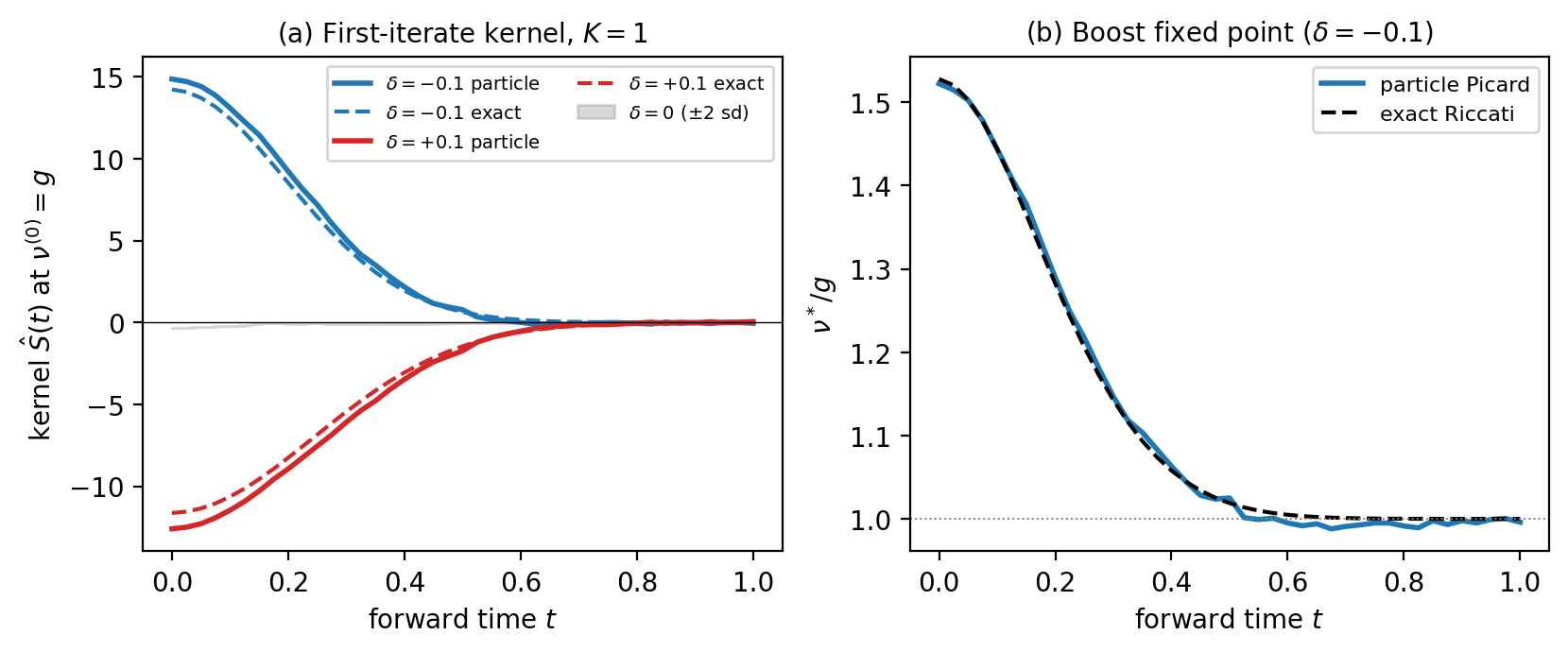}
        \caption{Exact one-component ground truth for the particle solver
        ($K=1$, $d=128$, testbed schedule and hyperparameters).
        (a)~First-iterate kernel $\hat S(t)$ at $\nu^{(0)}=g$: particle
        estimator (solid, mean $\pm$ one standard deviation over three
        seeds) against the exact Riccati kernel \eqref{eq:kernel-k1}
        (dashed) for the over-sharp ($\delta=-0.1$, blue) and over-diffuse
        ($\delta=+0.1$, red) mismatches; the gray band is the $\delta=0$
        run ($\pm2$ standard deviations), consistent with the vanishing
        exact kernel up to a small systematic fit bias (see text). (b)~Boost fixed point: particle Picard
        versus exact Riccati fixed point ($\delta=-0.1$, $\lambda=3.2$).}
        \label{fig:k1validation}
    \end{figure}

    We validate the particle solver of Algorithm~\ref{alg:particle}
    against the exact solution of Section~\ref{app:riccati} on the
    one-component model at $d=128$ (testbed hyperparameters:
    $N=2\times10^4$ particles, $M=40$ schedule cells, $800$
    Euler--Maruyama steps, two-fold cross-fitting). The exact reference
    integrates \eqref{eq:riccati-v}--\eqref{eq:kernel-k1} on the same
    $M=40$ grid (Runge--Kutta in $\tau$ for $\widetilde\Sigma$,
    exponential Euler for $q_\nu$), with the fixed point obtained by the
    same projected Picard map with $\hat S$ replaced by
    \eqref{eq:kernel-k1}. Figure~\ref{fig:k1validation} and
    Table~\ref{tab:k1sign} summarize three checks.

    (i)~\emph{First iterate.} From $\nu^{(0)}=g$, the particle kernel
    $\hat S$ has the exact kernel's sign at every seed and every grid time
    in $0\le t\le0.5$, for both mismatch directions. Over this interval,
    the seed-averaged particle curves overestimate the exact magnitude by
    $5$--$25\%$; we do not quote a relative excess later, where the exact
    kernel approaches zero. The deviation is systematic across seeds.
    (ii)~\emph{Exact-score triviality}. At $\delta=0$ the exact kernel vanishes
    identically. The particle estimate has maximum absolute value $0.3283$
    over the three seeds and all grid times; at $t=0$ its maximum absolute
    value is $0.3251$ and its seed-to-seed standard deviation is $0.0728$.
    Its $L^2$ norm is $1.6$--$2.1\%$ of the $\delta=-0.1$ exact signal
    across seeds ($1.9\%$ pooled). The residual recurs across seeds,
    consistent with a small systematic fit bias of the fixed-center
    controlled-score model rather than pure Monte Carlo noise. Over seeds
    and grid times it implies the update floor
    $|\Delta\nu^2|/g^2=|\hat S|/(2\lambda)\le0.052$ at $\lambda=3.2$,
    against $\approx2.22$ for the exact boost update at $t=0$.
    (iii)~\emph{Fixed point.} At $\delta=-0.1$, $\lambda=3.2$ the
    particle Picard fixed point reproduces the exact one: peak ratio
    $\nu^*/g=1.52$ versus $1.53$ at $t=0$, and
    $\|\nu^*_{\rm part}-\nu^*_{\rm exact}\|_{L^2}/\|g\|_{L^2}=0.00736$,
    a relative distance of $0.74\%$. The exact model also reproduces the
    damping phenomenology of the main text: at $\delta=+0.1$ the exact fixed
    point is pinned to $\nu_{\min}$ at $\lambda=3.2$ and is interior at
    $\lambda=64$ ($\nu^*/g=0.951$ at $t=0$), matching the $K=8$ particle
    results.

    \begin{table}[h]
        \centering
        \scriptsize
        \caption{First-iterate kernel at $\nu^{(0)}=g$ in the one-component
        model ($d=128$): particle estimator (mean $\pm$ standard deviation,
        three seeds) against the exact Riccati kernel \eqref{eq:kernel-k1}
        at $t=0$ and $t=0.25$. The sign matches the exact kernel in every
        seed, in both mismatch directions, throughout $0\le t\le0.5$;
        over that interval the seed-averaged relative excess in magnitude
        is $5$--$25\%$ (systematic deviation, see text).}
        \label{tab:k1sign}
        \begin{tabular}{@{}ccccc@{}}
            \toprule
            & \multicolumn{2}{c}{$t=0$} & \multicolumn{2}{c}{$t=0.25$} \\
            \cmidrule(lr){2-3}\cmidrule(lr){4-5}
            $\delta$ & particle $\hat S$ & exact $S$ & particle $\hat S$ & exact $S$ \\
            \midrule
            $-0.1$ & +14.983 $\pm$ 0.113 & +14.222 & +7.081 $\pm$ 0.088 & +6.451 \\
            $+0.1$ & -12.551 $\pm$ 0.047 & -11.631 & -7.552 $\pm$ 0.086 & -6.849 \\
            \bottomrule
        \end{tabular}
    \end{table}

    \begin{figure}[h]
        \centering
        \includegraphics[width=0.45\textwidth]{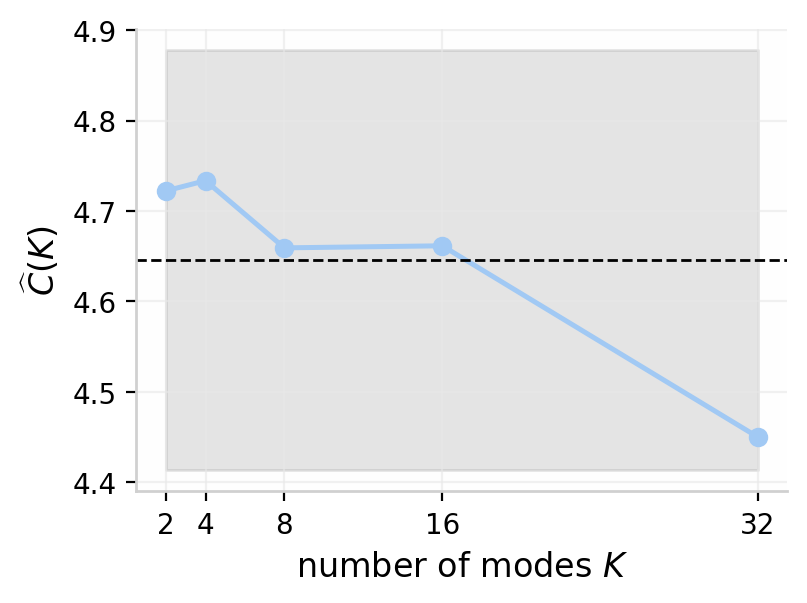}
        \caption{\textbf{Kernel Lipschitz diagnostic across mixture complexity.} Finite-difference estimates $\widehat C(K)$ over a sixteen-fold range of mixture components $K$, with no systematic growth in $K$. This numerical diagnostic is consistent with, but does not replace, the separation-free contraction analysis of Theorem~\ref{thm:kgmm}.}
        \label{fig:kindependence}
    \end{figure}

\section{Lipschitz Kernel Property via the Energy Method: Proof of Theorem~\ref{thm:kgmm}}
    \label{app:energy}

    \begin{theorem}[$K$-GMM, separation-free]\label{thm:kgmm}
        Let $p_0$ be a $K$-component Gaussian mixture with per-mode mismatched variances $V_{k,t}=\Sigma_t^2+\delta_k(t)$. Then, under the per-mode frozen-score model and the structural hypotheses (H1)--(H4) stated in this section---of which (H3) is at present expected but open---the Lipschitz kernel property holds with a constant $C_{\rm kernel}$ independent of $K$ and mode separation. Consequently $\mathcal{T}$ is a contraction for $\lambda>\lambda_0=g_{\max}^2 C_{\rm kernel}/(4\nu_{\min})$.
    \end{theorem}

 This appendix proves the Lipschitz Kernel property of Theorem~\ref{thm:kgmm} by a
    weighted energy method for the linearised Fokker--Planck equation. The argument is
    non-perturbative in the mismatch $\delta$, does not use any Gaussian closure of the
    controlled density, and produces a constant $C_{\rm kernel}$ that is independent of the
    number of modes $K$ and of their separation.

    \paragraph{Proof strategy.} The kernel difference splits as
    $S_{\nu_1}-S_{\nu_2}=J_1+J_2$, a density-sensitivity half and a
    costate-sensitivity half, and three moves control them, in the order they
    are used.
    (i)~\emph{Synchronous coupling}: two controlled reverse SDEs driven by one
    Brownian motion give a Gr\"onwall bound on the Wasserstein displacement of
    the controlled law under a schedule perturbation (Lemma~\ref{lem:w2}).
    (ii)~\emph{Energy estimates}: the linearised Fokker--Planck equation,
    tested against the controlled density itself, controls the density and
    costate sensitivities in weighted $L^2$ (estimates (E2)--(E3) and (S2));
    the $h$-transformed generator makes the central cancellation exact
    (eq.~\eqref{eq:cancel}).
    (iii)~\emph{Bernstein barriers}: polynomial barriers upgrade the weighted
    bounds to pointwise gradient bounds on the costate
    (Lemma~\ref{lem:costate_grad}), which is what the kernel estimate consumes.
    The structural hypotheses (H1)--(H4) isolate exactly where regularity of
    the controlled density enters: (H2) is derived and (H4) is verified inline,
    (H1) is a standard gradient estimate, and (H3) is the one hypothesis we do
    not verify; it is flagged where stated. The only external inputs are Tools
    A--C (Gaussian two-sided bounds, the log-Sobolev toolbox, and the parabolic
    comparison principle), stated in Section~\ref{subsec:tools} and cited with
    theorem numbers where used.

\subsection{Standard tools}\label{subsec:tools}
    The proof uses only four elementary devices---It\^o's formula, the product
    rule, Gr\"onwall's inequality, and the maximum principle---together with two
    classical results about parabolic equations with Gaussian tails. We state the
    two results precisely here (Remarks~\ref{tool:aronson} and~\ref{tool:lsi})
    and use them as black boxes; every other step is proved inline.

    \begin{remark}[Tool A: Gaussian two-sided bounds]\label{tool:aronson}
        Let $c(s,z)$ be measurable with $|c(s,z)|\le L_1(1+|z|)$ and let
        $\sigma(s)\in[\sigma_{\min},\sigma_{\max}]$ with $\sigma_{\min}>0$. Then
        the law of $dZ_s=c(s,Z_s)\,ds+\sigma(s)\,dW_s$, started from a law with
        Gaussian tails, has a density $p(s,z)$ satisfying
        \[
        c_1 e^{-a_1|z|^2}\le p(s,z)\le c_2 e^{-a_2|z|^2},\qquad s\in[\delta_0,T],
        \]
        with $(c_1,c_2,a_1,a_2)$ depending only on
        $(L_1,\sigma_{\min},\sigma_{\max},\delta_0,T,d)$ and the tails of the
        initial law. For bounded measurable drift these are Aronson's two-sided
        Gaussian bounds for the fundamental solution of a uniformly parabolic
        equation~\cite[Theorem, p.~891]{aronson1967}; the extension to
        linear-growth drift is standard (conjugation by a Gaussian weight
        reduces it to the bounded case), and the same techniques bound the
        first derivatives of the density~\cite[Theorem~1]{aronson1968}. For
        Fokker--Planck equations with unbounded drift see
        also~\cite[\S9.8]{bkrs2015}.
    \end{remark}

    \begin{remark}[Tool B: the log-Sobolev toolbox]\label{tool:lsi}
        A probability measure $\mu$ satisfies the logarithmic Sobolev inequality
        $\mathrm{LSI}(C)$ if
        $\mathrm{Ent}_\mu(f^2):=\int f^2\log(f^2/\|f\|_2^2)\,d\mu
        \le 2C\int|\nabla f|^2\,d\mu$ for all smooth $f$. We use four facts.
        (i)~\emph{Gaussians}: a Gaussian with covariance $\Sigma$ satisfies
        $\mathrm{LSI}(\|\Sigma\|_{\mathrm{op}})$~\cite[Proposition~5.5.1]{bgl2014}.
        (ii)~\emph{Bounded perturbations} (Holley--Stroock): if $\mu$ satisfies
        $\mathrm{LSI}(C)$ and $d\nu/d\mu=e^{-U}$ with $\mathrm{osc}\,U<\infty$,
        then $\nu$ satisfies $\mathrm{LSI}(e^{\mathrm{osc}\,U}C)$
        \cite{holleystroock1987}; \cite[Proposition~5.1.6]{bgl2014}.
        (iii)~\emph{Mixtures}: a Gaussian convolution of a measure supported in
        a ball $B_R$---in particular a Gaussian mixture with equal per-mode
        variances and centres in $B_R$---satisfies $\mathrm{LSI}(C_0)$ with
        $C_0$ depending only on $(R,\underline\sigma,d)$
        \cite[Theorem~1.1]{bgmz2018}. For general per-mode variances we take
        $\mathrm{LSI}(C_0)$ of the initial law as a data-side regularity
        property.
        (iv)~\emph{Propagation}: if $\mathrm{law}(Z_0)$ satisfies
        $\mathrm{LSI}(C_0)$ and $dZ_s=c(s,Z_s)\,ds+\sigma(s)\,dW_s$ with
        $-(\nabla c)_{\mathrm{sym}}\succeq-L_2 I$, then $\mathrm{law}(Z_s)$
        satisfies $\mathrm{LSI}(C(s))$ with
        $C(s)\le e^{2L_2s}\bigl(C_0+\sigma_{\max}^2 s\bigr)$.
        This is the standard propagation estimate for diffusion laws with
        Lipschitz drift: the local-in-time
        kernel bound follows from the curvature--dimension criterion
        (e.g.~\cite[Theorem~5.5.2]{bgl2014}), and the entropy decomposition
        $\mathrm{Ent}_{\mathrm{law}(Z_s)}(f)
        =\mathbb{E}\,\mathrm{Ent}_{P_s(Z_0,\cdot)}(f)
        +\mathrm{Ent}_{\mathrm{law}(Z_0)}(P_s f)$ combines it with
        $\mathrm{LSI}(C_0)$ of the initial law.
        The only consequence used below is the weighted Sobolev inequality: for
        a measure $\mu$ satisfying LSI together with Gaussian two-sided bounds
        as in Remark~\ref{tool:aronson},
        $\|u\|_{L^{2r'}(\mu)}\le C_{r'}\bigl(\|u\|_{L^2(\mu)}
        +\|\nabla u\|_{L^2(\mu)}\bigr)$ for every finite $r'$ (LSI implies
        Poincar\'e~\cite[Proposition~5.1.3]{bgl2014}, and LSI itself yields
        the Sobolev embedding at every finite exponent via Gross's
        hypercontractivity theorem~\cite[Theorem~5.2.3]{bgl2014}; for a
        Gaussian this is Gross's original hypercontractivity~\cite{gross1975}).
    \end{remark}

    \begin{remark}[Tool C: comparison with a polynomial barrier]\label{tool:comparison}
        Let $\mathcal M=\tfrac{\sigma(t)^2}{2}\Delta+b(t,x)\cdot\nabla$ with
        $|b(t,x)|\le L_1(1+|x|)$ and $\sigma(t)\in[\sigma_{\min},\sigma_{\max}]$.
        If $u,v$ are smooth, grow at most polynomially,
        $\partial_t u-\mathcal Mu\le\partial_t v-\mathcal Mv$ on $(0,T]$, and
        $u(0,\cdot)\le v(0,\cdot)$, then $u\le v$ on $[0,T]$. This is the
        classical comparison principle for the parabolic Cauchy problem:
        polynomially growing solutions lie a fortiori in the exponential
        growth class $|w|\le Me^{a|x|^2}$ in which the maximum principle gives
        uniqueness and comparison (Friedman~\cite[Ch.~2, \S4,
        Theorem~9]{friedman1964}); the barrier $W(x)=1+|x|^2$, which satisfies
        $\mathcal MW\le C_0W$, plays the role of the standard Phragm\`en--Lindel\"of
        supersolution.
    \end{remark}

    \paragraph{The Gaussian anchor ($K=1$).}
    When $K=1$ and the data law is Gaussian, every object in this appendix is
    explicit: the surrogate score is affine, so the controlled law remains
    Gaussian for every $\nu$; hypotheses (H1)--(H4), the log-Sobolev inequality,
    and the Sobolev consequence are explicit Gaussian computations; and the
    proof below is fully self-contained. The general-$K$ proof has exactly the
    same form: Tools A and B replace the explicit Gaussian computations, and
    Lemma~\ref{lem:softmax} controls the one new ingredient, the $x$-dependence
    of the precision field $\mathsf{P}$.

    \subsection{Modelling assumption}
    \begin{assumption}[Per-mode frozen score with approximate weights]\label{ass:kgmm}
        The frozen score has the form $s_\theta(x,t)=\nabla\log q_t(x)$ where $q_t$ is the
        forward density of a $K$-component Gaussian mixture with the correct mode centres
        $\{\mu_k\}_{k=1}^K$, approximate weights $\{\pi_k'\}_{k=1}^K$, and per-mode isotropic
        variances $V_{k,t}I_d$ with
        \[
        V_{k,t}=\Sigma_t^2+\delta_k(t),\qquad \max_k\|\delta_k\|_{\infty}\le\delta_{\max},\quad
        V_{k,t}\ge\underline\sigma^2>0,
        \]
        where $\Sigma_t^2=m(t)^2\sigma_0^2+v(t)$ and $\underline\sigma>0$ is a constant
        uniform in $k$ and $t\in[0,T]$. The true distribution $p_0$ may have arbitrary
        variances and true weights $\{\pi_k\}_{k=1}^K$.
    \end{assumption}
    
    Under Assumption~\ref{ass:kgmm} the frozen score is computed explicitly. With the
    responsibilities
    \begin{equation}\label{eq:kgmm-resp}
        w_k'(x,t)=\frac{\pi_k'\,V_{k,t}^{-d/2}\exp\!\bigl(-|x-m(t)\mu_k|^2/(2V_{k,t})\bigr)}
        {\sum_{j=1}^K \pi_j'\,V_{j,t}^{-d/2}\exp\!\bigl(-|x-m(t)\mu_j|^2/(2V_{j,t})\bigr)},
    \end{equation}
    the score of the surrogate mixture is
    \begin{equation}\label{eq:kgmm-score}
        s_\theta(x,t)=-\sum_{k=1}^K w_k'(x,t)\,V_{k,t}^{-1}\bigl(x-m(t)\mu_k\bigr)
        =:-\mathsf{P}(x,t)\bigl(x-m(t)\bar{\mu}_{\mathsf{P}}(x,t)\bigr),
    \end{equation}
    where
    \begin{equation}\label{eq:kgmm-prec}
        \mathsf{P}(x,t):=\sum_{k=1}^K w_k'(x,t)\,V_{k,t}^{-1},
        \qquad
        \bar{\mu}_{\mathsf{P}}(x,t):=\mathsf{P}(x,t)^{-1}\sum_{k=1}^K w_k'(x,t)\,V_{k,t}^{-1}\mu_k .
    \end{equation}
    We define the spatial scale $R_0:=\max_k\|\mu_k\|$.
    
    \subsection{Boundedness of the per-mode fields and their derivatives}
    \begin{lemma}[Boundedness of $\mathsf{P}$ and $\bar{\mu}_{\mathsf{P}}$ and their derivatives]\label{lem:softmax}
        For every $(x,t)$ and $\ell\ge0$: $\|\bar{\mu}_{\mathsf{P}}\|\le R_0$,
        $\tau_{\min}\le\mathsf{P}\le\tau_{\max}$, and
        \[
        \|\nabla_x^\ell\mathsf{P}\|+\|\nabla_x^\ell\bar{\mu}_{\mathsf{P}}\|
        \le C_\ell(R_0,\underline\sigma,\delta_{\max},d)\,
        \bigl(1+\Lambda_\pi\bigr)^{\ell/2},
        \qquad
        \Lambda_\pi:=\max_{k,j}\bigl|\log(\pi_k'/\pi_j')\bigr|
        =\log(\pi'_{\max}/\pi'_{\min}),
        \]
        with $C_\ell$ independent of $K$ and of the mode separation. The
        dependence is through extremal weight
        \emph{ratios}, not through $\pi'_{\min}$ itself: for uniformly weighted
        mixtures ($\pi_k'\sim1/K$) one has $\Lambda_\pi=O(1)$ and the constant
        is independent of the weights. Two boundary cases are exact. For equal
        per-mode variances ($\tau_k=\tau_j$ for all pairs, i.e.\
        $\delta_{\max}=0$) the weight dependence disappears entirely (case (i)
        below); and for $\ell=1$ the logarithm is sharp: an adversarial pair
        with a narrow heavy mode and a wide light mode at nearly coincident
        centres attains $\|\nabla_x\mathsf{P}\|\asymp\Lambda_\pi^{1/2}$ at the
        crossing of the two responsibilities.
    \end{lemma}
    The mechanism is elementary: responsibilities are softmax weights, every
    derivative of a softmax weight is a polynomial in the weights times
    differences of the per-mode linear scores, and a product $w_k'w_j'$ is
    exponentially small except in the \emph{crossing window} where modes $k$ and
    $j$ assign comparable density. Solving the equality of two Gaussian
    densities is a quadratic equation, which gives the location and size of the
    window explicitly; the bound follows by summing over pairs.
    \begin{proof}
        Write $\tau_k:=V_{k,t}^{-1}$, so $\tau_k\in[\tau_{\min},\tau_{\max}]$ with
        $\tau_{\max}\le\underline\sigma^{-2}$ and
        $\tau_{\max}-\tau_{\min}\le\delta_{\max}\,\underline\sigma^{-4}$.
        Since $\bar\mu_{\mathsf{P}}$ is a weighted average of $\{\mu_k\}$ with
        positive weights summing to one, $\|\bar\mu_{\mathsf{P}}\|\le R_0$;
        likewise $\tau_{\min}\le\mathsf{P}\le\tau_{\max}$. For the
        derivatives, the responsibility gradient is
        \begin{equation}\label{eq:grad-w}
        \nabla_x w_k'=-\,w_k'\sum_{j\ne k}w_j'\bigl[(\tau_k-\tau_j)\,x
        -m(t)(\tau_k\mu_k-\tau_j\mu_j)\bigr].
        \end{equation}
        Two cases exhaust each pair $(k,j)$. (i) If $\tau_k=\tau_j$, the
        $x$-term in \eqref{eq:grad-w} cancels and the bracket is the constant
        $-m(t)\tau_k(\mu_k-\mu_j)$, bounded by $2m(t)\tau_{\max}R_0$; no
        localization is needed and no weight dependence arises.
        (ii) If $\tau_k\ne\tau_j$, write $r:=|\tau_k-\tau_j|$ and let
        $\eta_k(x):=\pi_k'V_{k,t}^{-d/2}e^{-\tau_k|x-m(t)\mu_k|^2/2}$ be the
        unnormalized responsibility, so $w_k'w_j'\le e^{-\Lambda_{kj}}$ with
        $\Lambda_{kj}(x):=|\log(\eta_k(x)/\eta_j(x))|$. The logit difference
        satisfies $\Lambda_{kj}(x)\ge r|x|^2/4-c_0$ for $|x|$ large, with offset
        \[
        c_0=c_0(k,j):=\bigl|\log(\pi_k'/\pi_j')\bigr|
        +\tfrac{d}{2}\bigl|\log(\tau_k/\tau_j)\bigr|+C(m,\tau_{\max},R_0),
        \]
        so the pair's crossing---the region where $\Lambda_{kj}\le1$---is
        confined to $|x|^2\le 8(c_0+1)/r$. Inside the crossing region
        $w_k'w_j'\le1/4$ and $r|x|\le\sqrt{8r(c_0+1)}$; outside it
        $\Lambda_{kj}\ge r|x|^2/8$ and the exponential removes the polynomial
        growth. Hence
        \begin{equation}\label{eq:softmax-localization}
        \sup_{x}\; r^a|x|^b\,w_k'(x)w_j'(x)
        \le C_{a,b}\,r^{a-b/2}\bigl(1+c_0(k,j)\bigr)^{b/2}
        \qquad(a\ge b/2),
        \end{equation}
        by $\sup_{y\ge0}y^be^{-cy^2}=(b/2ce)^{b/2}$. Every $x$-factor
        in \eqref{eq:grad-w} carries a matching factor of $r$ (i.e.\ $a\ge b$),
        so the pair bound is at most
        $C_{a,b}\,(\tau_{\max}-\tau_{\min})^{b/2}(1+c_0)^{b/2}$: it
        \emph{vanishes} as $\tau_k-\tau_j\to0$ and never diverges, and the only
        weight dependence is the logarithm inside $c_0$. The pair sum is then
        controlled by $\sum_{k,j}w_k'w_j'\le1$: pairs inside their crossing
        window contribute the bracket bound and pairs beyond it have an
        exponentially small lighter weight; the crossing self-consistency
        $r|x|^2\le8(c_0+\Lambda_{kj})$ prevents any accumulation in $K$,
        because simultaneously crossing pairs share the weight budget
        $\sum_k\pi_k'=1$. In both cases
        $\|\nabla_x w_k'\|\le C_1\bigl(1+\Lambda_\pi\bigr)^{1/2}$ with
        $C_1$ independent of $K$ and of the separation. Since
        $\nabla_x\mathsf{P}=\sum_k\tau_k\nabla_x w_k'$ and
        $\nabla_x\bar\mu_{\mathsf{P}}
        =\mathsf{P}^{-1}\sum_k\tau_k(\nabla_x w_k')(\mu_k-\bar\mu_{\mathsf{P}})$,
        the $\ell=1$ bound follows using $\mathsf{P}^{-1}\le\tau_{\min}^{-1}$.
        For $\ell\ge2$ we induct: every derivative $\nabla_x^\ell w_k'$ is a
        sum of terms $w_k'\prod_r\bigl[(\tau_k-\tau_{j_r})x+O(1)\bigr]$ in
        which each factor either cancels its $x$-dependence (case (i)) or is
        multiplied by a distinct weight $w_{j_r}'$ whose product with $w_k'$
        decays exponentially in $|x|^2$ (case (ii)). Differentiating a bracket
        lowers its $x$-degree by one while keeping its $\tau$-difference
        factor, so in every term the number $b$ of $x$-factors never exceeds
        the number $a$ of $\tau$-difference factors; \eqref{eq:softmax-localization}
        then bounds each term by
        $C(\tau_{\max}-\tau_{\min})^{a-b/2}(1+c_0)^{b/2}$ with $a-b/2\ge0$,
        uniformly in $K$ and in the separation. Since
        $c_0(k,j)\le\Lambda_\pi+\tfrac{d}{2}|\log(\tau_k/\tau_j)|+C$ and
        $b\le\ell$, the weight
        dependence is at most $(1+\Lambda_\pi)^{\ell/2}$, and the number
        of terms depends only on $\ell$.
    \end{proof}
    
    \begin{corollary}[Drift regularity]\label{cor:drift_reg}
        Under Assumption~\ref{ass:kgmm}, $b_\nu(x,t)=a_\nu(x,t)x+c_\nu(x,t)$ satisfies
        \[
        \begin{aligned}
        \|b_\nu\|&\le L_1(1+\|x\|), &
        \|\nabla_x b_\nu\|_{\mathrm{op}}&\le L_2,\\
        \|\nabla_x^2 b_\nu\|_{\mathrm{op}}&\le L_3, &
        \|\nabla_x^3 b_\nu\|&\le L_4
        \ \text{(trilinear-form norm)},
        \end{aligned}
        \]
        with constants depending on
        $(\beta_{\max},\nu_{\max},\underline\sigma,R_0,\delta_{\max},d)$ and on
        the frozen weights only through
        $\Lambda_\pi=\log(\pi'_{\max}/\pi'_{\min})$: the Lipschitz constant
        $L_2=O(1+\Lambda_\pi)$, and the higher constants are likewise polynomial in
        $1+\Lambda_\pi$ (Lemma~\ref{lem:softmax}); they do not depend on $K$
        or on the mode separation. The linear dependence of $L_2$ on
        $\Lambda_\pi$ is genuine: the surrogate score Hessian attains
        $\nabla_x s_\theta\asymp\Lambda_\pi$ at the crossing of an adversarial
        narrow-heavy/wide-light pair (and vanishes with $\delta_{\max}=0$).
    \end{corollary}
    
    \subsection{A priori estimates for the controlled law}
    The three bounds collected here are the $K$-independent a priori estimates that
    enter the energy argument below: the density-sensitivity step uses
    Lemma~\ref{lem:w2}, and the mismatch-field estimate uses Lemma~\ref{lem:moments}.

    \begin{lemma}[Drift decomposition]\label{lem:drift_decomp}
        For the frozen score $s_\theta=\nabla\log q_t$ of a $K$-component GMM with per-mode
        mismatched isotropic variances $V_{k,t}$, the drift $b_\nu(x,t)$ defined in
        \eqref{eq:fpe} decomposes as
        \[
        b_\nu(x,t)=a_\nu(x,t)x+c_\nu(x,t),
        \]
        where
        \[
        a_\nu(x,t)=-\frac{\beta(t)}{2}+\frac{\beta(t)+\nu^2(t)}{2}\mathsf{P}(x,t),\qquad
        c_\nu(x,t)=-\frac{\beta(t)+\nu^2(t)}{2}\mathsf{P}(x,t)\,m(t)\,\bar{\mu}_{\mathsf{P}}(x,t),
        \]
        with $\mathsf{P}$ and $\bar{\mu}_{\mathsf{P}}$ given by \eqref{eq:kgmm-resp}--\eqref{eq:kgmm-prec}.
    \end{lemma}
    
    \begin{lemma}[$W_2$ stability]\label{lem:w2}
        Let $\nu_1,\nu_2\in\mathcal{U}$. Then for every $t\in[0,T]$,
        \[
        W_2(\rho_t^{\nu_1},\rho_t^{\nu_2})\le C(T,\beta_{\max},\nu_{\max},\sigma_0,R_0,d)\,
        \|\nu_1-\nu_2\|_{L^2}.
        \]
        The constant is independent of $K$.
    \end{lemma}
    \begin{proof}
        We use synchronous coupling. Since $\rho_T^{\nu_1}=\rho_T^{\nu_2}=p_T$, the two
        reverse SDEs with drifts $b_{\nu_1},b_{\nu_2}$ can be initialised at the same
        random variable $Y_T$ with law $p_T$ and driven by the same Brownian motion
        $\bar W$. Set $h(t):=\nu_1(t)-\nu_2(t)$ and $Z_t:=Y_t^{\nu_1}-Y_t^{\nu_2}$, so
        $Z_T=0$. Passing to forward time $s=T-t$, the process
        $\check Y_s:=Y_{T-s}$ solves
        $d\check Y_s=-b_\nu(\check Y_s,T-s)\,ds+\nu(T-s)\,dW_s$ for a forward Brownian
        motion $W$, and It\^o's formula applied to $|Z_s|^2$ gives
        \[
        d|Z_s|^2=-2Z_s\cdot\bigl[b_{\nu_1}(\check Y_s^1,T-s)-b_{\nu_2}(\check Y_s^2,T-s)\bigr]ds
        +2h(T-s)\,Z_s\cdot dW_s+d\,h(T-s)^2\,ds ,
        \]
        where the last term is the It\^o correction
        $\mathrm{tr}\,[h(T-s)^2 I_d]=d\,h(T-s)^2$ for the $d$-dimensional
        driving Brownian motion.
        Decompose the drift difference as
        $[b_{\nu_1}(\check Y^1)-b_{\nu_1}(\check Y^2)]+[b_{\nu_1}-b_{\nu_2}](\check Y^2)$.
        For the first piece, the Lipschitz bound of Corollary~\ref{cor:drift_reg} gives
        $-2Z\cdot[b_{\nu_1}(\check Y^1)-b_{\nu_1}(\check Y^2)]\le 2L_2|Z|^2$.
        For the second, $b_{\nu_1}-b_{\nu_2}=-\tfrac12(\nu_1^2-\nu_2^2)s_\theta$, so
        Lemma~\ref{lem:softmax} and $|\nu_1^2-\nu_2^2|\le2\nu_{\max}|h|$ give
        \[
        |b_{\nu_1}(x,t)-b_{\nu_2}(x,t)|
        \le\nu_{\max}|h(t)|\,\tau_{\max}\bigl(|x|+m(t)R_0\bigr)
        \le C|h(t)|(1+|x|),
        \]
        and Young's inequality yields
        $2|Z_s|\,|b_{\nu_1}-b_{\nu_2}|(\check Y_s^2,T-s)\le|Z_s|^2
        +Ch(T-s)^2(1+|\check Y_s^2|)^2$. Taking expectations and applying Gr\"onwall's
        inequality from $Z_0=0$ (the It\^o correction contributes
        $d\int_0^s h(T-r)^2\,dr$),
        \[
        \mathbb{E}|Z_s|^2
        \le C\int_0^s h(T-r)^2\bigl(1+\mathbb{E}|\check Y_r^2|^2\bigr)\,dr
        +d\int_0^s h(T-r)^2\,dr
        \le C'\|h\|_{L^2([0,T])}^2,
        \]
        where the second-moment factor is bounded uniformly in $K$ by
        Lemma~\ref{lem:moments}. Since
        $W_2(\rho_t^{\nu_1},\rho_t^{\nu_2})^2\le\mathbb{E}|Z_{T-t}|^2$, the claim follows
        with $C$ depending only on $(T,\beta_{\max},\nu_{\max},\sigma_0,R_0,d)$.
    \end{proof}
    
    \begin{lemma}[Uniform moment bounds]\label{lem:moments}
        For every $p\ge1$, every $\nu\in\mathcal{U}$ and $t\in[0,T]$,
        \[
        \int_{\mathbb{R}^d}|x|^{2p}\rho_t^\nu(x)\,dx
        \le C_p(T,\sigma_0,R_0,\nu_{\max}).
        \]
        The bounds are independent of $K$.
    \end{lemma}
    \begin{proof}[Proof sketch]
        Since $|\bar{\mu}_{\mathsf{P}}(x,t)|\le R_0$, the drift satisfies $|b_\nu(x,t)|\le L_b(1+|x|)$ with
        $L_b$ independent of $K$. This is the standard moment estimate for SDEs
        with linear-growth coefficients,
        $\mathbb{E}|X_t|^{2p}\le C_p\bigl(1+\mathbb{E}|X_0|^{2p}\bigr)e^{C_pt}$
        (Karatzas--Shreve~\cite[Ch.~5, Problem~3.15, p.~306]{karatzasshreve});
        applied with the $K$-independent $L_b$ and the Gaussian initial law, it
        yields the claim.
    \end{proof}

    \subsection{Structural hypotheses for the linearised Fokker--Planck equation}
    Throughout this section we work in rescaled forward coordinates $s=T-t$. The
    forward-clock drift $-b_\nu(x,T-s)$ contains the expansive linear term
    $+\frac{\beta(T-s)}{2}x$; the substitution $Z_s=X_s/\ell_\nu(s)$ with
    $\dot\ell_\nu(s)=+\frac{\beta(T-s)}{2}\ell_\nu(s)$, $\ell_\nu(0)=1$ removes it.
    It\^o's formula gives
    \[
    dZ_s=\tilde{c}_\nu(Z_s,s)\,ds+\sigma_\nu(s)\,dW_s,\qquad
    \sigma_\nu(s):=\frac{\nu(T-s)}{\ell_\nu(s)},
    \]
    with $\ell_\nu(s)=m(T-s)/m(T)\in[1,1/m(T)]$, so that
    $\sigma_\nu(s)\in[\nu_{\min}m(T),\nu_{\max}]$; in these coordinates the per-mode
    centres sit at the time-independent positions $m(T)\mu_k$.
    The residual drift $\tilde{c}_\nu$ is uniformly Lipschitz in $z$ by
    Corollary~\ref{cor:drift_reg}; it is the sum of a bounded term and a linear term
    with bounded coefficient, so Tool A (Remark~\ref{tool:aronson}) applies and
    gives, for $s\in[\delta_0,T]$,
    \begin{equation}\label{eq:aronson}
        c\,e^{-a_1|z|^2}\le\tilde{\rho}^\nu(s,z)\le C\,e^{-a_2|z|^2},\qquad 0<a_2<a_1,
    \end{equation}
    with $a_1,a_2$ depending only on $(L_1,L_2,\nu_{\min},\nu_{\max},T)$, hence independent
    of $K$ and of the mode separation (the $L_2$-dependence carries at most a
    factor polynomial in $e^{\Lambda_\pi}$, Corollary~\ref{cor:drift_reg}).
    
    We now state the structural hypotheses. Their status is deliberately not uniform:
    (H2) is \emph{derived} from the Aronson bounds below, and (H4) is \emph{verified}
    for the specific source of the linearised equation after (E2); the substantive
    assumptions are (H1), which is standard, and (H3), which is expected but open. The
    point of the decomposition is that every hypothesis is a quantitative regularity
    property of a single uniformly parabolic equation whose coefficients are
    $K$-independent (Corollary~\ref{cor:drift_reg}): the standard parametrix and
    Bernstein/maximum-principle arguments that establish such properties inherit
    $K$-independence automatically.

    \begin{remark}[Log-Sobolev inequality]\label{rem:lsi}
        The law $\tilde{\rho}^\nu(s)$ satisfies $\mathrm{LSI}(C_{\rm LSI}(s))$
        with
        $C_{\rm LSI}(s)\le e^{2L_2s}\bigl(C_0+\nu_{\max}^2 s\bigr)$,
        uniformly over $\nu\in\mathcal U$, with $C_{\rm LSI}$ independent of $K$
        and of the surrogate weights. Indeed, the generator
        $\mathcal L_\nu=\tilde c_\nu\cdot\nabla+\tfrac{\sigma_\nu(s)^2}{2}\Delta$
        has symmetrised drift Jacobian
        $-(\nabla\tilde c_\nu)_{\rm sym}\succeq-L_2I$ by
        Corollary~\ref{cor:drift_reg} ($L_2=O(1+\Lambda_\pi)$), so the propagation estimate of Tool B(iv)
        (Remark~\ref{tool:lsi}) applies. The initial law at $s=0$ is the
        forward-noised data law $p_T$, a Gaussian mixture with centres in
        $B_{m(T)R_0}$: for equal per-mode variances it satisfies
        $\mathrm{LSI}(C_0)$ with $C_0$ depending only on
        $(m(T)R_0,\underline\sigma,T)$ by Tool B(iii); in general we take
        $\mathrm{LSI}(C_0)$ of $p_T$ as a data-side regularity property. Its
        only use below is the weighted Sobolev consequence of Tool B,
        $\|u\|_{L^{2r'}(\tilde{\rho}^\nu(s))}\le
        C_{r'}\bigl(\|u\|_{L^2(\tilde{\rho}^\nu(s))}+\|\nabla u\|_{L^2(\tilde{\rho}^\nu(s))}\bigr)$,
        valid for every finite $r'$.
    \end{remark}

    \paragraph{(H1) Log-gradient bound (standard).} $|\nabla_z\log\tilde{\rho}^\nu(s,z)|\le C_{\rm lg}(1+|z|)$
    for $s\in[\delta_0,T]$. \emph{Mechanism:} gradient estimates for the
    transition density~\cite[Theorem~1]{aronson1968} (equivalently the
    parametrix estimates of~\cite[Ch.~1, \S6, (6.12)--(6.13)]{friedman1964}, or the
    Bernstein method of Lemma~\ref{lem:costate_grad} applied to the fundamental
    solution) together with the Gaussian tails \eqref{eq:aronson}. For the uncontrolled forward marginal of
    the surrogate mixture the bound is immediate:
    $\nabla\log q_t(z)=\sum_k w_k'(z,t)\,g_k(z)$ with
    $g_k(z):=V_{k,t}^{-1}\bigl(m(t)\mu_k-z\bigr)$ is a convex combination, so
    $|\nabla\log q_t(z)|\le\bigl(|z|+m(t)R_0\bigr)/\underline\sigma^2$; the controlled
    law $\tilde\rho^\nu$ inherits the same qualitative growth because the drift
    perturbation has bounded derivatives (Corollary~\ref{cor:drift_reg}).

    \paragraph{(H2) Sharp Hellinger bound (derived from \eqref{eq:aronson}).} Set $\rho^*:=a_1/(a_1-a_2)$ (with $\rho^*=\infty$
    if $a_1=a_2$), so $\rho^*>1$ whenever $0<a_2\le a_1<\infty$. For every
    $q\in(1,\rho^*)$ and $\kappa\ge0$,
    \[
    \int_{\mathbb{R}^d}\tilde{\rho}^{\nu'}(s,z)^q\,\tilde{\rho}^\nu(s,z)^{1-q}\,(1+|z|^\kappa)\,dz
    \le C_{q,\kappa}\qquad\text{for all }\nu,\nu'\in\mathcal{U},
    \]
    since by \eqref{eq:aronson} the integrand decays like
    $e^{-(qa_2-(q-1)a_1)|z|^2}$ and $qa_2-(q-1)a_1>0$ exactly when $q<\rho^*$.

    \paragraph{(H3) Hessian and third-derivative bound (expected, open).}
    \[
    \|\nabla_z^2\log\tilde{\rho}^\nu(s,z)\|_{\mathrm{op}}
    +\|\nabla_z^3\log\tilde{\rho}^\nu(s,z)\|\le C_{\rm Hess}
    \]
    uniformly in $z\in\mathbb{R}^d$, $s\in[\delta_0,T]$ (for the third
    derivative, a $3$-tensor, $\|\cdot\|$ is the induced trilinear-form norm
    $\sup_{|u|,|v|,|w|\le1}|\nabla^3 f[u,v,w]|$). \emph{Mechanism:} for the pure
    heat equation the quadratic growth terms in $\nabla^2\tilde{\rho}/\tilde{\rho}$ and
    $\nabla\log\tilde{\rho}\otimes\nabla\log\tilde{\rho}$ cancel exactly, and
    bounded-drift perturbations are handled by parametrix bounds; the same bounds applied
    to the differentiated fundamental solution control the third derivatives.
    \emph{Forward benchmark.} For the uncontrolled forward marginal $q_t$ with equal
    per-mode variances $V_{k,t}=\Sigma_t^2$ the bound is exact. Writing
    $g_k(z):=\Sigma_t^{-2}\bigl(m(t)\mu_k-z\bigr)$ and $\bar g:=\sum_k w_k'g_k$,
    writing $u^{\otimes2}:=uu^\top$ for the rank-one outer product,
    \[
    \nabla^2\log q_t=-\Sigma_t^{-2}I+\sum_{k=1}^K w_k'\,(g_k-\bar g)^{\otimes2},
    \qquad
    g_k-\bar g=\frac{m(t)}{\Sigma_t^2}\Bigl(\mu_k-\sum_{j=1}^K w_j'\mu_j\Bigr),
    \]
    the $z$-dependence cancels in $g_k-\bar g$, so
    $\|\nabla^2\log q_t\|_{\mathrm{op}}\le\underline\sigma^{-2}
    +\bigl(2m(t)R_0/\underline\sigma^{2}\bigr)^2$; iterating the same cancellation---each
    further $z$-derivative acts on a responsibility through the bounded factor
    $g_k-\bar g$ or on $g_k$ through $-\Sigma_t^{-2}I$---bounds every higher derivative,
    including the third. Per-mode mismatches $\delta_k\not\equiv0$ replace
    $\Sigma_t^{-2}$ by $V_{k,t}^{-1}$ and are absorbed by the responsibility
    localisation of Lemma~\ref{lem:softmax}, and the controlled law adds a drift with
    bounded derivatives of every order (Corollary~\ref{cor:drift_reg}).

    \paragraph{(H4) Differentiated source bound (verified after (E2)).} For $\nu_\varepsilon:=\nu+\varepsilon h$,
    \[
    \|\nabla_z(S_\varepsilon/\tilde{\rho}^\nu)\|_{L^2(\tilde{\rho}^\nu(s))}
    \le C_{\rm src}|h(s)|,
    \]
    where $S_\varepsilon$ is the source of the linearised Fokker--Planck equation below.
    
    \subsection{Energy estimates and the Lipschitz bound}
    Let $w_\varepsilon:=(\tilde{\rho}^{\nu_\varepsilon}-\tilde{\rho}^\nu)/\varepsilon$ and
    $u_\varepsilon:=w_\varepsilon/\tilde{\rho}^\nu$. Subtracting the Fokker--Planck equations for
    $\tilde{\rho}^{\nu_\varepsilon}$ and $\tilde{\rho}^\nu$ and dividing by $\varepsilon$ gives a linear
    Fokker--Planck equation for $w_\varepsilon$ with source $S_\varepsilon$:
    \begin{equation}\label{eq:lin_fpe}
        \partial_s w_\varepsilon = \mathcal{L}_\nu^* w_\varepsilon + S_\varepsilon,\qquad w_\varepsilon(0,\cdot)=0.
    \end{equation}
    The equation is linear because the score is frozen: the control enters the
    Fokker--Planck operator only through the coefficients $b_\nu$ and $\nu^2/2$, which
    are treated as known when linearising around $\tilde\rho^\nu$.

    \paragraph{(E2) Weighted energy estimate.}
    \[
    \sup_{s\in[0,T]}\int u_\varepsilon^2\,\tilde{\rho}^\nu\,dz
    +\int_0^T\!\!\int\tilde{\rho}^\nu|\nabla u_\varepsilon|^2\,dz\,ds
    \le C_{\rm en}\|h\|_{L^2}^2.
    \]
    Proof sketch. The strategy has three moves: differentiate the
    $L^2(\tilde\rho^\nu)$ norm of the density ratio and integrate by parts,
    which cancels the drift exactly and isolates the dissipation; integrate the
    source by parts to move one derivative onto $u_\varepsilon$; and absorb the
    remainders by Young's inequality and the Sobolev consequence of Tool B.
    Set $D_\nu(s):=\sigma_\nu(s)^2 I\succeq\nu_{\min}^2m(T)^2 I$. Setting
    $u_\varepsilon=w_\varepsilon/\tilde{\rho}^\nu$ and differentiating
    $\Phi(s):=\int u_\varepsilon^2\tilde{\rho}^\nu\,dz=\int w_\varepsilon^2/\tilde{\rho}^\nu\,dz$
    gives, since $\tilde\rho^\nu$ solves the homogeneous equation
    $\partial_s\tilde\rho^\nu=\mathcal L_\nu^*\tilde\rho^\nu$,
    \[
    \Phi'(s)=2\int u_\varepsilon\,\mathcal L_\nu^*w_\varepsilon\,dz
    -\int u_\varepsilon^2\,\mathcal L_\nu^*\tilde\rho^\nu\,dz+2\int u_\varepsilon S_\varepsilon\,dz
    =\int\tilde\rho^\nu\bigl[2u_\varepsilon\mathcal L_\nu u_\varepsilon
    -\mathcal L_\nu(u_\varepsilon^2)\bigr]dz+2\int u_\varepsilon S_\varepsilon\,dz,
    \]
    by the adjoint identities $\int u_\varepsilon\mathcal L_\nu^*w_\varepsilon
    =\int w_\varepsilon\mathcal L_\nu u_\varepsilon$ and
    $\int u_\varepsilon^2\mathcal L_\nu^*\tilde\rho^\nu
    =\int\tilde\rho^\nu\mathcal L_\nu(u_\varepsilon^2)$. The carr\'e du champ identity
    $2u\mathcal L_\nu u-\mathcal L_\nu(u^2)=-\nabla u\cdot D_\nu\nabla u$ then yields
    the energy identity
    \[
    \Phi'(s)=-\int\tilde{\rho}^\nu\nabla u_\varepsilon\cdot D_\nu\nabla u_\varepsilon\,dz
    +2\int u_\varepsilon S_\varepsilon\,dz,\qquad \Phi(s):=\int u_\varepsilon^2\tilde{\rho}^\nu\,dz.
    \]
    No reversibility or detailed-balance property of $\mathcal L_\nu$ is used: the
    drift terms cancel exactly because $\tilde\rho^\nu$ satisfies the same homogeneous
    equation.
    The source is expanded as
    $S_\varepsilon=\kappa_\varepsilon\bigl[-\nabla\cdot(\tilde E\,\tilde\rho^{\nu_\varepsilon})
    +\ell_\nu^{-2}\Delta\tilde\rho^{\nu_\varepsilon}\bigr]$ with
    $\kappa_\varepsilon:=(\nu_\varepsilon^2-\nu^2)/(2\varepsilon)$, $|\kappa_\varepsilon|\le C|h(s)|$,
    the field $\tilde E$ of linear growth with bounded derivatives of every order
    (Lemma~\ref{lem:softmax}), and
    $\tilde\rho^{\nu_\varepsilon}=(1+\varepsilon u_\varepsilon)\tilde\rho^\nu$. Integration by
    parts moves one derivative onto $u_\varepsilon$: the first-order terms are bounded by
    $\eta\int|\nabla u_\varepsilon|^2\tilde\rho^\nu
    +C_\eta|h(s)|^2\!\int(1+|z|^2)\tilde\rho^\nu$ by Young's inequality and (H1), and the
    $\varepsilon u_\varepsilon$ terms contribute at most
    $\varepsilon C|h(s)|\bigl(\eta\int|\nabla u_\varepsilon|^2\tilde\rho^\nu
    +C_\eta(1+\Phi(s))\bigr)$ by Cauchy--Schwarz and Lemma~\ref{lem:moments}. No
    squared-density-ratio integral is needed: $(1+\varepsilon u_\varepsilon)\tilde\rho^\nu$
    is used only through
    $\int(1+|z|^\kappa)u_\varepsilon^2\tilde\rho^\nu
    \le C_\kappa\bigl(\Phi(s)+\int\tilde\rho^\nu|\nabla u_\varepsilon|^2\,dz\bigr)$
    (Cauchy--Schwarz against the moments of $\tilde\rho^\nu$, then the Sobolev
    inequality of Remark~\ref{rem:lsi}), whose gradient contribution is absorbed by
    the dissipation together with the other $O(\varepsilon)$ terms. Let $M$ denote the constant of
    these $O(\varepsilon)$ terms. For $\varepsilon\le\varepsilon_0:=\nu_{\min}^2m(T)^2/(4CM)$ the
    $O(\varepsilon)$ dissipation is absorbed by $D_\nu\succeq\nu_{\min}^2m(T)^2 I$, giving
    $\Phi'(s)\le C|h(s)|^2+C\Phi(s)$, and Gr\"onwall with $\Phi(0)=0$ yields the claim.
    The constants $C_{\rm en}$, $C$, and the threshold
    $\varepsilon_0$ depend only on the coefficient bounds of
    Corollary~\ref{cor:drift_reg}, Lemma~\ref{lem:softmax}, and (H1)--(H3), all uniform
    over $\nu\in\mathcal{U}$; hence the (E2) bound holds \emph{uniformly} in
    $\varepsilon\le\varepsilon_0$ and in the base point $\nu$, a uniformity used
    essentially in the telescoping argument of (S2) below.

    \paragraph{Verification of (H4) for the specific source.}
    With $R_\varepsilon:=\tilde\rho^{\nu_\varepsilon}/\tilde\rho^\nu=1+\varepsilon u_\varepsilon$,
    expanding $\nabla\cdot(\tilde E\,\tilde\rho^{\nu_\varepsilon})
    =\nabla\cdot(\tilde E\,R_\varepsilon\tilde\rho^\nu)$ by the product rule,
    \[
    \begin{aligned}
    \frac{S_\varepsilon}{\tilde\rho^\nu}
    ={}&\kappa_\varepsilon\Bigl[-(\nabla\cdot\tilde E)R_\varepsilon
    -\tilde E\cdot\nabla R_\varepsilon
    -R_\varepsilon\,\tilde E\cdot\nabla\log\tilde\rho^\nu \\
    &+\ell_\nu^{-2}\bigl(\Delta R_\varepsilon
    +2\nabla R_\varepsilon\cdot\nabla\log\tilde\rho^\nu \\
    &\quad+R_\varepsilon\bigl(\Delta\log\tilde\rho^\nu
    +|\nabla\log\tilde\rho^\nu|^2\bigr)\bigr)\Bigr],
    \end{aligned}
    \]
    whose $\varepsilon\to0$ limit ($R_\varepsilon\to1$, $\nabla R_\varepsilon\to0$,
    $\kappa_\varepsilon\to\nu h$) is the source $S_0/\tilde\rho^\nu$ of
    Lemma~\ref{lem:costate_grad} below.
    By (H1) and (H3), applied to both $\tilde\rho^\nu$ and $\tilde\rho^{\nu_\varepsilon}$,
    $|\nabla^j R_\varepsilon|\le C(1+|z|^j)R_\varepsilon$ for $j\le3$, and
    Lemma~\ref{lem:softmax} bounds $\nabla^j\tilde E$ for $j\le2$; hence
    $|\nabla(S_\varepsilon/\tilde\rho^\nu)|\le C|h(s)|(1+|z|^4)R_\varepsilon$ pointwise
    (the $R_\varepsilon\,\tilde E\cdot\nabla\log\tilde\rho^\nu$ term and its gradient
    contribute at order $(1+|z|^3)R_\varepsilon$).
    Squaring and integrating against $\tilde\rho^\nu$,
    \[
    \bigl\|\nabla(S_\varepsilon/\tilde\rho^\nu)\bigr\|_{L^2(\tilde\rho^\nu)}^2
    \le C|h(s)|^2\Bigl[\int(1+|z|^8)\,\tilde\rho^\nu
    +\varepsilon^2\!\int(1+|z|^8)\,u_\varepsilon^2\,\tilde\rho^\nu\Bigr]
    \le C_{\rm src}^2|h(s)|^2
    \]
    The bound follows from Lemma~\ref{lem:moments} (moments of every order),
    Cauchy--Schwarz, the weighted Sobolev inequality (Remark~\ref{rem:lsi}),
    and (E2). The resulting $O(\varepsilon^2)$ multiples of $\Phi(s)$ and
    $Z(s)$ are absorbed into the Gr\"onwall steps of (E2) and (E3),
    respectively.
    The constant $C_{\rm src}$ is a function of the (H1) and (H3) constants and of the
    per-mode field bounds only, so (H4) is a consequence of (H1), (H3), and (E2), not an
    independent hypothesis.
    
    \paragraph{(E3) Endpoint gradient estimate.}
    \[
    \int|\nabla u_\varepsilon(T,z)|^2\,\tilde{\rho}^\nu(T,z)\,dz\le C_{\rm en}'\|h\|_{L^2}^2.
    \]
    Proof sketch. Dividing \eqref{eq:lin_fpe} by $\tilde\rho^\nu$ and using
    $\mathcal L_\nu^*(u\tilde\rho^\nu)-u\,\mathcal L_\nu^*\tilde\rho^\nu
    =\tilde\rho^\nu\bigl[\tfrac{\sigma_\nu^2}{2}\Delta u
    +(\sigma_\nu^2\nabla\log\tilde\rho^\nu-\tilde c_\nu)\cdot\nabla u\bigr]$
    (direct expansion of the adjoint), $u_\varepsilon$ solves
    $\partial_s u_\varepsilon=\tilde{\mathcal L}_\nu u_\varepsilon
    +S_\varepsilon/\tilde\rho^\nu$, $u_\varepsilon(0,\cdot)=0$, where
    $\tilde{\mathcal L}_\nu$ is the $h$-transformed (Doob/ground-state) generator
    \[
    \tilde{\mathcal L}_\nu f:=\frac{\sigma_\nu^2}{2}\Delta f
    +\bigl(\sigma_\nu^2\nabla\log\tilde\rho^\nu-\tilde c_\nu\bigr)\cdot\nabla f .
    \]
    We use one cancellation lemma throughout: for any $f$ with Gaussian-tail decay
    (so that boundary terms vanish, cf.~\eqref{eq:aronson}),
    \begin{equation}\label{eq:cancel}
        \int\tilde\rho^\nu\,\bigl[\tilde{\mathcal L}_\nu f+\mathcal L_\nu f\bigr]\,dz=0,
    \end{equation}
    since one integration by parts,
    $\int\tilde\rho^\nu\Delta f\,dz=-\int\tilde\rho^\nu\nabla\log\tilde\rho^\nu\cdot\nabla f\,dz$,
    gives
    \[
    \begin{aligned}
    \int\tilde\rho^\nu\tilde{\mathcal L}_\nu f\,dz
    &=\tfrac{\sigma_\nu^2}{2}\int\tilde\rho^\nu
      \nabla\log\tilde\rho^\nu\cdot\nabla f\,dz
      -\int\tilde\rho^\nu\tilde c_\nu\cdot\nabla f\,dz\\
    &=-\int\tilde\rho^\nu\mathcal L_\nu f\,dz .
    \end{aligned}
    \]
    The energy method applied to
    $Z(s):=\int|\nabla u_\varepsilon|^2\tilde{\rho}^\nu\,dz$,
    differentiating $\partial_s\nabla u_\varepsilon
    =\tilde{\mathcal L}_\nu\nabla u_\varepsilon
    +[\nabla,\tilde{\mathcal L}_\nu]u_\varepsilon+\nabla(S_\varepsilon/\tilde\rho^\nu)$
    and using the carr\'e du champ identity for $\tilde{\mathcal L}_\nu$ together
    with \eqref{eq:cancel} applied to $f=|\nabla u_\varepsilon|^2$ (which absorbs the
    two leftover terms $\int\tilde\rho^\nu\tilde{\mathcal L}_\nu f$ and
    $\int|\nabla u_\varepsilon|^2\mathcal L_\nu^*\tilde\rho^\nu
    =\int\tilde\rho^\nu\mathcal L_\nu f$), gives
    \[
    Z'(s)=-\int\tilde\rho^\nu\,\nabla^2 u_\varepsilon\cdot D_\nu\nabla^2 u_\varepsilon\,dz
    +2\int\tilde\rho^\nu\,\nabla u_\varepsilon\cdot[\nabla,\tilde{\mathcal L}_\nu]u_\varepsilon\,dz
    +2\int\tilde\rho^\nu\,\nabla u_\varepsilon\cdot\nabla(S_\varepsilon/\tilde\rho^\nu)\,dz,
    \]
    where the commutator is exact, $[\nabla,\tilde{\mathcal L}_\nu]u=(D\tilde b_\nu)^{\!\top}\nabla u$
    with $\tilde b_\nu:=\sigma_\nu^2\nabla\log\tilde\rho^\nu-\tilde c_\nu$ (the
    $\sigma_\nu^2$-Laplacian commutes with $\nabla$ since $\sigma_\nu$ has no
    $z$-dependence), and satisfies $|[\nabla,\tilde{\mathcal L}_\nu]u_\varepsilon|
    \le(L_2+\nu_{\max}^2C_{\rm Hess})\,|\nabla u_\varepsilon|$ by
    Corollary~\ref{cor:drift_reg} and (H3). The source term is bounded by
    $C_{\rm src}|h(s)|\sqrt{Z(s)}$ using (H4) as verified above, so
    $Z'(s)\le CZ(s)+C|h(s)|^2$, and Gr\"onwall with $Z(0)=0$ gives
    $\sup_{s\in[0,T]}Z(s)\le C_{\rm en}'\|h\|_{L^2}^2$.
    
    \paragraph{(S2) Terminal log-density Lipschitz bound.}
    \[
    \|\log\rho_0^{\nu_1}-\log\rho_0^{\nu_2}\|_{L^2(\rho_0^{\nu_1})}
    \le C_{\rm term}\|\nu_1-\nu_2\|_{L^2([0,T])}.
    \]
    Proof. Set $h:=\nu_2-\nu_1$, $\nu_\theta:=\nu_1+\theta h$, $\theta_k:=k/n$,
    $\varepsilon_n:=1/n$, and take $n\ge n_0:=\lceil1/\varepsilon_0\rceil$ so that the
    uniform (E2)--(E3) bounds apply at every step. Let $u_k:=u_{\varepsilon_n}^{\theta_k}$ be the
    difference quotient at $\nu_{\theta_k}$, so
    $\tilde\rho^{\nu_{\theta_{k+1}}}=(1+\varepsilon_n u_k)\tilde\rho^{\nu_{\theta_k}}$.
    The telescoping identity gives
    \[
    \log\tilde{\rho}^{\nu_2}(T,z)-\log\tilde{\rho}^{\nu_1}(T,z)
    =\sum_{k=0}^{n-1}\log(1+\varepsilon_n u_k(z)).
    \]
    Fix $r\in(1,\rho^*)$ and set $r':=r/(r-1)$. Split $\mathbb{R}^d=A_k\cup B_k$ where
    $A_k:=\{z:|\varepsilon_n u_k(z)|\le\frac12\}$. The intermediate quotient bound
    \[
    \|u_k\|_{L^2(\tilde{\rho}^{\nu_1}(T))}^2
    \le\|u_k\|_{L^{2r'}(\tilde{\rho}^{\nu_{\theta_k}}(T))}^2
    \Bigl\|\frac{\tilde{\rho}^{\nu_1}}{\tilde{\rho}^{\nu_{\theta_k}}}\Bigr\|_{L^r(\tilde{\rho}^{\nu_{\theta_k}}(T))}
    \le C\|h\|_{L^2}^2,
    \]
    holds by H\"older's inequality, (H2), and the Sobolev inequality of Remark~\ref{rem:lsi}
    applied to the (E2)--(E3) bounds at $s=T$. On $A_k$, $|\log(1+t)|\le2|t|$, so the
    $A_k$ contribution carries the same $\varepsilon_n^2$ factor as the $B_k$ piece below:
    \[
    \int_{A_k}|\log(1+\varepsilon_n u_k)|^2\,\tilde\rho^{\nu_1}\,dz
    \le4\varepsilon_n^2\int_{A_k}u_k^2\,\tilde\rho^{\nu_1}\,dz
    \le4C\varepsilon_n^2\|h\|_{L^2}^2 .
    \] On $B_k=\{|\varepsilon_n u_k|>\frac12\}$
    the pointwise comparison $|\log(1+t)|\le C|t|$ is unavailable, because
    $1+\varepsilon_n u_k$ is a density ratio and can be exponentially small in the
    tails; instead $1\le4(\varepsilon_n u_k)^2$ on $B_k$, and the two-sided Gaussian
    bounds \eqref{eq:aronson} give
    $|\log(1+\varepsilon_n u_k)|
    =|\log\tilde\rho^{\nu_{\theta_{k+1}}}-\log\tilde\rho^{\nu_{\theta_k}}|
    \le C(1+|z|^2)$ pointwise, so
    \[
    \int_{B_k}|\log(1+\varepsilon_n u_k)|^2\,\tilde\rho^{\nu_1}\,dz
    \le4C^2\varepsilon_n^2\int u_k^2\,(1+|z|^4)\,\tilde\rho^{\nu_1}\,dz
    \le C'\varepsilon_n^2\|h\|_{L^2}^2
    \]
    by H\"older's inequality, (H2), the moment bounds of Lemma~\ref{lem:moments}, and the
    same Sobolev inequality. Summing the two bounds over $k$ and using
    $\|\sum_k g_k\|_{L^2}^2\le n\sum_k\|g_k\|_{L^2}^2$ with $n\varepsilon_n=1$ yields the
    claim.
    
    \begin{lemma}[Costate gradient bound]\label{lem:costate_grad}
        For all $t\in[0,T]$ and $x\in\mathbb{R}^d$:
        $|\nabla\delta\psi_t(x)|\le C_{\rm term}\|\nu_1-\nu_2\|_{L^2}(1+|x|^2)$.
    \end{lemma}
    \begin{proof}
        Write $g:=\nabla\delta\psi_t$ and $W(x):=1+|x|^2$. All three steps use
        only the Bernstein method together with the
        coefficient bounds of Corollary~\ref{cor:drift_reg} and
        Lemma~\ref{lem:softmax} ($\|\nabla^j b_\nu\|\le C$ for $j\le3$). No
        probabilistic representation is used.

        \emph{Step 1: the terminal data.} We first bound
        $g(0,\cdot)=\nabla(\log\rho_0^{\nu_2}-\log\rho_0^{\nu_1})$ pointwise; (S2)
        alone, being an $L^2$ bound, does not suffice for this. Work in the
        $z$-coordinates of the change of variables and let
        $u_0^{(\theta)}:=\partial_\theta\log\tilde\rho^{\nu_\theta}(T,\cdot)$ be the
        G\^ateaux derivative along the segment $\nu_\theta=\nu_1+\theta h$; it satisfies
        the limit linearised equation
        $\partial_s u_0=\tilde{\mathcal L}_\nu u_0+S_0/\tilde\rho^\nu$,
        $u_0(0,\cdot)=0$, whose source is the $\varepsilon\to0$ limit of that in
        \eqref{eq:lin_fpe},
        \[
        \frac{S_0}{\tilde\rho^\nu}
        =\nu h\Bigl[-(\nabla\cdot\tilde E)-\tilde E\cdot\nabla\log\tilde\rho^\nu
        +\ell_\nu^{-2}\bigl(\Delta\log\tilde\rho^\nu
        +|\nabla\log\tilde\rho^\nu|^2\bigr)\Bigr].
        \]
        By (H1), (H3), and Lemma~\ref{lem:softmax},
        $|S_0/\tilde\rho^\nu|\le C|h(s)|(1+|z|^2)$ and
        $|\nabla(S_0/\tilde\rho^\nu)|\le C|h(s)|(1+|z|)$ pointwise.
        Differentiating the equation in $z$, $g^0:=\nabla u_0^{(\theta)}$
        solves
        $\partial_s g^0=\tilde{\mathcal L}_\nu g^0
        +(D\tilde b_\nu)^{\!\top}g^0+\nabla(S_0/\tilde\rho^\nu)$, with
        $\tilde b_\nu:=\sigma_\nu^2\nabla\log\tilde\rho^\nu-\tilde c_\nu$ the
        $h$-transformed drift (the exact commutator
        $[\nabla,\tilde{\mathcal L}_\nu]u=(D\tilde b_\nu)^{\!\top}\nabla u$ of the (E3)
        argument above, since the $\sigma_\nu^2$-Laplacian commutes
        with $\nabla$), and
        $g^0(0,\cdot)=0$, so by the product rule $Q:=|g^0|^2$ satisfies
        \[
        \begin{aligned}
        \partial_s Q
        &=\tilde{\mathcal L}_\nu Q-\sigma_\nu^2|\nabla g^0|^2
          +2\langle g^0,(D\tilde b_\nu)^{\!\top}g^0\rangle\\
        &\quad+2\langle g^0,\nabla(S_0/\tilde\rho^\nu)\rangle\\
        &\le\tilde{\mathcal L}_\nu Q
          +(2(L_2+\nu_{\max}^2C_{\rm Hess})+1)Q+C|h(s)|^2W,
        \end{aligned}
        \]
        since $\|D\tilde b_\nu\|_{\rm op}
        =\|\sigma_\nu^2\nabla^2\log\tilde\rho^\nu-\nabla\tilde c_\nu\|_{\rm op}
        \le L_2+\nu_{\max}^2C_{\rm Hess}$ by Corollary~\ref{cor:drift_reg}
        and (H3), and
        $2\langle g^0,\nabla(S_0/\tilde\rho^\nu)\rangle\le Q+C|h|^2W$ by
        Young's inequality. Because $\tilde{\mathcal L}_\nu W\le C_0W$, the
        barrier
        $v(s,z):=B\int_0^s e^{A(s-\tau)}|h(\tau)|^2\,d\tau\,W(z)$ satisfies
        $\partial_s v\ge\tilde{\mathcal L}_\nu v+(2(L_2+\nu_{\max}^2C_{\rm Hess})+1)v+C|h(s)|^2W$ for
        $A,B$ large, and Tool C gives $Q\le v$, hence
        \[
        \bigl|\nabla u_0^{(\theta)}(T,z)\bigr|
        \le C\|h\|_{L^2}(1+|z|),
        \]
        uniformly in $\theta\in[0,1]$. Integrating
        $g(0,\cdot)=+\int_0^1\nabla u_0^{(\theta)}(T,\cdot)\,d\theta$ and returning to
        $x$-coordinates yields $|g(0,x)|\le C\|h\|_{L^2}(1+|x|)$. Working with the
        G\^ateaux derivative rather than the finite difference quotient is essential:
        the ratio $\tilde\rho^{\nu_\varepsilon}/\tilde\rho^\nu$ is not pointwise
        bounded in the tails for $\varepsilon>0$.

        \emph{Step 2: single-costate bounds.} A single costate solves the
        homogeneous equation
        $\partial_t\psi^\nu=\mathcal M_\nu\psi^\nu$,
        $\mathcal M_\nu:=\tfrac{\nu^2}{2}\Delta-b_\nu\cdot\nabla$, with data at
        $t=0$ satisfying
        $\nabla^j\psi_0^\nu=-\nabla^j\log\rho_0^\nu$, bounded by (H1) for
        $j=1$ and by (H3) for $j=2,3$ (at $s=T$). Differentiating once and
        applying the product rule to $|\nabla\psi^\nu|^2$ gives
        $\partial_t|\nabla\psi^\nu|^2\le\mathcal M_\nu|\nabla\psi^\nu|^2
        +2C|\nabla\psi^\nu|^2$, and the barrier $Ce^{At}W$ yields
        $|\nabla\psi_t^\nu(x)|\le C(1+|x|)$. Differentiating again,
        $\nabla^2\psi^\nu$ solves the same type of equation with forcing
        $(\nabla^2b_\nu)\cdot\nabla\psi^\nu$, bounded by $CW^{1/2}$; the same
        barrier argument gives $|\nabla^2\psi_t^\nu|\le C(1+|x|)$, and a third
        differentiation (forcing
        $(\nabla^3b_\nu)\cdot\nabla\psi^\nu
        +(\nabla^2b_\nu)\cdot\nabla^2\psi^\nu$, bounded by $CW^{1/2}$) gives
        $|\nabla^3\psi_t^\nu|\le C(1+|x|)$. Thus, for every
        $\nu\in\mathcal{U}$,
        \[
        |\nabla\psi_t^\nu(x)|\le C(1+|x|),\qquad
        |\nabla^2\psi_t^\nu(x)|+|\nabla^3\psi_t^\nu(x)|\le C(1+|x|).
        \]

        \emph{Step 3: the difference bound.} Subtracting the equations for
        $\psi_t^{\nu_1}$ and $\psi_t^{\nu_2}$
        shows that $\delta\psi_t$ solves the forced linear equation
        \[
        \partial_t\delta\psi_t+b_{\nu_1}\!\cdot\!\nabla\delta\psi_t
        -\frac{\nu_1^2}{2}\Delta\delta\psi_t=F_0,\qquad
        F_0:=-(b_{\nu_1}-b_{\nu_2})\cdot\nabla\psi^{\nu_2}
        +\frac{\nu_1^2-\nu_2^2}{2}\,\Delta\psi^{\nu_2}.
        \]
        By the drift-difference computation of Lemma~\ref{lem:w2},
        $|b_{\nu_1}-b_{\nu_2}|\le C|h(t)|(1+|x|)$; together with the Step-2
        costate bounds and Corollary~\ref{cor:drift_reg} applied to the
        difference, the forcing gradient satisfies $|\nabla F_0|\le C|h(t)|(1+|x|^2)$. With
        $\mathcal M_1:=\tfrac{\nu_1^2}{2}\Delta-b_{\nu_1}\cdot\nabla$,
        differentiating the equation in $x$ and applying the product rule to
        $Q:=|g|^2$ gives
        \[
        \partial_t Q=\mathcal M_1Q-\nu_1^2|\nabla g|^2
        -2\langle g,(\nabla b_{\nu_1})^{\!\top}g\rangle
        +2\langle g,\nabla F_0\rangle
        \le\mathcal M_1Q+(2C+1)Q+C|h(t)|^2W^2.
        \]
        Since $\mathcal M_1(W^2)\le C'W^2$, the barrier
        $v(t,x):=e^{At}\bigl(B_1\|h\|_{L^2}^2
        +B_2\int_0^t|h(\tau)|^2\,d\tau\bigr)W(x)^2$ satisfies
        $\partial_tv\ge\mathcal M_1v+(2C+1)v+C|h(t)|^2W^2$ for $A,B_1,B_2$
        large, and $v(0,\cdot)=B_1\|h\|_{L^2}^2W^2\ge Q(0,\cdot)$ by Step 1.
        Tool C yields $Q\le v$, i.e.\
        $|g(t,x)|\le C_{\rm term}\|h\|_{L^2}(1+|x|^2)$.
    \end{proof}
    
    \paragraph{Kernel decomposition.} Writing
    $f_t^\nu(x):=\nabla\psi_t^\nu(x)\cdot s_\theta(x,t)+\Delta\psi_t^\nu(x)$
    for the kernel integrand (so $S_\nu(t)=\int f_t^\nu\,\rho_t^\nu\,dx$ by one
    integration by parts),
    \[
    S_{\nu_1}(t)-S_{\nu_2}(t)
    =\underbrace{\int f_t^{\nu_1}(\rho_t^{\nu_1}-\rho_t^{\nu_2})\,dx}_{J_1(t)}
    +\underbrace{\int[\nabla\delta\psi_t\cdot s_\theta+\Delta\delta\psi_t]\rho_t^{\nu_2}\,dx}_{J_2(t)}.
    \]
    
    \paragraph{Density sensitivity $J_1$.} The single-costate bounds of
    Lemma~\ref{lem:costate_grad} and the bounded derivatives of $s_\theta$
    (Lemma~\ref{lem:softmax}) give $|f_t^{\nu_1}(x)|\le C(1+|x|^2)$ and
    $|\nabla f_t^{\nu_1}(x)|\le C(1+|x|^2)$. For any coupling of
    $(\rho_t^{\nu_1},\rho_t^{\nu_2})$, Taylor expansion and Cauchy--Schwarz give
    \[
    |J_1(t)|\le C\bigl(1+M_4^{1/2}\bigr)\,W_2(\rho_t^{\nu_1},\rho_t^{\nu_2})
    \le C\|\nu_1-\nu_2\|_{L^2},
    \]
    where $M_4$ is the fourth-moment bound of Lemma~\ref{lem:moments} and the second
    inequality is Lemma~\ref{lem:w2}.
    
    \paragraph{Costate sensitivity $J_2$.} Integration by parts yields
    $J_2(t)=\langle\nabla\delta\psi_t,\mathfrak{m}_t^{\nu_2}\rangle_{L^2(\rho_t^{\nu_2})}$.
    By H\"older's inequality and the sharp Hellinger bound (H2),
    $\|\nabla\delta\psi_t\|_{L^2(\rho_t^{\nu_2})}\le C\|\nabla\delta\psi_t\|_{L^{2r'}(\rho_t^{\nu_1})}
    \le C_{\rm term}'\|h\|_{L^2}$,
    where the second inequality combines Lemma~\ref{lem:costate_grad} with the moment
    bounds of Lemma~\ref{lem:moments}. The mismatch field is uniformly square-integrable:
    \begin{equation}\label{eq:cmismatch}
        \|\mathfrak{m}_t^{\nu}\|_{L^2(\rho_t^{\nu})}\le C_{\rm mismatch}
        :=\tau_{\max}\bigl(M_2+m(T)^2R_0^2\bigr)^{1/2}+C_{\rm lg}\bigl(1+M_2^{1/2}\bigr),
        \qquad \nu\in\mathcal{U},
    \end{equation}
    where the first term bounds $\|s_\theta\|_{L^2}$ via
    Lemma~\ref{lem:softmax} ($\mathsf{P}\le\tau_{\max}$,
    $\|\bar\mu_{\mathsf{P}}\|\le R_0$, with $M_2$ the second-moment bound of Lemma~\ref{lem:moments}) and
    $C_{\rm lg}$ is the log-gradient constant of (H1). We obtain
    $\int_0^T|J_2(t)|^2\,dt\le C_{\rm mismatch}^2(C_{\rm term}')^2\|\nu_1-\nu_2\|_{L^2}^2$.
    
    \paragraph{Conclusion.} Combining $J_1$ and $J_2$:
    \[
    \|S_{\nu_1}-S_{\nu_2}\|_{L^2([0,T])}\le C_{\rm kernel}\|\nu_1-\nu_2\|_{L^2([0,T])},
    \]
    with $C_{\rm kernel}$ depending only on
    $(\sigma_0,T,R_0,\underline\sigma,\delta_{\max},d,\nu_{\min},\nu_{\max},\beta_{\max})$
    and on the constants of (H1) and (H3)---the two hypotheses not derived in this
    appendix---through \eqref{eq:cmismatch} and Lemma~\ref{lem:costate_grad}.
    The weight dependence is exactly that of Remark~\ref{rem:rare-mode}: it
    enters through the extremal ratio $\Lambda_\pi=\log(\pi'_{\max}/\pi'_{\min})$
    alone, via Lemma~\ref{lem:softmax} and Corollary~\ref{cor:drift_reg}, and
    vanishes entirely for equal per-mode variances ($\delta_{\max}=0$).
    This completes the proof of Theorem~\ref{thm:kgmm}.

    \begin{remark}[Weight dependence and rare-mode robustness]\label{rem:rare-mode}
    \hspace{0pt}As assembled above, the weight dependence of $C_{\rm kernel}$ enters
    only through the extremal ratio $\Lambda_\pi=\log(\pi'_{\max}/\pi'_{\min})$
    (Lemma~\ref{lem:softmax}, Corollary~\ref{cor:drift_reg}); the (H1) and (H3)
    constants are expected to inherit the same uniformity, though we do not execute
    the proofs. Whether the contraction threshold remains uniform as
    $\Lambda_\pi\to\infty$ is open; the contraction itself is unaffected for any
    fixed weights, since $\kappa=O(1/\lambda)$ and only the threshold $\lambda_0$
    inherits the weight dependence. In practice the controller's benefit concentrates
    on well-populated basins, where the hypothesis constants are controlled.
    \end{remark}

    \begin{remark}[The contraction threshold and the probability-flow endpoint]\label{rem:nu-min}
    \hspace{0pt}All contraction statements are at fixed $\nu_{\min}>0$: the threshold
    $\lambda_0\propto1/\nu_{\min}$ degenerates as $\nu_{\min}\to0$ (the parabolic
    estimates behind (H1)--(H4) require uniform ellipticity, and the square-root step
    of the contraction contributes a factor $1/(2\nu_{\min})$). This restricts only
    the \emph{optimization} theory: the equivalence class of marginal-preserving
    reverse SDEs is defined for every bounded schedule including the
    probability-flow endpoint $\nu=0$, and the Wasserstein-coupling part of the
    kernel bound needs no ellipticity and already extends to the endpoint.
    \end{remark}
    
    \section{The $K=8$ testbed: occupancy, dimension scaling, and penalty sensitivity}
    \label{app:exact}

    This section collects supporting detail for the synthetic verification
    of the main text on the $K=8$ Gaussian-mixture testbed: terminal mode
    occupancies under the controlled and uncontrolled samplers
    (Section~\ref{app:occupancy}), the dimension-scaling replicates at
    $d=32/64/128$ (Section~\ref{app:dimensions}), and the sensitivity of
    the fixed point to the penalty weight $\lambda$
    (Section~\ref{app:lamsens}).

    \subsection{Mode occupancy}\label{app:occupancy}
    Table~\ref{tab:occupancy} reports the terminal mode occupancies
    $\hat\pi_k=\frac1N\sum_{i=1}^N\mathbf 1\{\text{sample }i\text{ assigned
    to mode }k\}$ (assignment by the true-mixture posterior, boost scenario,
    mean $\pm$ standard deviation over the three solver seeds). Both
    samplers reproduce the weights up to small boundary effects: the rare
    mode reads $\approx0.026$ against the true $0.030$ under \emph{both}
    samplers (points near the Voronoi boundary of a small basin are
    reassigned to its neighbors), and, at the reported precision, the controlled
    sampler changes no occupancy by more than one unit in the last
    reported digit ($\le 10^{-3}$); in
    particular the rare mode of mass $0.03$ retains occupancy
    $0.0263\pm0.0005$ under $\nu^*$ versus $0.0261\pm0.0004$ uncontrolled.
    The entropy gain of the boost scenario therefore shows no detectable
    reallocation of mass across modes at the reported precision and is
    consistent primarily with a within-mode dispersion correction.

    \begin{table}[h]
        \centering
        \scriptsize
        \caption{Terminal mode occupancies on the $K=8$ testbed ($d=128$,
        boost scenario, $\delta=-0.1$, $\lambda=3.2$): true weights versus
        the uncontrolled and controlled terminal clouds (mean $\pm$
        standard deviation over three solver seeds, $N=2\times10^4$
        samples each, assignment by the true-mixture posterior).}
        \label{tab:occupancy}
        \begin{tabular}{@{}cccc@{}}
            \toprule
            Mode $k$ & true $\pi_k$ & uncontrolled $\hat\pi_k$ & controlled $\hat\pi_k$ \\
            \midrule
            1 & 0.20 & 0.205 $\pm$ 0.001 & 0.205 $\pm$ 0.002 \\
            2 & 0.20 & 0.204 $\pm$ 0.003 & 0.204 $\pm$ 0.003 \\
            3 & 0.15 & 0.151 $\pm$ 0.003 & 0.151 $\pm$ 0.003 \\
            4 & 0.15 & 0.150 $\pm$ 0.003 & 0.150 $\pm$ 0.003 \\
            5 & 0.10 & 0.099 $\pm$ 0.002 & 0.100 $\pm$ 0.002 \\
            6 & 0.10 & 0.098 $\pm$ 0.004 & 0.098 $\pm$ 0.004 \\
            7 & 0.07 & 0.067 $\pm$ 0.001 & 0.066 $\pm$ 0.001 \\
            8 & 0.03 & 0.0261 $\pm$ 0.0004 & 0.0263 $\pm$ 0.0005 \\
            \bottomrule
        \end{tabular}
    \end{table}

    \subsection{Dimension scaling: $d=32$ and $d=64$}\label{app:dimensions}
\begin{figure}[h]
        \centering
        \includegraphics[width=\textwidth]{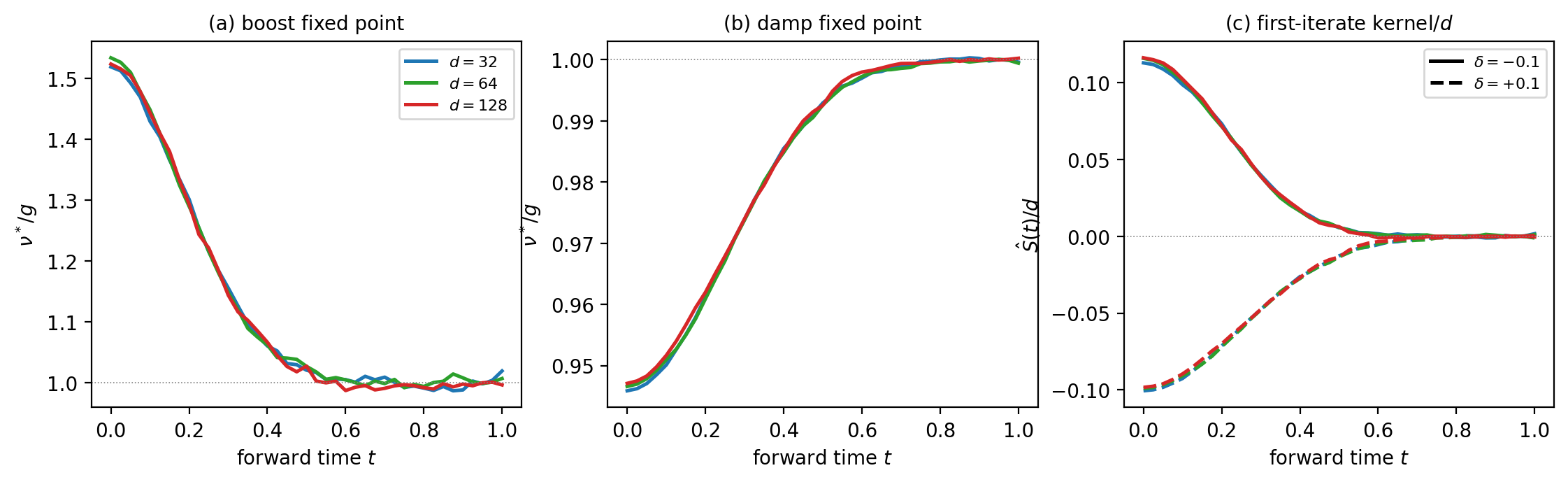}
        \caption{Dimension scaling of the $K=8$ testbed at $d=32/64/128$
        (dimension-scaled penalties, CRN seed $0$). (a)~Boost fixed point
        $\nu^*/g$: the three curves coincide to within $1\%$ at every time.
        (b)~Damp fixed point: the mirror-image profile, likewise
        dimension-free. (c)~First-iterate kernel rescaled by $d$ at
        $\nu=g$ (solid: $\delta=-0.1$; dashed: $\delta=+0.1$): collapse
        within $1.9\%$ in $L^2$, consistent with the linear-in-$d$ kernel
        scaling of Section~\ref{sec:results}\ref{sec:structural}. The Picard contraction
        rate $\hat\kappa\approx0.68$ (boost) is likewise independent of
        $d$ (Table~\ref{tab:dimension}).}
        \label{fig:dimension}
    \end{figure}

    The full testbed protocol of Section~\ref{sec:results}\ref{sec:synthetic} of the main
    text was repeated at $d=32$ and $d=64$ (centers redrawn uniformly in
    $[-4,4]^d$ with seed $0$; the support radius grows as
    $R_0\propto\sqrt d$) with the dimension-scaled penalties
    $\lambda=3.2\,(d/128)$ (boost) and $\lambda=64\,(d/128)$ (damp), which
    make the update $g^2\hat S/(2\lambda)$ dimension-independent. For every
    measured quantity---fixed-point profile, contraction rate, fractional
    fidelity gains, extensive objective gain, and the rescaled kernel
    $S/d$---the point estimates are consistent across dimensions
    (Table~\ref{tab:dimension} and Figure~\ref{fig:dimension}); sampling
    variability is estimated only where multiple seeds are deposited, so
    Monte Carlo error agreement is not asserted at every dimension. The $K=1$
    checks of Table~\ref{tab:k1sign} persist with unchanged systematics at
    $d=64$ and $d=128$; for the deposited three-seed $d=128$ record, the
    $\delta=0$ residual is $1.9\%$ of the boost signal in pooled $L^2$, as
    reported above. The rare-mode occupancy is preserved at every $d$
    ($0.026$--$0.029$, uncontrolled and controlled alike), and the solver's
    cost grows linearly with $d$ with no numerical instability up to
    $d=128$ (the per-mode quadratic costate regression, $1+2d=257$
    features at $d=128$, remains well conditioned under the responsibility
    weighting).

    \begin{table}[h]
        \centering
        \scriptsize
        \caption{Dimension scaling of the $K=8$ testbed at the
        dimension-scaled penalties $\lambda=3.2\,(d/128)$ (boost) and
        $64\,(d/128)$ (damp), CRN seed $0$ ($d=32$: mean over three seeds).
        The main-text table (Table~\ref{tab:highd}) reports the $d=128$ mean over the
        three solver seeds. $\nu^*/g$ at $t=0$; empirical contraction rate $\hat\kappa$;
        entropy-gap change relative to the uncontrolled sampler; sliced-$W_2$
        change; objective gain per dimension $\Delta J/d$. Point estimates
        are consistent across dimensions; sampling variability is not
        estimated at every dimension.}
        \label{tab:dimension}
        \begin{tabular}{@{}lccccccc@{}}
            \toprule
            Scenario & $d$ & $\lambda$ & $\nu^*/g$ ($t=0$) & $\hat\kappa$ & entropy gap & sliced $W_2$ & $\Delta J/d$ \\
            \midrule
            Boost & 32 & 0.8 & 1.518 & 0.68 & $-19.9\%$ & $-12.4\%$ & 0.0135 \\
            Boost & 64 & 1.6 & 1.533 & 0.68 & $-19.6\%$ & $-11.7\%$ & 0.0133 \\
            Boost & 128 & 3.2 & 1.523 & 0.69 & $-20.4\%$ & $-12.4\%$ & 0.0140 \\
            \midrule
            Damp & 32 & 16 & 0.946 & 0.07 & $+2.7\%$ & $+2.1\%$ & 0.00116 \\
            Damp & 64 & 32 & 0.947 & 0.07 & $+2.9\%$ & $+2.0\%$ & 0.00122 \\
            Damp & 128 & 64 & 0.947 & 0.07 & $+2.7\%$ & $+1.9\%$ & 0.00117 \\
            \bottomrule
        \end{tabular}
    \end{table}

    \subsection{Penalty sensitivity}\label{app:lamsens}
    Table~\ref{tab:lamsens} reports the converged fixed point as a function
    of the penalty $\lambda$ in both scenarios (seed $0$; metrics as in
    Table~\ref{tab:highd} of the main text). In the boost scenario the fixed
    point is interior at every reported penalty, with the fidelity gain
    decreasing as $\lambda$ grows. In the damping scenario it is pinned to
    the lower boundary at $\lambda=3.2\,(d/128)$ ($\nu_{\min}$ on $93\%$ of
    the grid)
    and becomes interior only at $\lambda=64\,(d/128)$, where it mirrors the boost
    profile with the opposite sign and improves the objective (paired
    $t=64.8$) at the expense of fidelity to $p_0$. The asymmetry is
    structural: the entropy reward grows linearly in $d$ while the quadratic
    penalty does not, so for an over-diffuse ensemble the entropy gain from
    further widening exceeds the penalty at boost-scale $\lambda$, and only
    the projection stops the runaway.

    \begin{table}[h]
        \centering
        \scriptsize
        \caption{Penalty sensitivity of the converged fixed point on the
        $K=8$ testbed ($d=32$, seed $0$; penalties quoted at the $d=128$
        scale, $\lambda=c\,(d/128)$). Entropy deviation is the signed
        gap $H(p_0)-H(\rho_0^{\nu^*})$; ``boundary active'' records whether
        the projection onto $[\nu_{\min},\nu_{\max}]$ engages at the fixed
        point (fraction of grid points at the boundary).}
        \label{tab:lamsens}
        \begin{tabular}{@{}lccccc@{}}
            \toprule
            Scenario & $\lambda$ & Entropy deviation & Sliced $W_2$ & Objective $J$ & Boundary active? \\
            \midrule
            Boost & 1.6 & +2.614 & 0.0735 & 44.649 & no \\
            Boost & 3.2 & +2.611 & 0.0731 & 44.553 & no \\
            Boost & 6.4 & +2.795 & 0.0759 & 44.403 & no \\
            Damp & 3.2 & -14.862 & 0.4613 & 58.600 & yes (93\% of grid) \\
            Damp & 64 & -3.503 & 0.1001 & 50.826 & no \\
            \bottomrule
        \end{tabular}
    \end{table}

    \section{STARLING anchored-control responses, seed-noise band, and Rg-matched size control}\label{app:starling-signlaw}

    \subsection{Stock-sampler replication of the published validation}
    The replication figures quoted in the main text are produced by running on unmodified STARLING
    v2.0.0  against the
    pinned benchmark-data release \cite{holehouse2026starlingdataSI}. Ensemble SAXS curves
    are back-calculated from the generated distance maps by the vacuum Debye
    forward model, and the reference
    reduced-$\chi^2$ values are the STARLING authors' FoXS analysis
    distributed with the same data release. The 133-protein
    radius-of-gyration cohort (sequences $\leq384$ amino acids, 600 stock
    conformers per protein) is stock-only: its per-protein mean Rg values
    agree with experiment at RMSE $=4.64$~\AA\ and squared Pearson
    $R^2=0.903$ (published: $4.53$~\AA, $R^2=0.90$). The 53-protein curve
    cohort (400 stock conformers per protein) gives $R^2=0.952$,
    RMSE $=2.77$~\AA, and mean signed Rg bias $+0.40$~\AA\ (published
    $R^2=0.95$ on the same sequences); over the 48 proteins with experimental
    error bars, the median stock reduced $\chi^2$ is $3.94$ versus $4.47$ for
    the reference FoXS analysis, the per-protein values correlate at Pearson
    $r=0.977$, and the stock-versus-reference curve RMSD is $0.0523$ in
    $\log_{10} I$ over all 53 curves. The 53-protein per-protein record is the
    stock column of the same deposited per-protein table that underlies
    Tables~\ref{tab:starling-rg}--\ref{tab:starling-paired}; the 133-protein
    per-protein record and the reference-FoXS table belong to the deposited
    stage-1 stock run record, whose stock ensembles the
    controlled-arm comparisons of this section reuse unchanged.

    \subsection{Setup and statistical unit}
    For each of the 48 benchmark proteins with experimental error bars (the five proteins without reported uncertainties---\texttt{a1\_lcd\_wt\_martin\_2020} (wild-type A1-LCD), \texttt{a1\_lcd\_aro\_minus\_martin\_2020} (Aro$-$), \texttt{a1\_lcd\_aro\_minus\_minus\_martin\_2020} (Aro$--$), FhuA, and RNase A---are excluded, since $\chi^2$ is undefined for them; four further A1-LCD constructs, \texttt{a1\_lcd} (an independent wild-type measurement), \texttt{a1\_lcd\_aro\_plus\_martin\_2020} (Aro$+$), and the charge-blocky variants \texttt{a1\_lcd\_plus7k\_plus12d\_blocky} and \texttt{a1\_lcd\_plus7r\_plus12d\_minus10f}, carry reported uncertainties and are retained in the 48), we compute the stock radius-of-gyration bias $\Delta R_g^{\rm stock}=R_g^{\rm stock}-R_g^{\rm exp}$, where $R_g^{\rm exp}$ is the experimental estimate of Riback \emph{et al.}\ distributed with the STARLING benchmark \cite{riback2017mffSI,holehouse2026starlingdataSI}, and the log response $\Delta\log\chi^2_r=\log\bigl(\chi^2_{r,\rm ctrl}/\chi^2_{r,\rm stock}\bigr)$ under each controller gain $\alpha\in\{0.5,1.0,2.5,4.0\}$ on the window $[0,0.2]$. Negative log response denotes improved SAXS agreement. Inside the window the controlled update uses noise $\nu_t=\alpha\sqrt{\tilde\beta_t}$ and score coefficient $\beta_t+(\alpha^2-1)\tilde\beta_t/2$, i.e.\ the general two-line form $\beta_t+(\nu_t^2-g_t^2)/2$ with stock injected variance $g_t^2=\tilde\beta_t$ (Section~\ref{app:ddpm}); outside the window it is the stock update. At $\alpha=1$ the controlled update coincides with the stock sampler bit-for-bit, verified by two pre-registered gates: an in-job comparison on two proteins and a cross-run comparison on all 53 proteins against the pinned stock ensemble, both returning zero deviation. Stock and controlled ensembles are generated with common random numbers, so all comparisons are exactly paired. A second stock ensemble at base seed 1 (same 53 proteins, 400 conformers) provides an independent-seed Monte Carlo band. Proteins are the statistical units; the four gains are repeated measurements, not independent replications. Cross-arm and stock-bias analyses use Spearman association of log responses as primary, with nominal two-sided $p$-values and no post-hoc multiplicity procedure; median log responses carry BCa 95\% confidence intervals ($10{,}000$ replicates, seed 20261117). Raw Pearson cross-arm correlations are retained only as diagnostics. 

    \subsection{Ensemble-size response over all 53 SAXS proteins}
    Table~\ref{tab:starling-rg} reports the change in each protein's mean Rg and Rg spread. The two strong gains produce median compaction, detected at $p=2.03\times10^{-3}$ and $3.76\times10^{-8}$, and a modest spread widening is detected only at $\alpha=2.5$. The low gain has essentially zero median mean-Rg drift, and the $\alpha=1$ response is exactly zero on every protein because the anchored controller at unit gain is the stock sampler bit-for-bit.

    \begin{table}[h]
        \centering
        \scriptsize
        \caption{\textbf{Paired Rg response over the 53 SAXS proteins.} Entries are control minus stock. Spread is the within-ensemble Rg standard deviation. The IQR is over proteins; $p$-values are two-sided Wilcoxon signed-rank tests over paired per-protein changes. At $\alpha=1$ every per-protein change is exactly zero (exact stock null), so the tests are degenerate.}
        \label{tab:starling-rg}
        \begin{tabular}{@{}cccccc@{}}
            \toprule
            $\alpha$ & median $\Delta$mean Rg (\AA) & IQR (\AA) & $p$(mean Rg) & median $\Delta$spread (\AA) & $p$(spread) \\
            \midrule
            0.5 & $+0.0075$ & $[-0.0430,+0.0560]$ & $0.3108$ & $-0.0053$ & $0.2553$ \\
            1.0 & $0$ (exact) & $[0,0]$ & --- & $0$ (exact) & --- \\
            2.5 & $-0.0856$ & $[-0.2154,+0.0675]$ & $2.034\times10^{-3}$ & $+0.0553$ & $0.02426$ \\
            4.0 & $-0.2857$ & $[-0.5020,-0.1344]$ & $3.755\times10^{-8}$ & $-0.0067$ & $0.8839$ \\
            \bottomrule
        \end{tabular}
    \end{table}

    \subsection{Paired SAXS response, seed-noise band, and dose response}
    Table~\ref{tab:starling-paired} shows that no arm produces a detectable median change in SAXS agreement: every BCa 95\% interval covers zero, and no sign or Wilcoxon test approaches $0.05$. The independent-seed stock panel quantifies pure Monte Carlo variability: its 48 per-protein log responses have standard deviation $\sigma=0.2497$ (median $-0.029$), and we use the symmetric $\pm\sigma$ band $[-0.250,+0.250]$ in log response as the seed-noise reference. Because all controlled-arm responses are paired to stock under common random numbers, the paired noise floor is tighter than this unpaired band; the band is a conservative reference, not the null distribution of the paired responses. Counts outside the band are $0/48$, $0/48$, $4/48$, and $13/48$ at $\alpha=0.5,1,2.5,4$, against $11/48$ for the seed panel itself; the strong-gain count does not exceed this seed-noise outside rate (one-sided binomial $p=0.30$), so we claim no population-level excess of beyond-noise responders, and the band serves to certify individual beyond-noise responses rather than to detect an excess. All 13 beyond-band proteins at $\alpha=4$ follow the stock-bias sign law of Table~\ref{tab:starling-bias}: all eight oversized members improve and all five undersized members degrade. A per-protein Spearman dose response across the four ordered gains is not detected (median $\rho=-0.3$, IQR $[-1,+1]$; 22 positive, 25 negative, 1 tie; exact sign $p=0.771$; Wilcoxon $p=0.589$). With four ordered gains this per-protein statistic is coarse, and we use it only as a check against monotone trends, not as evidence of structure.

    \begin{table}[h]
        \centering
        \scriptsize
        \setlength{\tabcolsep}{3pt}
        \caption{\textbf{Exact paired SAXS-agreement tests over 48 proteins, with the independent-seed Monte Carlo band.} Improved/degraded counts exclude ties; at $\alpha=1$ all 48 proteins are exact ties (bit-exact stock null). Negative $\Delta\chi^2_r$ or log response denotes improvement. Sign tests are exact two-sided binomial tests; Wilcoxon tests are two-sided and paired by protein. BCa intervals use $10{,}000$ replicates (seed 20261117). The final column gives the fraction of per-protein log responses inside the seed panel's $\pm\sigma$ band $[-0.250,+0.250]$, where $\sigma=0.2497$ is the standard deviation of the 48 seed-panel log responses ($37$ of $48$ seed responses lie inside the band).}
        \label{tab:starling-paired}
        \begin{tabular}{@{}cccccccc@{}}
            \toprule
            arm & improved/degraded & exact sign $p$ & Wilcoxon $p$ & median $\Delta\chi^2_r$ & median log resp.\ & BCa 95\% CI & inside band \\
            \midrule
            stock (seed 1) & 29/19 & $0.1934$ & $0.1757$ & $-0.0479$ & $-0.0292$ & $[-0.0742,+0.0380]$ & $0.771$ (defines band) \\
            $\alpha=0.5$ & 23/25 & $0.8854$ & $0.1421$ & $+0.0060$ & $+0.0042$ & $[-0.0051,+0.0188]$ & $1.000$ \\
            $\alpha=1.0$ & 0/0 & --- & --- & $0$ & $0$ & $[0,0]$ & $1.000$ \\
            $\alpha=2.5$ & 24/24 & $1.0000$ & $0.3839$ & $+0.0015$ & $-0.0017$ & $[-0.0469,+0.0285]$ & $0.917$ \\
            $\alpha=4.0$ & 26/22 & $0.6655$ & $0.3304$ & $-0.0140$ & $-0.0079$ & $[-0.1093,+0.0323]$ & $0.729$ \\
            \bottomrule
        \end{tabular}
    \end{table}

    \begin{figure}[h]
        \centering
        \includegraphics[width=0.70\linewidth]{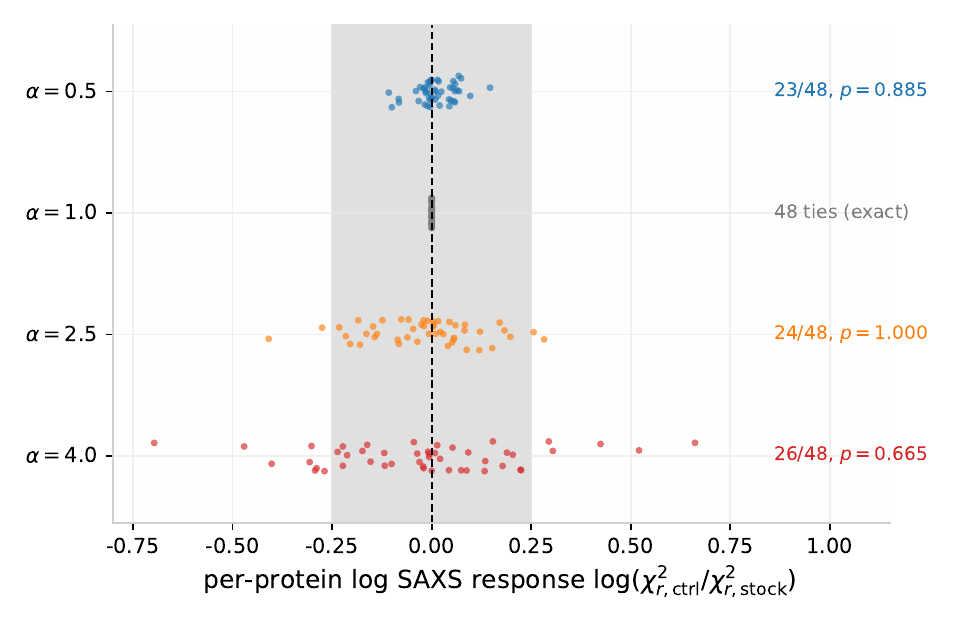}
        \caption{\textbf{Per-gain distributions of the paired SAXS log response.} Per-protein log responses $\log(\chi^2_{r,\rm ctrl}/\chi^2_{r,\rm stock})$ for the four gains ($n=48$); heavy ticks mark medians, and annotations give the improved count/$n$ and the exact two-sided sign-test $p$. Shading marks the $\pm\sigma$ independent-seed stock band ($\sigma=0.2497$). At $\alpha=1$ all 48 responses are exactly zero (bit-exact stock null). No arm's median differs detectably from zero (Table~\ref{tab:starling-paired}).}
        \label{fig:starling-strip}
    \end{figure}

    \subsection{Representative per-protein examples}\label{app:starling-examples}
    Four proteins from the 48-protein curve cohort make the mixed-sign,
    protein-specific response concrete (Table~\ref{tab:starling-examples};
    deposited per-protein records of the pinned stage-2 run). MBP and
    ANAC046, whose stock ensembles are oversized relative to experiment
    (mean $R_g$ $38.9$ versus $35.5$~\AA\ and $39.7$ versus $37.7$~\AA),
    improve under strong-gain compaction: $\chi^2_r$ $89.4\to72.1\to59.8$
    for MBP and $16.6\to14.3\to12.2$ for ANAC046 at $\alpha=2.5$ and $4$.
    HEV PNT3, whose stock ensemble is undersized ($24.5$ versus
    $27.3$~\AA), moves the opposite way: $27.7\to36.7\to42.3$. The
    oversized protein \texttt{gon7} (stock $R_g$ bias $+1.3$~\AA) gives
    the largest-magnitude response in the cohort: $\chi^2_r$
    $5.5\to3.6\to2.7$. These signs are the stock-bias association of
    Table~\ref{tab:starling-bias} in miniature. All four named responses
    are individually beyond seed noise under the $\pm\sigma$
    independent-seed band $[-0.250,+0.250]$: the $\alpha=4$ log responses
    are $-0.402$ (MBP), $-0.306$ (ANAC046), $+0.424$ (HEV PNT3), and
    $-0.697$ (\texttt{gon7}, about $2.8\sigma$). The 13 beyond-band
    proteins at $\alpha=4$ are ringed in Fig.~\ref{fig:starling}C of the
    main text; all eight oversized members improve and all five
    undersized members degrade. Controlled arms use one solver seed
    per protein, so all values in this subsection are illustrative
    single-seed records, not independent confirmations.

    \begin{table}[h]
        \centering
        \scriptsize
        \caption{\textbf{Representative per-protein SAXS responses.}
        Reduced $\chi^2$ against experiment for four proteins of the
        48-protein curve cohort (pinned stage-2 per-protein records, single
        controlled seed). Selection: MBP, ANAC046, and HEV PNT3 are the
        main-text examples; \texttt{gon7} is the largest-magnitude
        beyond-band response at $\alpha=4$. The $\alpha=1$ arm reproduces
        the stock values bit-for-bit and is omitted. Log response is
        $\log(\chi^2_{r,\mathrm{ctrl}}/\chi^2_{r,\mathrm{stock}})$ at
        $\alpha=4$; the last column marks membership in the 13-protein
        beyond-band set at $\alpha=4$ ($\pm\sigma$ seed-noise band,
        $\sigma=0.2497$).}
        \label{tab:starling-examples}
        \begin{tabular}{@{}lccccccl@{}}
            \toprule
            Protein & $L$ & stock & $\alpha=0.5$ & $\alpha=2.5$ & $\alpha=4$ & log resp.\ & outside band \\
            \midrule
            MBP & 169 & $89.4$ & $94.8$ & $72.1$ & $59.8$ & $-0.402$ & yes \\
            ANAC046 & 167 & $16.6$ & $16.5$ & $14.3$ & $12.2$ & $-0.306$ & yes \\
            HEV PNT3 & 77 & $27.7$ & $27.4$ & $36.7$ & $42.3$ & $+0.424$ & yes \\
            \texttt{gon7} & 114 & $5.5$ & $5.8$ & $3.6$ & $2.7$ & $-0.697$ & yes \\
            \bottomrule
        \end{tabular}
    \end{table}

    \subsection{Cross-arm association}
    The two strong-gain responses are strongly positively associated, while the low-gain response anti-correlates with both (Table~\ref{tab:starling-cross-arm}); associations involving $\alpha=1$ are undefined because that response is identically zero. Both signs of this pattern match the mechanical expectation under the design: every response shares the same stock denominator and, inside the window, the same Gaussian draws, which inflates concordance between the two boosted arms; and the excess-noise factor $(\alpha^2-1)$ multiplying those shared window draws changes sign across $\alpha=1$, so damped-arm and boosted-arm deviations from stock are mechanically anti-correlated. The cross-arm associations are therefore consistent with the common-random-numbers null and are retained as a design diagnostic, not as evidence of gain-dependent, protein-specific response structure. These are associations among repeated within-protein deviations, not independent replications, and they do not identify a protein-specific crossover gain. All controlled arms share base seed 0 in this experiment. 

    \begin{table}[h]
        \centering
        \scriptsize
        \caption{\textbf{Cross-arm Spearman associations of per-protein log SAXS responses.} All rows use $n=48$ proteins; $p$-values are nominal. Pairs involving $\alpha=1$ are undefined (identically zero response).}
        \label{tab:starling-cross-arm}
        \begin{tabular}{@{}ccc@{}}
            \toprule
            Gain pair & Spearman $\rho$ & nominal $p$ \\
            \midrule
            0.5--2.5 & $-0.6248$ & $2.065\times10^{-6}$ \\
            0.5--4.0 & $-0.4527$ & $1.236\times10^{-3}$ \\
            2.5--4.0 & $+0.8981$ & $5.071\times10^{-18}$ \\
            \bottomrule
        \end{tabular}
    \end{table}

    \subsection{Stock-bias association}
\begin{figure}[h]
        \centering
        \includegraphics[width=0.75\linewidth]{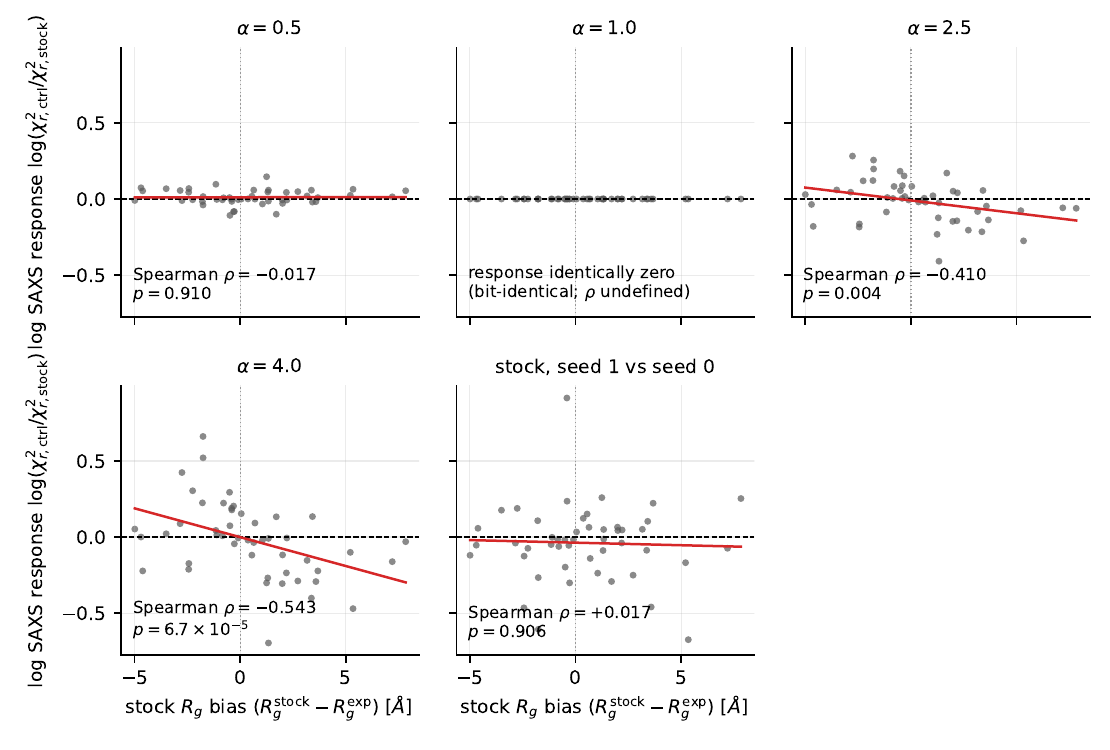}
        \caption{\textbf{Gain-emergent association between stock size bias and STARLING response.} Per-protein log SAXS response versus stock Rg bias for the four gains and the independent-seed stock panel ($n=48$). Negative response denotes improvement. Annotations report Spearman $\rho$ and nominal two-sided $p$. The association is undetected at low gain and in the seed panel, and negative at the two strong boosts; the $\alpha=1$ response is identically zero. No held-out predictive accuracy is assessed.}
        \label{fig:starling-signlaw}
    \end{figure}

    The stock-Rg-bias association emerges with gain (Table~\ref{tab:starling-bias} and Fig.~\ref{fig:starling-signlaw}): not detected at $\alpha=0.5$, degenerate at $\alpha=1$ where the response is identically zero, and negative at $\alpha=2.5$ and $4$. The independent-seed stock panel shows no such orientation, so the strong-gain association reflects structure beyond seed-level variability even where median responses do not. The negative sign is compatible with compaction benefiting over-expanded stock ensembles and degrading already compact ones. No stock-$\chi^2_r$ association is detected at $0.05$ in any arm. This association is observational, based on stock-ensemble summaries and an external size reference; it is not held-out prediction, and it is not an identification of the theoretical mismatch $\delta(t)$ in the neural score.

    \begin{table}[h]
        \centering
        \scriptsize
        \caption{\textbf{Association of log SAXS response with precomputed stock diagnostics.} Entries are Spearman $\rho$ with nominal two-sided $p$ in parentheses; $n=48$ for every row. The $\alpha=1$ row is degenerate (identically zero response). The identical stock-$\chi^2_r$ entries in the stock (seed 1) and $\alpha=2.5$ rows are a verified rank coincidence, not a copying error: with no ties in $n=48$, the Spearman numerator is an integer centered-rank dot product, and the two distinct response orderings share the value $-2008$ (denominator $9212$), hence the same $\rho=-0.2180$ and $p=0.1367$; both rows were recomputed from the deposited per-protein records.}
        \label{tab:starling-bias}
        \begin{tabular}{@{}ccc@{}}
            \toprule
            arm & stock Rg bias & stock $\chi^2_r$ \\
            \midrule
            stock (seed 1) & $+0.0175$ ($0.9061$) & $-0.2180$ ($0.1367$) \\
            $\alpha=0.5$ & $-0.0168$ ($0.9096$) & $+0.1494$ ($0.3109$) \\
            $\alpha=1.0$ & --- & --- \\
            $\alpha=2.5$ & $-0.4104$ ($3.761\times10^{-3}$) & $-0.2180$ ($0.1367$) \\
            $\alpha=4.0$ & $-0.5430$ ($6.677\times10^{-5}$) & $-0.2674$ ($0.06619$) \\
            \bottomrule
        \end{tabular}
    \end{table}

    \begin{figure}[h]
        \centering
        \includegraphics[width=0.40\linewidth]{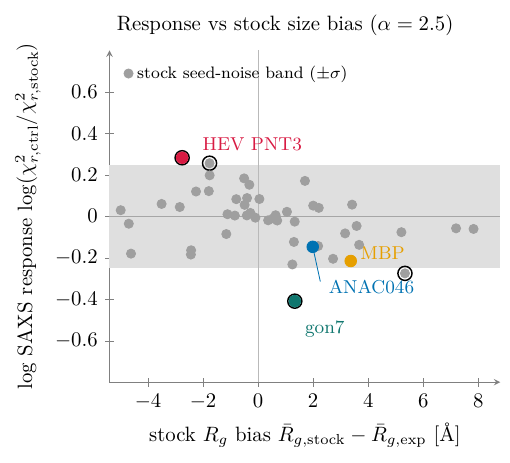}
        \caption{\textbf{SAXS response versus stock size bias at $\alpha=2.5$ ($n=48$).} Companion to main-text Fig.~\ref{fig:starling}C, which shows $\alpha=4$. Shading marks the $\pm\sigma$ independent-seed stock band ($\sigma=0.2497$); ringed markers lie outside the band, and the four colored proteins are the examples named in the main text. Spearman $\rho=-0.410$, nominal $p=3.8\times10^{-3}$.}
        \label{fig:starling-scatter25}
    \end{figure}

    \subsection{Robustness of the stock-bias association}
    Table~\ref{tab:starling-robustness} collects post-hoc robustness checks on the stock-bias association of Table~\ref{tab:starling-bias}. The negative association persists across leave-one-out removal, bootstrap resampling, and collapse of variant constructs to sequence families, and at $\alpha=4$ across every bias cutoff in $[1,5]$~\AA; at $\alpha=2.5$ it is cutoff-sensitive ($p=0.11$ at $c=2.5$~\AA). Removing the 13 beyond-band responders at $\alpha=4$ attenuates the association below detection, as expected for a rank association whose largest responses carry the tails; this subset is therefore reported rather than excluded. The independent-seed stock panel shows no association, so the signal is specific to the controlled arms and is not a seed-noise artifact. The sign-count thresholds ($\pm1$~\AA) are post hoc and are reported descriptively.

    \begin{table}[h]
        \centering
        \scriptsize
        \caption{\textbf{Robustness panel for the stock-$R_g$-bias association (Spearman $\rho$ with nominal two-sided $p$).} The full-cohort row reproduces Table~\ref{tab:starling-bias}. Leave-one-out gives the range over the 48 single-protein deletions. Bootstrap is the percentile 95\% interval over $2\times10^{4}$ resamples. Families collapse variant constructs to 40 sequence families (within-family mean; A1-LCD $\times4$, HEV PNT3 $\times3$, syndecan-3/4, FATZ1 $\times2$, ANAC013/046). The beyond-band row removes the 13 proteins outside the $\pm\sigma$ seed-noise band at $\alpha=4$. The cutoff sweep restricts to $|\mathrm{bias}|\le c$ for $c\in\{1,1.5,2,2.5,3,4,5\}$~\AA\ and reports the range. Sign counts at $|\mathrm{bias}|>1$~\AA\ (post hoc threshold, descriptive): at $\alpha=4$, $18/20$ oversized ensembles improve and $11/14$ undersized ensembles degrade (Fisher exact $p=7.7\times10^{-5}$).}
        \label{tab:starling-robustness}
        \begin{tabular}{@{}lcc@{}}
            \toprule
            check & $\alpha=2.5$ & $\alpha=4$ \\
            \midrule
            full cohort ($n=48$) & $-0.410$ ($0.0038$) & $-0.543$ ($6.7\times10^{-5}$) \\
            leave-one-out range & $[-0.476,-0.377]$ & $[-0.597,-0.519]$ \\
            bootstrap 95\% CI & $[-0.65,-0.13]$ & $[-0.73,-0.30]$ \\
            family-collapsed ($n=40$) & $-0.379$ ($0.016$) & $-0.506$ ($8.6\times10^{-4}$) \\
            beyond-band removed ($n=35$) & $-0.106$ ($0.545$) & $-0.299$ ($0.081$) \\
            Theil--Sen slope [95\% CI] & $-0.019$ [$-0.037,-0.008$] & $-0.046$ [$-0.078,-0.021$] \\
            cutoff sweep range & $-0.57$..$-0.29$ & $-0.72$..$-0.52$ \\
            \midrule
            independent-seed stock panel & \multicolumn{2}{c}{$+0.017$ ($0.906$)} \\
            \bottomrule
        \end{tabular}
    \end{table}

    \subsection{Schedule-level noise accounting}
    Table~\ref{tab:starling-noise} independently reconstructs the injected noise variance from the pinned cosine schedule. Timestamp zero consumes no injected noise. Controlled windows use $\alpha^2\tilde\beta_t$; at $\alpha=1$ the window is exactly the stock posterior variance and the net change is exactly zero, consistent with the bit-exact null gates.

    \begin{table}[h]
        \centering
        \scriptsize
        \caption{\textbf{Schedule-level injected-noise accounting.} The stock window uses posterior variance; controlled windows use $\alpha^2\tilde\beta_t$. Percentages are percentages, not fractions.}
        \label{tab:starling-noise}
        \begin{tabular}{@{}ccccc@{}}
            \toprule
            Arm & window variance & total variance & window \% of own total & net change vs stock \\
            \midrule
            stock & $0.106109$ & $12.433009$ & $0.8534\%$ & $0$ \\
            $\alpha=0.5$ & $0.026527$ & $12.353427$ & $0.2147\%$ & $-0.6401\%$ \\
            $\alpha=1.0$ & $0.106109$ & $12.433009$ & $0.8534\%$ & $0.0000\%$ \\
            $\alpha=2.5$ & $0.663182$ & $12.990082$ & $5.1053\%$ & $+4.4806\%$ \\
            $\alpha=4.0$ & $1.697745$ & $14.024645$ & $12.1054\%$ & $+12.8017\%$ \\
            \bottomrule
        \end{tabular}
    \end{table}

    \subsection{Rg-matched mechanical size-rescaling control}
    For each protein and gain, define
    \[
        c_{p,\alpha}=\frac{\overline R_{g,p,\alpha}^{\rm ctrl}}{\overline R_{g,p}^{\rm stock}},
    \]
    where the overlines denote ensemble means. Every paired stock distance map is multiplied by $c_{p,\alpha}$ and rescored using the identical experimental data, forward model, alignment, and scoring protocol. This is global size rescaling---compaction when $c<1$ and expansion when $c>1$---with no new sampling. If $y_{\rm actual}$ and $y_{\rm rescaled}$ are the actual and rescaled log responses, the residual is $y_{\rm residual}=y_{\rm actual}-y_{\rm rescaled}$ by construction. Response reproduction and reproduction of the stock-bias association are separate questions.

    \begin{table}[h]
        \centering
        \scriptsize
        \caption{\textbf{Reproduction of the actual SAXS response by Rg-matched stock-map rescaling.} Spearman association is actual versus rescaled response over $n=48$ proteins. RMS values are computed over log responses. Sign concordance is the fraction of proteins with matching response signs. The $\alpha=1$ response is identically zero (exact stock null).}
        \label{tab:starling-rescaling}
        \begin{tabular}{@{}ccccccc@{}}
            \toprule
            $\alpha$ & Spearman & actual RMS & residual RMS & residual/actual & sign concordance & assessment \\
            \midrule
            0.5 & $+0.4120$ & $0.04995$ & $0.04674$ & $0.936$ & $56.2\%$ & small response, weak \\
            1.0 & --- & $0$ & $0$ & --- & $100\%$ & exact null \\
            2.5 & $+0.5471$ & $0.13888$ & $0.10929$ & $0.787$ & $70.8\%$ & partial \\
            4.0 & $+0.7369$ & $0.24929$ & $0.18627$ & $0.747$ & $77.1\%$ & partial \\
            \bottomrule
        \end{tabular}
    \end{table}

    Individual responses are only partially reproduced by global rescaling, with residual RMS between $75\%$ and $94\%$ of actual RMS.

    \begin{table}[h]
        \centering
        \scriptsize
        \caption{\textbf{Reproduction of the stock-bias association by the mechanical null.} Entries are Spearman $\rho$ with nominal $p$ in parentheses. Actual, rescaled, and residual responses are correlated with the same precomputed stock Rg bias ($n=48$). The $\alpha=1$ row is degenerate.}
        \label{tab:starling-rescaling-association}
        \begin{tabular}{@{}cccc@{}}
            \toprule
            $\alpha$ & actual response & Rg-matched rescaled response & residual response \\
            \midrule
            0.5 & $-0.0168$ ($0.9096$) & $-0.1338$ ($0.3644$) & $+0.0582$ ($0.6944$) \\
            1.0 & --- & --- & --- \\
            2.5 & $-0.4104$ ($3.761\times10^{-3}$) & $-0.1352$ ($0.3597$) & $-0.2436$ ($0.09523$) \\
            4.0 & $-0.5430$ ($6.677\times10^{-5}$) & $-0.5470$ ($5.700\times10^{-5}$) & $+0.0366$ ($0.8050$) \\
            \bottomrule
        \end{tabular}
    \end{table}

    At $\alpha=4$, the rescaled and actual stock-bias associations are essentially identical and the residual association is not detected: the strongest-gain association is fully explained by the mechanical size null and is not independent evidence for a nonmechanical mismatch-correction mechanism, even though individual responses are only partially mechanical. At $\alpha=2.5$, neither the rescaled nor the residual association is detected, so no association requires explanation beyond the actual one, which the mechanical null does not reproduce but also does not contradict. At $\alpha=0.5$ no association is present in the actual responses.

    \begin{figure}[!htbp]
        \centering
        \includegraphics[width=0.75\linewidth]{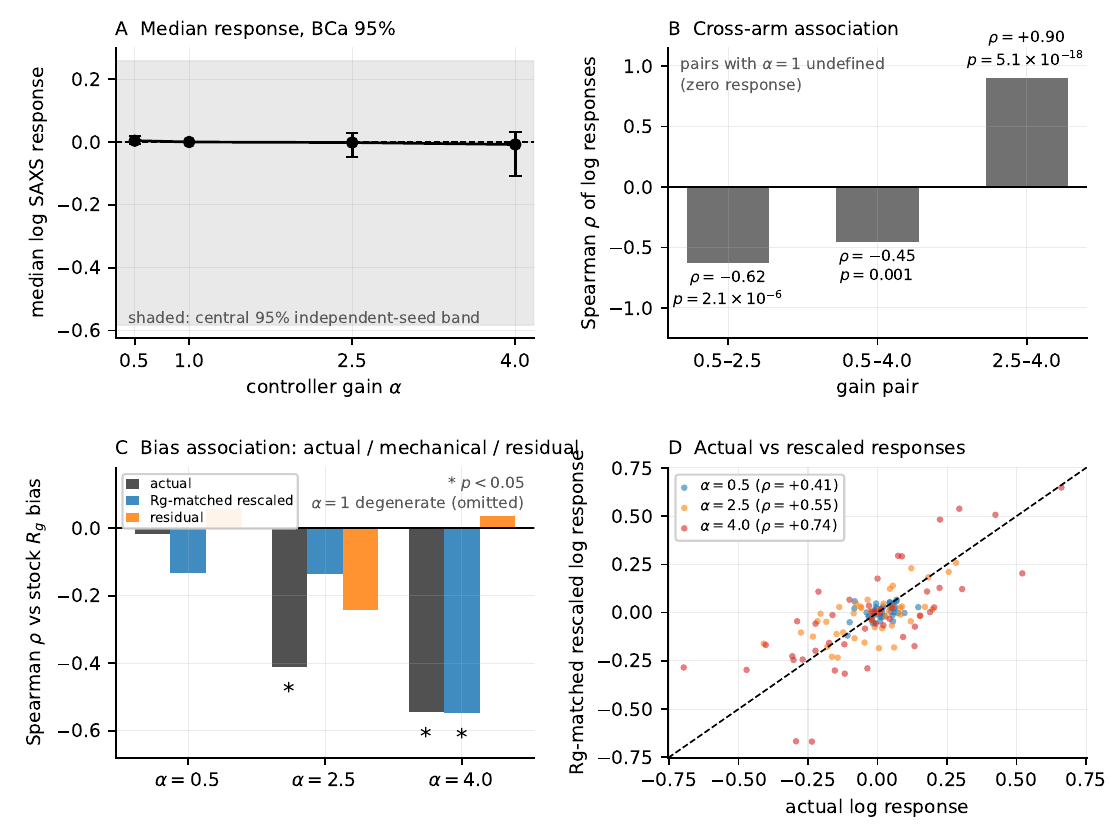}
        \caption{\textbf{Paired responses, cross-arm associations, and the Rg-matched mechanical control.} (\textbf{A}) Median log SAXS response by gain with BCa 95\% intervals; all intervals cover zero, and the independent-seed band is shaded. (\textbf{B}) Pairwise Spearman associations of per-protein log responses; pairs involving $\alpha=1$ are undefined. Both the positive strong-gain association and the negative low-versus-high-gain associations match the common-random-numbers mechanical expectation (shared stock denominator and window draws, with the excess-noise factor $(\alpha^2-1)$ changing sign across $\alpha=1$) and serve as design diagnostics. (\textbf{C}) Stock-Rg-bias association for actual, Rg-matched rescaled, and residual responses. (\textbf{D}) Actual versus rescaled per-protein responses; the dashed diagonal is identity. At $\alpha=4$, panel C shows essentially exact reproduction of the stock-bias association despite incomplete reproduction of individual responses. All panels use $n=48$ proteins.}
        \label{fig:starling-rescaling}
    \end{figure}

    The design uses two base seeds: seed 0 for all paired controlled comparisons and seed 1 for the independent Monte Carlo band. The mechanical control tests global size rescaling only; it does not exhaust all shape-preserving or score-mediated mechanisms.
    \clearpage
    \section{Two-state control: occupancy redistribution and finite-support limitation}\label{app:devrecord}
    This appendix documents the empirical findings presented in the main
    text. First, late-window noise modification can redistribute generated
    particles among conformational basins represented in the stock ensemble.
    Second, closely related steered-kernel development interventions produced
    no substantial or sustained recovery in seven targets whose desired basin
    had $0/300$ stock labels; a separate XCL1 follow-up tests the absent closed
    basin directly under the pure kernel. Section~\ref{app:basinsplit} specifies
    the final sampler, exact step support, branch-specific deposited-label
    readout, five-seed estimators, and fixed sensitivity grids.
    Section~\ref{app:pureevidence} reports every controlled-arm response,
    including weak effects and q9z4n6's unresolved native-basin switching.
    Section~\ref{app:kaibconfirm} documents KaiB's separate seed-disjoint panel
    and per-seed support. Section~\ref{app:devhistory} preserves the development
    evidence underlying the finite-support observation.

    \subsection{Final pure-kernel protocol}\label{app:basinsplit}

    \subsubsection{Which controlled sampler is used? Pure-kernel arms and the noise-only port}\label{app:purekernel}
    Boltz-2 uses an EDM/Karras-style sampler: at each step from noise level
    $\sigma_{j}$ to $\sigma_{j+1}$ it optionally applies churn (add noise and
    re-denoise from the inflated level), then takes a deterministic Euler
    descent to $\sigma_{j+1}$. Our two-parameter controller
    $\nu(t)=\alpha\,g(t)$ on the late window $[0,t_w]$ is ported noise-only:
    on controlled steps the injected standard deviation is
    $\nu=\alpha\,g$---where $g^2$ is the stock churn variance, or the
    variance-exploding increment $\sigma_j^2-\sigma_{j+1}^2$ on the
    deterministic-by-default tail---the denoiser is evaluated at the inflated
    level $\hat\sigma_c=\sqrt{\sigma_j^2+\nu^2}$, and the \emph{unscaled}
    full-gap Euler descent to $\sigma_{j+1}$ is retained. Because the descent
    spans the entire gap regardless of $\nu$, the step endpoint lies exactly
    on the stock noise schedule by construction. Two porting cautions proved
    essential. First, the DDPM drift rescaling $(g^2+\nu^2)/(2g^2)$ must
    \emph{not} be carried into this churn+Euler splitting: the full-gap
    descent already provides the compensating pull, and adding the drift
    factor double-counts it. Second, damping ($\alpha<1$) can only remove
    noise that stock actually injects; deterministic steps are left untouched.

    \paragraph{Exact 200-step noise support.}
    The pinned sampler uses $\rho=7$, $\sigma_{\max}=160$,
    $\sigma_{\min}=4\times10^{-4}$, and, importantly, multiplies the resulting
    schedule by $\sigma_{\rm data}=16$. With zero-based step index $j$,
    \[
        \sigma_j=16\left[160^{1/7}+\frac{j}{199}
        \left((4\times10^{-4})^{1/7}-160^{1/7}\right)\right]^7,
        \qquad j=0,\ldots,199,
    \]
    followed by $\sigma_{200}=0$. The controller's normalized time is
    $t_j=1-j/200$, so $t_w=0.5$ admits updates $j=100,\ldots,198$; the final
    update to $\sigma_{200}=0$ is excluded by the nonzero-destination guard.
    Numerical damping support is determined by the deployed checkpoint's actual
    stock churn variance (\texttt{noise\_var}$>0$), not by a constructor-default
    churn threshold. Preflight reconstruction from that checkpoint gives:
    \begin{itemize}
        \item \textbf{Damp ($\alpha=0.5$):} 54 modified updates, $j=100$--$153$,
        from $t=0.50$ through $0.235$, with incoming $\sigma_j=54.559824$ down
        to $1.745954$~\AA. The last churn update has destination
        $\sigma_{154}=1.604659$~\AA. The next update, $j=154$ at $t=0.23$, has
        destination $\sigma_{155}=1.473280$~\AA\ and zero stock churn.
        \item \textbf{Full-window boost ($\alpha=2.5$):} 99 modified updates,
        $j=100$--$198$, comprising the same 54 churn-active updates plus the
        45 deterministic-tail updates $j=154$--$198$ ($t=0.23$--$0.01$), with
        incoming $\sigma_j$ reaching $0.00769650$~\AA.
        \item \textbf{Churn-support-matched boost ($\alpha=2.5$):} the same 54
        modified updates $j=100$--$153$ as damping; all 45 additional tail
        updates remain exactly stock.
    \end{itemize}
    Reading the constructor defaults instead would reconstruct 59 churn-active and 40 deterministic-tail updates; the deployed-checkpoint counts above are the operative ones.
    Thus the deployed churn-support boundary lies between $t=0.235$ and
    $t=0.23$. Omitting the code's $\sigma_{\rm data}=16$ multiplier would give
    different, inapplicable values. The nominal window is consistent with the
    theory's late-reverse localization in the coarse sense that every modified
    update lies in the last half of generation and damping is confined to its
    churn-active, low-noise portion. It does not identify an optimal window or
    isolate the theoretical leading Gaussian envelope. The full-window boost and
    damp arms do \emph{not} share step support: their contrast mixes gain
    direction with the additional 45-step boost tail. The registered
    churn-support-matched follow-up in Section~\ref{app:supportmatched} separates
    these components without changing the existing arm record.

\begin{figure}[h]
    \centering
    \includegraphics[width=0.75\linewidth]{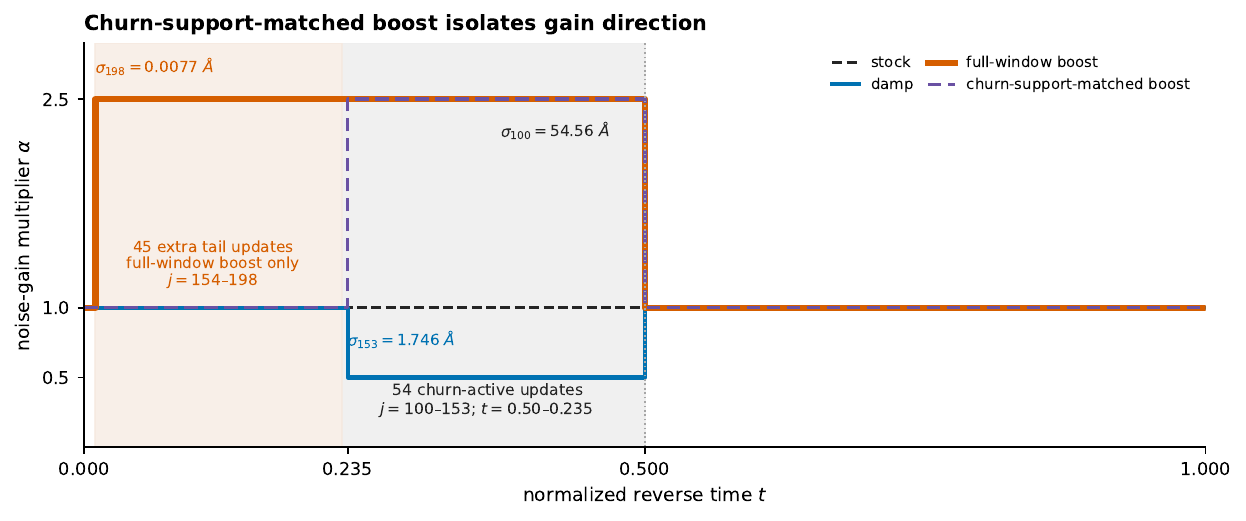}
    \caption{\textbf{Actual controlled-arm support on the pinned 200-step Boltz-2 schedule.} Damping and churn-support-matched boosting modify the same 54 churn-active updates $j=100$--$153$; full-window boosting modifies those updates plus the 45 deterministic-tail updates $j=154$--$198$. Annotations give normalized reverse time and incoming noise levels. The full-window boost--damp contrast therefore mixes gain direction with step support, whereas the churn-support-matched contrast holds step support fixed.}
    \label{fig:twostate-support}
\end{figure}

    \subsubsection{Registered churn-support-matched boost follow-up}\label{app:supportmatched}
    After the complete-arm outcomes were known, we registered and ran a
    support-control follow-up. It added only a churn-support-matched boost arm with
    $\alpha=2.5$, $t_w=0.5$, and numerical modification restricted to the same
    54 stock-churn updates $j=100$--$153$ as damping. The primary damp and
    full-window boost outputs were neither regenerated nor replaced. All runs used the
    final pure kernel with physical-potential steering disabled. Sampler
    preflight reconstructed support from the deployed checkpoint before
    generation, and a runtime guard required equality with that support.

    The follow-up comprised all six targets, the same five seed values as the
    corresponding primary arms, and 100 new trajectories per seed:
    $\{42,1,2,7,13\}$ for the initial cohort and $\{101,\ldots,105\}$ for
    KaiB, for $6\times5\times100=3000$ new trajectories. For class $c$ and
    seed $s$, the primary within-seed estimand was
    \[
        d_s^{\rm matched}(c)=\hat p_{{\rm matched\ boost},s}(c)
        -\hat p_{{\rm damp},s}(c),
    \]
    with closed share primary. At fixed boost gain, the direct additional-tail
    estimand was
    \[
        d_s^{\rm tail}(c)=\hat p_{{\rm full\text{-}window\ boost},s}(c)
        -\hat p_{{\rm matched\ boost},s}(c),
    \]
    which compares arms differing only on the 45 deterministic-tail updates.
    Both estimands use five-seed means and two-sided 95\% CRN $t$-intervals
    with four degrees of freedom. Open and intermediate accounting is reported
    for every target; the three class contrasts sum to zero within each seed.
    These arm--arm intervals use the same five-seed CRN $t$-construction as the matched arm--stock intervals described below; both incorporate
    between-seed variance.

    \begin{table}[h]
        \centering
        \caption{\textbf{Registered churn-support-matched and additional-tail contrasts.} Entries are five-seed means [two-sided 95\% CRN $t$-intervals]. The matched contrast is churn-support-matched boost minus damp on the shared 54 churn-active updates; the tail contrast is full-window boost minus churn-support-matched boost and directly estimates the additional 45 deterministic-tail updates at fixed boost gain. Closed share is the primary endpoint; open and intermediate are mandatory occupancy accounting. KaiB retains its separate seed-disjoint provenance.}
        \label{tab:supportmatched}
        \scriptsize
        \setlength{\tabcolsep}{3.5pt}
        \begin{tabular}{@{}llcc@{}}
            \toprule
            Target & Class & \shortstack{Churn-support-matched boost\\$-$ damp} & \shortstack{Full-window boost $-$\\churn-support-matched boost} \\
            \midrule
            ADK & open & $-0.150$ [$-0.208$, $-0.092$] & $-0.002$ [$-0.008$, $+0.004$] \\
            & closed & $+0.138$ [$+0.062$, $+0.214$] & $+0.004$ [$-0.017$, $+0.025$] \\
            & intermediate & $+0.012$ [$-0.050$, $+0.074$] & $-0.002$ [$-0.026$, $+0.022$] \\
            \addlinespace[2pt]
            p00558 & open & $-0.234$ [$-0.341$, $-0.127$] & $-0.004$ [$-0.011$, $+0.003$] \\
            & closed & $+0.226$ [$+0.152$, $+0.300$] & $+0.000$ [$+0.000$, $+0.000$] \\
            & intermediate & $+0.008$ [$-0.036$, $+0.052$] & $+0.004$ [$-0.003$, $+0.011$] \\
            \addlinespace[2pt]
            p71447 & open & $-0.084$ [$-0.138$, $-0.030$] & $+0.000$ [$+0.000$, $+0.000$] \\
            & closed & $+0.184$ [$+0.097$, $+0.271$] & $-0.002$ [$-0.022$, $+0.018$] \\
            & intermediate & $-0.100$ [$-0.172$, $-0.028$] & $+0.002$ [$-0.018$, $+0.022$] \\
            \addlinespace[2pt]
            q18a65 & open & $-0.048$ [$-0.106$, $+0.010$] & $+0.000$ [$-0.009$, $+0.009$] \\
            & closed & $+0.074$ [$+0.026$, $+0.122$] & $-0.002$ [$-0.008$, $+0.004$] \\
            & intermediate & $-0.026$ [$-0.052$, $-0.0003$] & $+0.002$ [$-0.008$, $+0.012$] \\
            \addlinespace[2pt]
            q9z4n6 & open & $-0.020$ [$-0.067$, $+0.027$] & $-0.006$ [$-0.017$, $+0.005$] \\
            & closed & $+0.032$ [$-0.059$, $+0.123$] & $+0.010$ [$-0.022$, $+0.042$] \\
            & intermediate & $-0.012$ [$-0.058$, $+0.034$] & $-0.004$ [$-0.040$, $+0.032$] \\
            \addlinespace[2pt]
            KaiB & open & $+0.206$ [$+0.137$, $+0.275$] & $+0.000$ [$+0.000$, $+0.000$] \\
            & closed & $-0.210$ [$-0.266$, $-0.154$] & $+0.002$ [$-0.004$, $+0.008$] \\
            & intermediate & $+0.004$ [$-0.015$, $+0.023$] & $-0.002$ [$-0.008$, $+0.004$] \\
            \bottomrule
        \end{tabular}
    \end{table}

    The matched closed-share interval excludes zero for ADK, p00558, p71447,
    q18a65, and KaiB, with KaiB retaining its opposite orientation; q9z4n6
    remains nonresponsive. For the direct tail contrast, closed-share point
    shifts range from $-0.002$ to $+0.010$, and every interval includes zero.
    Thus no closed-share contribution of the additional tail is detected.

    All initial pure-kernel arms---the cohort of Table~\ref{tab:tm-cohort} and
    their stocks---were sampled with Boltz-2 (200 steps) with
    physical-potential steering disabled. Every arm and stock uses 100
    trajectories per seed under common random numbers. The initial-cohort seed
    set is $\{42,1,2,7,13\}$; supplemental controller-off generation on seeds 7
    and 13 added $5\times2\times100=1000$ trajectories, completing five matched
    arm--stock pairs for every initial target without changing any arm. KaiB's
    seed-disjoint confirmation already had five complete pairs on
    $\{101,\ldots,105\}$. All arm--stock and arm--arm headline contrasts use
    five per-seed differences and two-sided 95\% CRN $t$-intervals with four
    degrees of freedom. Table~\ref{tab:seed-accounting} gives the per-target
    accounting. Additional ten-seed stock audits use seeds
    $\{42,1,2,101,\ldots,107\}$; they remain descriptive and do not enter the
    matched contrasts. Development-era arms and stocks of
    Section~\ref{app:development} ran under the steered kernel and used the
    development readout and gain ladder. Development and pure-kernel analyses
    use fixed, distinct kernel/readout combinations, and no numerical contrast
    is pooled across them.

    \subsubsection{Branch-specific reference readout and deposited labels}
    The deposited evaluator
    does not apply one TM rule to every target. For
    ADK, p00558, p71447, q18a65, and q9z4n6, it uses Kabsch-aligned C$_\alpha$
    RMSDs $r_o,r_c$ to the two references and the automatic radius
    \[
        r_0=\min\!\left(3.5\ \text{\AA},\tfrac12\mathrm{RMSD}_{\rm ref1,ref2}\right).
    \]
    A trajectory is open if $r_o\le r_0$ and $r_o<r_c$, closed if $r_c\le r_0$
    and $r_c<r_o$, and intermediate otherwise. Thus the final RMSD partition is
    exclusive. Table~\ref{tab:rmsd-radii}
    reproduces the exact reference calculations. For KaiB and XCL1, the
    evaluator instead uses the TM rule: open if $T_o\ge T_{\min}$ and
    $T_o-T_c\ge\Delta T_{\min}$, closed if $T_c\ge T_{\min}$ and
    $T_c-T_o\ge\Delta T_{\min}$, and intermediate otherwise, with nominal
    $T_{\min}=0.50$ and $\Delta T_{\min}=0.15$. These nominal TM values are operational choices, not theoretically universal constants.

    \begin{table}[h]
        \centering
        \scriptsize
        \caption{\textbf{Automatic RMSD radii reproduced from the exact reference PDBs.} The reference RMSD is computed on the evaluator's shared C$_\alpha$ atoms; $r_0=\min(3.5\ \text{\AA},\mathrm{RMSD}_{\rm ref}/2)$. These are the nominal values used by the deposited labels.}
        \label{tab:rmsd-radii}
        \begin{tabular}{@{}lrrr@{}}
            \toprule
            Target & Shared C$_\alpha$ atoms & Reference RMSD (\AA) & $r_0$ (\AA) \\
            \midrule
            ADK & 214 & 7.130700 & 3.500000 \\
            p00558 & 403 & 3.908959 & 1.954480 \\
            p71447 & 218 & 3.451800 & 1.725900 \\
            q18a65 & 295 & 4.028339 & 2.014169 \\
            q9z4n6 & 316 & 2.730794 & 1.365397 \\
            \bottomrule
        \end{tabular}
    \end{table}

    Primary analyses use the evaluator's deposited \texttt{basin} labels. Raw
    RMSD/TM columns were rounded after label assignment and are used only for
    sensitivity re-scoring. A file-by-file nominal audit found two ADK
    raw/deposited discrepancies, both with reported RMSD $3.500$ and deposited
    intermediate labels, and one XCL1 discrepancy with reported
    \texttt{tm\_open}$=0.5000$ and deposited intermediate label. All other
    nominal classifications agree. These rounding cases explain why ADK's
    nominal raw damp-open and boost--damp closed means are $0.098$ and $0.144$,
    whereas the primary deposited-label values are $0.096$ and $0.142$.

    Before inspecting sensitivity outcomes, we fixed RMSD radius factors
    $\{0.8,0.9,1.0,1.1,1.2\}$ and the full TM grid
    $T_{\min}\in\{0.40,0.45,0.50,0.55,0.60\}$,
    $\Delta T_{\min}\in\{0.05,0.10,0.15,0.20,0.25\}$. No threshold was selected
    from the resulting outcomes. Tables~\ref{tab:rmsd-sensitivity}--\ref{tab:xcl1-sensitivity}
    report every grid point for the principal contrasts; the complete
    three-class grid is retained in the archived machine-readable analysis.

    \subsubsection{Matched design and occupancy estimands}
    Every initial-cohort arm and its controller-off stock contain 100
    trajectories on each of the same five seeds $\{42,1,2,7,13\}$ under common
    random numbers; KaiB uses seeds $101$--$105$. For basin $c$ and seed $s$,
    let $\hat p_{a,s}(c)$ be the deposited-label occupancy of arm $a$. The
    arm--stock estimand is
    \[
        d_s^{a,{\rm stock}}(c)=\hat p_{a,s}(c)-\hat p_{{\rm stock},s}(c),
    \]
    and the primary controlled-arm differential is
    \[
        d_s(c)=\hat p_{{\rm full\text{-}window\ boost},s}(c)-\hat p_{{\rm damp},s}(c).
    \]
    Both are summarized by the mean of the five per-seed contrasts and a
    two-sided 95\% CRN $t$-interval with four degrees of freedom. Thus all headline arm--stock intervals incorporate between-seed variance rather than resampling trajectories conditional on the observed seeds. Paired trajectory-bootstrap intervals ($B=200$) are reported only where a registration specified them (KaiB confirmation) and are otherwise not mixed with, or substituted for, the five-seed CRN intervals. Stock cancels in boost--damp: that contrast estimates
    differential response between arms, not either arm's shift relative to
    stock. Because open, closed, and intermediate form an exclusive partition,
    their shifts sum to zero within each seed. Mirror shifts therefore provide
    occupancy accounting, not additional independent target-level evidence.

        \subsubsection{Prespecified readout sensitivity}
    The sensitivity analysis changes only the raw-metric classification rule;
    trajectories, seeds, and deposited-label primary estimates are untouched.
    For p00558, p71447, and q18a65, boost--damp closed-share means remain
    positive and every interval excludes zero across all five RMSD radii. ADK's
    corresponding means remain positive ($0.030$--$0.244$), with $3/5$
    intervals excluding zero. q9z4n6's means remain positive ($0.032$--$0.080$),
    but only $1/5$ intervals excludes zero, so its nonresponse conclusion is not
    strengthened by threshold choice. KaiB's full-window boost--damp closed
    contrast remains negative at all 25 TM grid points (means $-0.212$ to
    $-0.060$), with all 25 intervals excluding zero; the support-matched contrast
    is also negative at all 25 points, with $20/25$ intervals excluding zero.
    XCL1 has zero closed events at every TM grid point. Open-label responses
    vary with the TM rule and vanish at $T_{\min}=0.60$; these are readout
    sensitivity results, not a basis for selecting a favorable threshold.
    \begin{table}[htbp]
        \centering
        \caption{\textbf{Complete RMSD-radius sensitivity grid for the principal contrasts.} Raw-metric re-scoring at five prespecified multiples of each target's automatic radius $r_0$; entries are five-seed means [two-sided 95\% CRN $t$-intervals]. The deposited-label primary analysis remains Table~\ref{tab:tm-cohort}; ADK's factor-1.0 raw values differ slightly because two labels precede CSV rounding. Interval endpoints are rounded to three decimals; exclusion statements in the text refer to the unrounded intervals. No radius was selected from outcomes.}
        \label{tab:rmsd-sensitivity}
        \scriptsize\setlength{\tabcolsep}{2.2pt}
        \begin{tabular}{@{}llrllll@{}}
            \toprule
            Target & Factor & $r_0$ (\AA) & damp--stock $\Delta$open & boost--stock $\Delta$closed & boost--damp $\Delta$closed & matched boost--damp $\Delta$closed \\
            \midrule
            ADK & 0.8 & 2.800 & $+0.066$ [$+0.009$, $+0.123$] & $+0.014$ [$-0.047$, $+0.075$] & $+0.030$ [$-0.032$, $+0.092$] & $+0.026$ [$-0.040$, $+0.092$] \\
            ADK & 0.9 & 3.150 & $+0.080$ [$+0.060$, $+0.100$] & $+0.026$ [$-0.068$, $+0.120$] & $+0.058$ [$-0.026$, $+0.142$] & $+0.056$ [$-0.023$, $+0.135$] \\
            ADK & 1.0 & 3.500 & $+0.098$ [$+0.074$, $+0.122$] & $+0.054$ [$-0.040$, $+0.148$] & $+0.144$ [$+0.073$, $+0.215$] & $+0.138$ [$+0.062$, $+0.214$] \\
            ADK & 1.1 & 3.850 & $+0.122$ [$+0.080$, $+0.164$] & $+0.046$ [$-0.093$, $+0.185$] & $+0.216$ [$+0.125$, $+0.307$] & $+0.222$ [$+0.130$, $+0.314$] \\
            ADK & 1.2 & 4.200 & $+0.116$ [$+0.079$, $+0.153$] & $+0.100$ [$+0.009$, $+0.191$] & $+0.244$ [$+0.144$, $+0.344$] & $+0.244$ [$+0.137$, $+0.351$] \\
            \addlinespace[2pt]
            p00558 & 0.8 & 1.564 & $+0.128$ [$+0.037$, $+0.219$] & $+0.102$ [$+0.065$, $+0.139$] & $+0.186$ [$+0.147$, $+0.225$] & $+0.184$ [$+0.140$, $+0.228$] \\
            p00558 & 0.9 & 1.759 & $+0.092$ [$+0.000$, $+0.184$] & $+0.120$ [$+0.062$, $+0.178$] & $+0.204$ [$+0.143$, $+0.265$] & $+0.202$ [$+0.139$, $+0.265$] \\
            p00558 & 1.0 & 1.954 & $+0.102$ [$+0.029$, $+0.175$] & $+0.120$ [$+0.058$, $+0.182$] & $+0.226$ [$+0.152$, $+0.300$] & $+0.226$ [$+0.152$, $+0.300$] \\
            p00558 & 1.1 & 2.150 & $+0.100$ [$+0.050$, $+0.150$] & $+0.132$ [$+0.062$, $+0.202$] & $+0.238$ [$+0.151$, $+0.325$] & $+0.236$ [$+0.151$, $+0.321$] \\
            p00558 & 1.2 & 2.345 & $+0.102$ [$+0.039$, $+0.165$] & $+0.132$ [$+0.056$, $+0.208$] & $+0.236$ [$+0.149$, $+0.323$] & $+0.236$ [$+0.148$, $+0.324$] \\
            \addlinespace[2pt]
            p71447 & 0.8 & 1.381 & $+0.038$ [$-0.025$, $+0.101$] & $+0.052$ [$-0.015$, $+0.119$] & $+0.096$ [$+0.032$, $+0.160$] & $+0.122$ [$+0.077$, $+0.167$] \\
            p71447 & 0.9 & 1.553 & $+0.050$ [$-0.008$, $+0.108$] & $+0.062$ [$+0.012$, $+0.112$] & $+0.162$ [$+0.088$, $+0.236$] & $+0.168$ [$+0.122$, $+0.214$] \\
            p71447 & 1.0 & 1.726 & $+0.054$ [$+0.009$, $+0.099$] & $+0.080$ [$+0.003$, $+0.157$] & $+0.182$ [$+0.109$, $+0.255$] & $+0.184$ [$+0.097$, $+0.271$] \\
            p71447 & 1.1 & 1.898 & $+0.066$ [$+0.016$, $+0.116$] & $+0.046$ [$-0.011$, $+0.103$] & $+0.162$ [$+0.068$, $+0.256$] & $+0.158$ [$+0.065$, $+0.251$] \\
            p71447 & 1.2 & 2.071 & $+0.086$ [$+0.026$, $+0.146$] & $+0.032$ [$-0.010$, $+0.074$] & $+0.138$ [$+0.054$, $+0.222$] & $+0.138$ [$+0.054$, $+0.222$] \\
            \addlinespace[2pt]
            q18a65 & 0.8 & 1.611 & $+0.018$ [$-0.040$, $+0.076$] & $+0.034$ [$+0.015$, $+0.053$] & $+0.076$ [$+0.032$, $+0.120$] & $+0.076$ [$+0.032$, $+0.120$] \\
            q18a65 & 0.9 & 1.813 & $+0.016$ [$-0.043$, $+0.075$] & $+0.034$ [$+0.015$, $+0.053$] & $+0.070$ [$+0.028$, $+0.112$] & $+0.072$ [$+0.031$, $+0.113$] \\
            q18a65 & 1.0 & 2.014 & $+0.028$ [$-0.031$, $+0.087$] & $+0.030$ [$+0.004$, $+0.056$] & $+0.072$ [$+0.024$, $+0.120$] & $+0.074$ [$+0.026$, $+0.122$] \\
            q18a65 & 1.1 & 2.216 & $+0.024$ [$-0.036$, $+0.084$] & $+0.040$ [$+0.010$, $+0.070$] & $+0.076$ [$+0.029$, $+0.123$] & $+0.078$ [$+0.030$, $+0.126$] \\
            q18a65 & 1.2 & 2.417 & $+0.022$ [$-0.029$, $+0.073$] & $+0.042$ [$-0.006$, $+0.090$] & $+0.078$ [$+0.020$, $+0.136$] & $+0.076$ [$+0.019$, $+0.133$] \\
            \addlinespace[2pt]
            q9z4n6 & 0.8 & 1.092 & $+0.004$ [$-0.003$, $+0.011$] & $-0.036$ [$-0.108$, $+0.036$] & $+0.078$ [$-0.034$, $+0.190$] & $+0.060$ [$-0.062$, $+0.182$] \\
            q9z4n6 & 0.9 & 1.229 & $+0.020$ [$-0.006$, $+0.046$] & $-0.034$ [$-0.087$, $+0.019$] & $+0.080$ [$+0.027$, $+0.133$] & $+0.076$ [$+0.016$, $+0.136$] \\
            q9z4n6 & 1.0 & 1.365 & $+0.020$ [$-0.006$, $+0.046$] & $-0.026$ [$-0.109$, $+0.057$] & $+0.042$ [$-0.072$, $+0.156$] & $+0.032$ [$-0.059$, $+0.123$] \\
            q9z4n6 & 1.1 & 1.502 & $+0.042$ [$-0.001$, $+0.085$] & $-0.010$ [$-0.087$, $+0.067$] & $+0.038$ [$-0.035$, $+0.111$] & $+0.036$ [$-0.030$, $+0.102$] \\
            q9z4n6 & 1.2 & 1.638 & $+0.044$ [$+0.005$, $+0.083$] & $-0.012$ [$-0.080$, $+0.056$] & $+0.032$ [$-0.047$, $+0.111$] & $+0.032$ [$-0.040$, $+0.104$] \\
            \bottomrule
        \end{tabular}%
        
    \end{table}
    \begin{table}[htbp]
        \centering
        \caption{\textbf{Complete KaiB TM-threshold/margin sensitivity grid.} Raw-metric re-scoring at all 25 prespecified pairs $(T_{\min},\Delta T_{\min})$; entries are five-seed means [two-sided 95\% CRN $t$-intervals]. The nominal pair is $(0.50,0.15)$; no grid point is promoted as a new primary threshold.}
        \label{tab:kaib-sensitivity}
        \scriptsize\setlength{\tabcolsep}{2.2pt}
        \begin{tabular}{@{}rrllll@{}}
            \toprule
            $T_{\min}$ & $\Delta T_{\min}$ & damp--stock $\Delta$open & boost--stock $\Delta$closed & boost--damp $\Delta$closed & matched boost--damp $\Delta$closed \\
            \midrule
            0.40 & 0.05 & $-0.052$ [$-0.121$, $+0.017$] & $-0.154$ [$-0.213$, $-0.095$] & $-0.210$ [$-0.266$, $-0.154$] & $-0.210$ [$-0.266$, $-0.154$] \\
            0.40 & 0.10 & $-0.054$ [$-0.125$, $+0.017$] & $-0.156$ [$-0.215$, $-0.097$] & $-0.212$ [$-0.269$, $-0.155$] & $-0.212$ [$-0.269$, $-0.155$] \\
            0.40 & 0.15 & $-0.052$ [$-0.128$, $+0.024$] & $-0.156$ [$-0.212$, $-0.100$] & $-0.208$ [$-0.263$, $-0.153$] & $-0.210$ [$-0.266$, $-0.154$] \\
            0.40 & 0.20 & $-0.054$ [$-0.125$, $+0.017$] & $-0.148$ [$-0.210$, $-0.086$] & $-0.192$ [$-0.260$, $-0.124$] & $-0.194$ [$-0.260$, $-0.128$] \\
            0.40 & 0.25 & $-0.060$ [$-0.131$, $+0.011$] & $-0.038$ [$-0.069$, $-0.007$] & $-0.060$ [$-0.119$, $-0.001$] & $-0.064$ [$-0.135$, $+0.007$] \\
            \addlinespace[2pt]
            0.45 & 0.05 & $-0.052$ [$-0.121$, $+0.017$] & $-0.154$ [$-0.213$, $-0.095$] & $-0.210$ [$-0.266$, $-0.154$] & $-0.210$ [$-0.266$, $-0.154$] \\
            0.45 & 0.10 & $-0.054$ [$-0.125$, $+0.017$] & $-0.156$ [$-0.215$, $-0.097$] & $-0.212$ [$-0.269$, $-0.155$] & $-0.212$ [$-0.269$, $-0.155$] \\
            0.45 & 0.15 & $-0.052$ [$-0.128$, $+0.024$] & $-0.156$ [$-0.212$, $-0.100$] & $-0.208$ [$-0.263$, $-0.153$] & $-0.210$ [$-0.266$, $-0.154$] \\
            0.45 & 0.20 & $-0.054$ [$-0.125$, $+0.017$] & $-0.148$ [$-0.210$, $-0.086$] & $-0.192$ [$-0.260$, $-0.124$] & $-0.194$ [$-0.260$, $-0.128$] \\
            0.45 & 0.25 & $-0.060$ [$-0.131$, $+0.011$] & $-0.038$ [$-0.069$, $-0.007$] & $-0.060$ [$-0.119$, $-0.001$] & $-0.064$ [$-0.135$, $+0.007$] \\
            \addlinespace[2pt]
            0.50 & 0.05 & $-0.052$ [$-0.121$, $+0.017$] & $-0.154$ [$-0.213$, $-0.095$] & $-0.210$ [$-0.266$, $-0.154$] & $-0.210$ [$-0.266$, $-0.154$] \\
            0.50 & 0.10 & $-0.054$ [$-0.125$, $+0.017$] & $-0.156$ [$-0.215$, $-0.097$] & $-0.212$ [$-0.269$, $-0.155$] & $-0.212$ [$-0.269$, $-0.155$] \\
            0.50 & 0.15 & $-0.052$ [$-0.128$, $+0.024$] & $-0.156$ [$-0.212$, $-0.100$] & $-0.208$ [$-0.263$, $-0.153$] & $-0.210$ [$-0.266$, $-0.154$] \\
            0.50 & 0.20 & $-0.054$ [$-0.125$, $+0.017$] & $-0.148$ [$-0.210$, $-0.086$] & $-0.192$ [$-0.260$, $-0.124$] & $-0.194$ [$-0.260$, $-0.128$] \\
            0.50 & 0.25 & $-0.060$ [$-0.131$, $+0.011$] & $-0.038$ [$-0.069$, $-0.007$] & $-0.060$ [$-0.119$, $-0.001$] & $-0.064$ [$-0.135$, $+0.007$] \\
            \addlinespace[2pt]
            0.55 & 0.05 & $-0.052$ [$-0.128$, $+0.024$] & $-0.154$ [$-0.213$, $-0.095$] & $-0.210$ [$-0.266$, $-0.154$] & $-0.210$ [$-0.266$, $-0.154$] \\
            0.55 & 0.10 & $-0.052$ [$-0.128$, $+0.024$] & $-0.156$ [$-0.215$, $-0.097$] & $-0.212$ [$-0.269$, $-0.155$] & $-0.212$ [$-0.269$, $-0.155$] \\
            0.55 & 0.15 & $-0.052$ [$-0.128$, $+0.024$] & $-0.156$ [$-0.212$, $-0.100$] & $-0.208$ [$-0.263$, $-0.153$] & $-0.210$ [$-0.266$, $-0.154$] \\
            0.55 & 0.20 & $-0.054$ [$-0.125$, $+0.017$] & $-0.148$ [$-0.210$, $-0.086$] & $-0.192$ [$-0.260$, $-0.124$] & $-0.194$ [$-0.260$, $-0.128$] \\
            0.55 & 0.25 & $-0.060$ [$-0.131$, $+0.011$] & $-0.038$ [$-0.069$, $-0.007$] & $-0.060$ [$-0.119$, $-0.001$] & $-0.064$ [$-0.135$, $+0.007$] \\
            \addlinespace[2pt]
            0.60 & 0.05 & $-0.052$ [$-0.128$, $+0.024$] & $-0.154$ [$-0.210$, $-0.098$] & $-0.210$ [$-0.266$, $-0.154$] & $-0.210$ [$-0.266$, $-0.154$] \\
            0.60 & 0.10 & $-0.052$ [$-0.128$, $+0.024$] & $-0.154$ [$-0.210$, $-0.098$] & $-0.210$ [$-0.266$, $-0.154$] & $-0.210$ [$-0.266$, $-0.154$] \\
            0.60 & 0.15 & $-0.052$ [$-0.128$, $+0.024$] & $-0.156$ [$-0.212$, $-0.100$] & $-0.208$ [$-0.263$, $-0.153$] & $-0.210$ [$-0.266$, $-0.154$] \\
            0.60 & 0.20 & $-0.054$ [$-0.125$, $+0.017$] & $-0.148$ [$-0.210$, $-0.086$] & $-0.192$ [$-0.260$, $-0.124$] & $-0.194$ [$-0.260$, $-0.128$] \\
            0.60 & 0.25 & $-0.060$ [$-0.131$, $+0.011$] & $-0.038$ [$-0.069$, $-0.007$] & $-0.060$ [$-0.119$, $-0.001$] & $-0.064$ [$-0.135$, $+0.007$] \\
            \bottomrule
        \end{tabular}%
        
    \end{table}
    \begin{table}[htbp]
        \centering
        \caption{\textbf{Complete XCL1 pure-kernel TM sensitivity grid.} Raw-metric re-scoring at all 25 prespecified pairs $(T_{\min},\Delta T_{\min})$. Closed counts are $0/500$ in stock, damp, and boost at every row, so all closed contrasts are zero. Entries show open-share five-seed means [two-sided 95\% CRN $t$-intervals]; intermediate contrasts are the negative of the corresponding open contrasts because closed occupancy is zero. No threshold is selected from these outcomes.}
        \label{tab:xcl1-sensitivity}
        \scriptsize\setlength{\tabcolsep}{3pt}
        \begin{tabular}{@{}rrlll@{}}
            \toprule
            $T_{\min}$ & $\Delta T_{\min}$ & damp--stock $\Delta$open & boost--stock $\Delta$open & boost--damp $\Delta$open \\
            \midrule
            0.40 & 0.05 & $-0.018$ [$-0.034$, $-0.002$] & $+0.072$ [$+0.026$, $+0.118$] & $+0.090$ [$+0.044$, $+0.136$] \\
            0.40 & 0.10 & $-0.018$ [$-0.034$, $-0.002$] & $+0.072$ [$+0.026$, $+0.118$] & $+0.090$ [$+0.044$, $+0.136$] \\
            0.40 & 0.15 & $-0.012$ [$-0.046$, $+0.022$] & $+0.082$ [$+0.026$, $+0.138$] & $+0.094$ [$+0.044$, $+0.144$] \\
            0.40 & 0.20 & $-0.062$ [$-0.122$, $-0.002$] & $+0.102$ [$-0.001$, $+0.205$] & $+0.164$ [$+0.110$, $+0.218$] \\
            0.40 & 0.25 & $-0.108$ [$-0.173$, $-0.043$] & $+0.116$ [$+0.033$, $+0.199$] & $+0.224$ [$+0.200$, $+0.248$] \\
            \addlinespace[2pt]
            0.45 & 0.05 & $-0.058$ [$-0.113$, $-0.003$] & $+0.082$ [$+0.008$, $+0.156$] & $+0.140$ [$+0.115$, $+0.165$] \\
            0.45 & 0.10 & $-0.058$ [$-0.113$, $-0.003$] & $+0.082$ [$+0.008$, $+0.156$] & $+0.140$ [$+0.115$, $+0.165$] \\
            0.45 & 0.15 & $-0.058$ [$-0.113$, $-0.003$] & $+0.082$ [$+0.008$, $+0.156$] & $+0.140$ [$+0.115$, $+0.165$] \\
            0.45 & 0.20 & $-0.066$ [$-0.137$, $+0.005$] & $+0.102$ [$-0.003$, $+0.207$] & $+0.168$ [$+0.115$, $+0.221$] \\
            0.45 & 0.25 & $-0.110$ [$-0.176$, $-0.044$] & $+0.116$ [$+0.033$, $+0.199$] & $+0.226$ [$+0.200$, $+0.252$] \\
            \addlinespace[2pt]
            0.50 & 0.05 & $-0.110$ [$-0.182$, $-0.038$] & $+0.112$ [$+0.029$, $+0.195$] & $+0.222$ [$+0.195$, $+0.249$] \\
            0.50 & 0.10 & $-0.110$ [$-0.182$, $-0.038$] & $+0.112$ [$+0.029$, $+0.195$] & $+0.222$ [$+0.195$, $+0.249$] \\
            0.50 & 0.15 & $-0.110$ [$-0.182$, $-0.038$] & $+0.112$ [$+0.029$, $+0.195$] & $+0.222$ [$+0.195$, $+0.249$] \\
            0.50 & 0.20 & $-0.108$ [$-0.183$, $-0.033$] & $+0.114$ [$+0.023$, $+0.205$] & $+0.222$ [$+0.195$, $+0.249$] \\
            0.50 & 0.25 & $-0.100$ [$-0.175$, $-0.025$] & $+0.130$ [$+0.046$, $+0.214$] & $+0.230$ [$+0.218$, $+0.242$] \\
            \addlinespace[2pt]
            0.55 & 0.05 & $-0.028$ [$-0.066$, $+0.010$] & $+0.030$ [$-0.004$, $+0.064$] & $+0.058$ [$+0.010$, $+0.106$] \\
            0.55 & 0.10 & $-0.028$ [$-0.066$, $+0.010$] & $+0.030$ [$-0.004$, $+0.064$] & $+0.058$ [$+0.010$, $+0.106$] \\
            0.55 & 0.15 & $-0.028$ [$-0.066$, $+0.010$] & $+0.030$ [$-0.004$, $+0.064$] & $+0.058$ [$+0.010$, $+0.106$] \\
            0.55 & 0.20 & $-0.028$ [$-0.066$, $+0.010$] & $+0.030$ [$-0.004$, $+0.064$] & $+0.058$ [$+0.010$, $+0.106$] \\
            0.55 & 0.25 & $-0.028$ [$-0.066$, $+0.010$] & $+0.028$ [$-0.004$, $+0.060$] & $+0.056$ [$+0.006$, $+0.106$] \\
            \addlinespace[2pt]
            0.60 & 0.05 & $+0.000$ [$+0.000$, $+0.000$] & $+0.000$ [$+0.000$, $+0.000$] & $+0.000$ [$+0.000$, $+0.000$] \\
            0.60 & 0.10 & $+0.000$ [$+0.000$, $+0.000$] & $+0.000$ [$+0.000$, $+0.000$] & $+0.000$ [$+0.000$, $+0.000$] \\
            0.60 & 0.15 & $+0.000$ [$+0.000$, $+0.000$] & $+0.000$ [$+0.000$, $+0.000$] & $+0.000$ [$+0.000$, $+0.000$] \\
            0.60 & 0.20 & $+0.000$ [$+0.000$, $+0.000$] & $+0.000$ [$+0.000$, $+0.000$] & $+0.000$ [$+0.000$, $+0.000$] \\
            0.60 & 0.25 & $+0.000$ [$+0.000$, $+0.000$] & $+0.000$ [$+0.000$, $+0.000$] & $+0.000$ [$+0.000$, $+0.000$] \\
            \bottomrule
        \end{tabular}%
        
    \end{table}

    \subsubsection{Stock-observed support and finite-sample interpretation}
    An interpretable two-basin occupancy contrast requires both reference
    basins to be populated and distinguishable at the analysis resolution.
    High occupancy can motivate a saturation hypothesis, but it is not a
    validated predictor of nonresponse. In particular, q9z4n6's five-seed stock closed share is $0.892$. We therefore report q9z4n6 as an unresolved/nonresponsive case. Neither high
    occupancy nor nonzero occupancy guarantees a response, and neither is a
    physical statement about the underlying free-energy landscape.

    Zero observed occupancy has a more limited meaning. It states that no
    member of the finite stock ensemble received that label under the current
    kernel and readout. It does not prove physical inaccessibility, another
    model's inability to generate the state, or failure of every possible
    sampling modification. The strict development cohort contains seven
    targets with $0/300$ desired-basin stock labels. A one-sided exact 95\%
    Clopper--Pearson upper bound for that stock proportion is $0.0099$.
    Intervention cells each contain 500 trajectories: six targets have
    $0/500$ in every cell (upper bound $0.0060$), while T4L has one isolated
    $1/500$ cell (upper bound $0.0095$) and zero events at the other doses.
    These bounds are computed per cell with
    $U_{k,N}=B^{-1}_{0.95}(k+1,N-k)$, where $B^{-1}$ is the beta inverse CDF;
    no arm or dose pooling is used. No substantial or sustained recovery is
    observed, but the upper bounds are not zero. RfaH is excluded from this
    strict cohort because its stock target count is $1/300$. Nonzero stock
    occupancy is also not sufficient for control, as GlnBP demonstrates.
    This finite-support pattern is consistent with the mode-loss limitation
    of the effective-sign argument: a missing mode can create an entropy
    deficit without a variance-mismatch signal. It does not establish that
    mechanism. The separate XCL1 pure-kernel follow-up below supplies one
    direct absent-basin test but does not change the provenance of the
    seven-target development cohort.

    \subsection{Pure-kernel occupancy responses}\label{app:pureevidence}

    \subsubsection{Complete final-readout arm record}
    Table~\ref{tab:tm-cohort} reports every initial pure-kernel target using
    the deposited branch-specific labels and five matched stock seeds. On ADK,
    p00558, p71447, and q18a65, the boost-minus-damp closed-share contrast is
    positive and its CRN $t$-interval excludes zero. Damping increases open
    occupancy and boosting increases closed occupancy in the point estimates on
    all four targets. The arm--stock intervals vary in strength: p00558 and
    p71447 resolve both reported native-basin shifts, ADK does not resolve
    boost-closed, and q18a65 does not resolve damp-open. The target and
    occupancy contrasts constitute a multiplicity family. For the six
    headline boost--damp closed-share contrasts---the five initial targets
    and KaiB---the CRN $t$ $p$-values (four degrees of freedom, computed from
    the per-seed contrasts of Tables~\ref{tab:initial-seeds}
    and~\ref{tab:kaib-seeds}) are $0.0059$ (ADK), $0.0010$ (p00558),
    $0.0023$ (p71447), $0.0145$ (q18a65), $0.3652$ (q9z4n6), and $0.0005$
    (KaiB). A Holm correction over this six-contrast family confirms all five
    zero-excluding contrasts at family-wise level $0.05$ (adjusted $p$:
    $0.0176$ ADK, $0.0052$ p00558, $0.0092$ p71447, $0.0290$ q18a65,
    $0.0028$ KaiB). No pooled, multiplicity-adjusted test across the wider
    family of targets, occupancies, and readouts is performed.
    KaiB's seed-disjoint panel tests its prespecified orientation on new seeds,
    not family-wise error across the wider cohort.

    q9z4n6 is retained as a nonresponse case. Its five-seed stock closed share is $0.892$. Damping detects a
    closed-to-intermediate shift, but damp-open, boost-closed, and boost--damp
    closed intervals include zero. It therefore does not resolve the
    native-basin switching response seen on the other four initial targets.
    Regression checks confirm that all unchanged arms reproduce their frozen
    arm--arm contrasts exactly.

    The method-development flag in Table~\ref{tab:twostate-ledger} refers specifically to development
    of the final pure-kernel arm analysis. ADK, p00558, p71447, and q9z4n6
    contributed to controller, readout, or analysis-boundary development and
    are marked ``yes.'' q18a65 underwent the held-out controlled-arm
    evaluation and is marked ``no.'' KaiB's reserved confirmation panel is
    also marked ``no''.
    \begin{table}[h]
        \centering
        \caption{\textbf{Initial pure-kernel cohort with five matched stock seeds.} Every arm and stock contains 100 trajectories on each seed $\{42,1,2,7,13\}$. Entries are mean per-seed contrasts [two-sided 95\% CRN $t$-intervals, four degrees of freedom] using deposited RMSD labels; these intervals include between-seed variance. Damp: $\nu=0.5\,g$, $t_w=0.5$; boost: $\nu=2.5\,g$, $t_w=0.5$. Boost--damp is the five-seed arm--arm contrast on closed share. q9z4n6 is a nonresponse case. All arms ran on the pure kernel (steering disabled; Section~\ref{app:purekernel}); development-era steered-kernel numbers are never pooled with these.}
        \label{tab:tm-cohort}
        \scriptsize
        \setlength{\tabcolsep}{0.5pt}
        \begin{tabular}{@{}llllll@{}}
            \toprule
            Protein & damp $\Delta$open & damp $\Delta$closed & boost $\Delta$open & boost $\Delta$closed & boost--damp $\Delta$closed \\
            \midrule
            ADK     & $+0.096$ [$+0.075$, $+0.117$] & $-0.090$ [$-0.118$, $-0.062$] & $-0.056$ [$-0.120$, $+0.008$] & $+0.052$ [$-0.045$, $+0.149$] & $+0.142$ [$+0.068$, $+0.216$] \\
            p00558  & $+0.102$ [$+0.029$, $+0.175$] & $-0.106$ [$-0.141$, $-0.071$] & $-0.136$ [$-0.240$, $-0.032$] & $+0.120$ [$+0.058$, $+0.182$] & $+0.226$ [$+0.152$, $+0.300$] \\
            p71447  & $+0.054$ [$+0.009$, $+0.099$] & $-0.102$ [$-0.148$, $-0.056$] & $-0.030$ [$-0.062$, $+0.002$] & $+0.080$ [$+0.003$, $+0.157$] & $+0.182$ [$+0.109$, $+0.255$] \\
            q18a65  & $+0.028$ [$-0.031$, $+0.087$] & $-0.042$ [$-0.095$, $+0.011$] & $-0.020$ [$-0.083$, $+0.043$] & $+0.030$ [$+0.004$, $+0.056$] & $+0.072$ [$+0.024$, $+0.120$] \\
            q9z4n6 (nonresponse) & $+0.020$ [$-0.006$, $+0.046$] & $-0.068$ [$-0.118$, $-0.018$] & $-0.006$ [$-0.042$, $+0.030$] & $-0.026$ [$-0.109$, $+0.057$] & $+0.042$ [$-0.072$, $+0.156$] \\
            \bottomrule
        \end{tabular}%
        
    \end{table}

    \subsubsection{Consolidated orientation and cohort accounting}
Table~\ref{tab:twostate-ledger} consolidates the arm--stock orientation and development roles; it is not an independent replication.
\begin{table}[htbp]
        \centering
        \caption{\textbf{Consolidated orientation and cohort accounting for the two-state analysis.} This table orients the arm--arm contrasts in Fig.~\ref{fig:twostate-control} of the main text relative to stock and records cohort-development roles; it is not an independent replication. Stock shares are five-seed mean open/closed/intermediate occupancies. Arm entries are five-seed mean arm-minus-stock shifts with two-sided 95\% CRN $t$-intervals (four degrees of freedom), incorporating between-seed variance. The last column reports the five-seed boost-minus-damp arm--arm contrast on closed share; stock cancels. Development flags refer specifically to development of the final pure-kernel arm analysis and do not erase earlier steered-kernel target exposure. Mirror shifts are constrained occupancy accounting, not independent target-level replications. The complete initial-cohort record appears in Table~\ref{tab:tm-cohort}; KaiB's full and per-seed records appear in Tables~\ref{tab:kaibconfirm} and~\ref{tab:kaib-seeds}.}
        \label{tab:twostate-ledger}
        \scriptsize
        \setlength{\tabcolsep}{4pt}
        \renewcommand{\arraystretch}{1.15}
        \begin{tabular}{@{}lllll@{}}
            \toprule
            Target & Stock open/closed/intermediate & Method development? & Reported arm--stock shifts & Boost--damp $\Delta$closed \\
            \midrule
            \shortstack[l]{ADK} & 0.234/0.272/0.494 & yes &
                \shortstack[l]{damp open $+0.096$ [$+0.075$, $+0.117$]\\boost closed $+0.052$ [$-0.045$, $+0.149$]} & $+0.142$ [$+0.068$, $+0.216$] \\
            \shortstack[l]{p00558} & 0.798/0.154/0.048 & yes &
                \shortstack[l]{damp open $+0.102$ [$+0.029$, $+0.175$]\\boost closed $+0.120$ [$+0.058$, $+0.182$]} & $+0.226$ [$+0.152$, $+0.300$] \\
            \shortstack[l]{p71447} & 0.042/0.786/0.172 & yes &
                \shortstack[l]{damp open $+0.054$ [$+0.009$, $+0.099$]\\boost closed $+0.080$ [$+0.003$, $+0.157$]} & $+0.182$ [$+0.109$, $+0.255$] \\
            \shortstack[l]{q18a65} & 0.126/0.794/0.080 & no &
                \shortstack[l]{damp open $+0.028$ [$-0.031$, $+0.087$]\\boost closed $+0.030$ [$+0.004$, $+0.056$]} & $+0.072$ [$+0.024$, $+0.120$] \\
            \shortstack[l]{q9z4n6} & 0.034/0.892/0.074 & yes &
                \shortstack[l]{damp open $+0.020$ [$-0.006$, $+0.046$]\\boost closed $-0.026$ [$-0.109$, $+0.057$]} & $+0.042$ [$-0.072$, $+0.156$] \\
            \midrule
            \shortstack[l]{KaiB} & 0.564/0.422/0.014 & no &
                \shortstack[l]{boost open $+0.154$ [$+0.099$, $+0.209$]\\damp closed $+0.052$ [$-0.016$, $+0.120$]} & $-0.208$ [$-0.263$, $-0.153$] \\
            \bottomrule
        \end{tabular}%
        
    \end{table}

    \begin{table}[htbp]
        \centering
        \caption{\textbf{Per-target seed accounting for pure-kernel controlled contrasts.} The damp and full-window boost arms use the listed arm seeds; the churn-support-matched follow-up reuses the same five seed values per target. The listed five matched pairs enter both arm--stock means and CRN $t$-intervals; full-window boost--damp arm--arm contrasts use the same seed values because stock cancels. Supplemental stock generation on seeds 7 and 13 completed the initial cohort without altering controlled arms. Additional ten-seed stock audits remain outside the primary matched analysis. KaiB's incomplete diagnostic lacked stock controls 7 and 13; the separate confirmation has five complete pairs.}
        \label{tab:seed-accounting}
        \scriptsize
        \setlength{\tabcolsep}{3pt}
        \begin{tabular}{@{}>{\raggedright\arraybackslash}p{0.16\textwidth}
            >{\raggedright\arraybackslash}p{0.19\textwidth}
            >{\raggedright\arraybackslash}p{0.20\textwidth}
            >{\raggedright\arraybackslash}p{0.18\textwidth}
            >{\raggedright\arraybackslash}p{0.19\textwidth}@{}}
            \toprule
            Target / design & Matched stock used & Damp and full-window boost arm seeds & Arm--stock pairs & Full-window boost--damp arm--arm pairs \\
            \midrule
            ADK & 42, 1, 2, 7, 13 & 42, 1, 2, 7, 13 & 42, 1, 2, 7, 13 (5) & 42, 1, 2, 7, 13 (5) \\
            p00558 & 42, 1, 2, 7, 13 & 42, 1, 2, 7, 13 & 42, 1, 2, 7, 13 (5) & 42, 1, 2, 7, 13 (5) \\
            p71447 & 42, 1, 2, 7, 13 & 42, 1, 2, 7, 13 & 42, 1, 2, 7, 13 (5) & 42, 1, 2, 7, 13 (5) \\
            q18a65 & 42, 1, 2, 7, 13 & 42, 1, 2, 7, 13 & 42, 1, 2, 7, 13 (5) & 42, 1, 2, 7, 13 (5) \\
            q9z4n6 & 42, 1, 2, 7, 13 & 42, 1, 2, 7, 13 & 42, 1, 2, 7, 13 (5) & 42, 1, 2, 7, 13 (5) \\
            \midrule
            KaiB diagnostic (incomplete) & 42, 1, 2 available & 42, 1, 2, 7, 13 & 42, 1, 2 (3) & excluded from confirmation \\
            KaiB confirmation & 101--105 & 101--105 & 101--105 (5) & 101--105 (5) \\
            \bottomrule
        \end{tabular}
    \end{table}

    \begin{table}[h]
        \centering
        \scriptsize
        \caption{\textbf{Per-seed boost--damp closed-share contrasts for the five initial pure-kernel targets.} Each entry is an occupancy difference computed from $100$ trajectories per arm and seed (deposited basin labels, nominal readout). KaiB's seed-disjoint confirmation panel is reported separately (Table~\ref{tab:kaib-seeds}).}
        \label{tab:initial-seeds}
        \begin{tabular}{@{}cccccc@{}}
            \toprule
            Seed & ADK & p00558 & p71447 & q18a65 & q9z4n6 \\
            \midrule
            42 & $+0.18$ & $+0.27$ & $+0.12$ & $+0.09$ & $-0.07$ \\
            1  & $+0.22$ & $+0.14$ & $+0.15$ & $+0.06$ & $+0.03$ \\
            2  & $+0.09$ & $+0.23$ & $+0.15$ & $+0.03$ & $+0.14$ \\
            7  & $+0.14$ & $+0.29$ & $+0.25$ & $+0.05$ & $-0.02$ \\
            13 & $+0.08$ & $+0.20$ & $+0.24$ & $+0.13$ & $+0.13$ \\
            \midrule
            Mean & $+0.142$ & $+0.226$ & $+0.182$ & $+0.072$ & $+0.042$ \\
            \bottomrule
        \end{tabular}
    \end{table}

    \subsection{KaiB seed-disjoint occupancy confirmation}\label{app:kaibconfirm}
    KaiB was not part of the initial five-target pure-kernel arm cohort. An
    exploratory diagnostic subsequently suggested a boost-open/damp-closed
    response, but its design was incomplete: stock controls 7 and 13 were
    absent, leaving only three matched arm--stock pairs. Those diagnostic
    outputs were excluded from the confirmatory calculation and are retained
    only as hypothesis provenance.

    Before generating the confirmation arms, a new design fixed disjoint
    seeds 101--105, the existing matched KaiB stock on those seeds, mandatory
    damp ($\alpha=0.5$) and boost ($\alpha=2.5$) arms, 100 trajectories per
    seed, the pure kernel, $t_w=0.5$, and the TM partition. The original
    registration required positive boost-open and damp-closed shifts with
    paired trajectory-bootstrap intervals excluding zero, together with
    negative point signs on their native-basin mirrors. No diagnostic outputs
    were pooled into the confirmation. The headline arm--stock intervals below are five-seed CRN $t$-intervals that include between-seed variance and serve as the primary inference. Under the registered paired trajectory-bootstrap analysis, both orientation intervals excluded zero (boost--stock open $+0.154$ [$+0.126$, $+0.182$]; damp--stock closed $+0.052$ [$+0.030$, $+0.074$]); the two analyses share every trajectory and label and differ only in the interval construction.

    All five matched pairs were complete. The boost--stock open shift was
    $+0.154$ [$+0.099$, $+0.209$], positive on $5/5$ seeds and with the CRN interval excluding zero. The damp--stock closed point shift was $+0.052$,
    but its CRN interval [$-0.016$, $+0.120$] includes zero; the damp-arm
    orientation is therefore unresolved under the between-seed analysis.
    Because the registration required both arm orientations to be supported, the joint confirmatory criterion is met under the registered bootstrap analysis and not under the primary between-seed analysis; the supported component under the primary analysis is the prespecified boost-open orientation alone. Mean
    stock open, closed, and intermediate occupancies were $0.564$, $0.422$, and
    $0.014$. For damp, they were $0.512$, $0.474$, and $0.014$; for boost, they
    were $0.718$, $0.266$, and $0.016$. The boost-minus-damp contrast was
    $+0.206$ [$+0.137$, $+0.275$] for open and $-0.208$ [$-0.263$, $-0.153$]
    for closed. Table~\ref{tab:kaib-seeds} reports every seed-level primary and
    arm--arm contrast; the arm--arm closed contrast is negative on all five
    seeds.

\begin{table}[h]
        \centering
        \caption{\textbf{KaiB seed-disjoint panel with five-seed CRN inference.} Mean arm-minus-stock basin-share shifts on five complete pairs, seeds 101--105, with two-sided 95\% CRN $t$-intervals (four degrees of freedom). These intervals include between-seed variance. The decision variables are the open and closed contrasts; intermediate shifts are reported for complete occupancy accounting. The damp-closed interval includes zero, whereas boost-open remains detected.}
        \label{tab:kaibconfirm}
        \scriptsize
        \setlength{\tabcolsep}{4pt}
        \begin{tabular}{@{}llll@{}}
            \toprule
            Arm & $\Delta$open & $\Delta$closed & $\Delta$intermediate \\
            \midrule
            damp ($\alpha=0.5$) & $-0.052$ [$-0.128,+0.024$] & $+0.052$ [$-0.016,+0.120$] & $-0.000$ [$-0.025,+0.025$] \\
            boost ($\alpha=2.5$) & $+0.154$ [$+0.099,+0.209$] & $-0.156$ [$-0.212,-0.100$] & $+0.002$ [$-0.020,+0.024$] \\
            \bottomrule
        \end{tabular}%
        
    \end{table}

\begin{table}[h]
        \centering
        \scriptsize
        \caption{\textbf{KaiB per-seed support.} Each entry is an occupancy difference computed from 100 trajectories per arm and seed. Boost--stock open and damp--stock closed are the primary orientation measurements; boost--damp closed is the differential arm--arm contrast. The five values reproduce the means in Table~\ref{tab:kaibconfirm} and Fig.~\ref{fig:twostate-control} of the main text.}
        \label{tab:kaib-seeds}
        \begin{tabular}{@{}cccc@{}}
            \toprule
            Seed & Boost--stock $\Delta$open & Damp--stock $\Delta$closed & Boost--damp $\Delta$closed \\
            \midrule
            101 & $+0.13$ & $+0.06$ & $-0.22$ \\
            102 & $+0.20$ & $+0.03$ & $-0.22$ \\
            103 & $+0.17$ & $+0.11$ & $-0.27$ \\
            104 & $+0.18$ & $-0.03$ & $-0.16$ \\
            105 & $+0.09$ & $+0.09$ & $-0.17$ \\
            \midrule
            Mean & $+0.154$ & $+0.052$ & $-0.208$ \\
            \bottomrule
        \end{tabular}
    \end{table}

    \paragraph{Retrospective pilot-budget check.}
    A concrete starting design for a new target is three matched seeds with
    both arms, giving 300 trajectories per arm. In the existing KaiB panel,
    every three-seed subset preserves the full-panel positive sign for both
    primary contrasts (minimum subset mean $+0.13$ for boost-open and $+0.02$
    for damp-closed); two seeds do not suffice because one damp-closed pair
    averages to zero. For the five arm--arm contrasts whose full-panel intervals exclude zero in
    Fig.~\ref{fig:twostate-control} of the main text, every individual seed
    already has the full-panel sign (per-seed values in
    Tables~\ref{tab:initial-seeds} and~\ref{tab:kaib-seeds}). These are retrospective sign-stability
    calculations, not prospective power guarantees; the five-seed design
    remains the confirmatory default.

    \subsection{Development evidence and the finite-support limitation}\label{app:devhistory}
    ADK is the development system; p00558 and p71447 were exposed during
    development; q18a65 underwent the held-out final controlled-arm
    evaluation. KaiB's response pattern was suggested by an incomplete
    diagnostic and then partially confirmed on disjoint seeds as documented
    above: the prespecified boost-open orientation was supported, while the
    damp-arm orientation was not resolved.
    Earlier development used a steered kernel and an RMSD-based readout.
    Those measurements are retained below because they contain the direct
    interventions on strict stock-zero target basins. They are not pooled
    with the final pure-kernel deposited-label responses.

    \subsubsection{Adenylate kinase development: setup and full steered-kernel results}\label{app:adk}

    \paragraph{Development setup.}
    We sample conformational ensembles of  adenylate kinase
    (ADK, 214 residues, apo sequence) with Boltz-2 (version 2.2.1) using the
    recommended inference settings: 200 sampling steps, physical steering
    potentials enabled, and multiple-sequence alignments from the ColabFold
    server. Every arm in this development subsection therefore differs in
    kernel from the final pure-kernel cohort. Each arm generates 100
    trajectories per random seed; stock and damped arms use seeds
    $\{42,1,2\}$, and boost arms use seed 42. Structures are scored against
    open (4AKE) and closed (1AKE) references by Kabsch-aligned C$\alpha$
    RMSD and TM score. Development basin assignment uses a 3.5~\AA\ RMSD
    threshold, with structures outside both discs labeled intermediate.
    The cross-RMSD between references is 7.67~\AA\ (TM$=0.68$) in the development-era,
    alignment-optimized comparison; under the fixed-correspondence Kabsch alignment used
    by the evaluator (214 shared C$\alpha$ positions), it is 7.13~\AA\
    (Table~\ref{tab:rmsd-radii}). This
    dose-response stock is a distinct development generation from the
    panel-1 screen stock of Table~\ref{tab:p1-master} (whose open, closed,
    and intermediate shares are $0.200$, $0.290$, and $0.510$); the two
    ensembles are reported separately and never pooled.

\begin{figure}[h]
        \centering
        \includegraphics[width=0.75\linewidth]{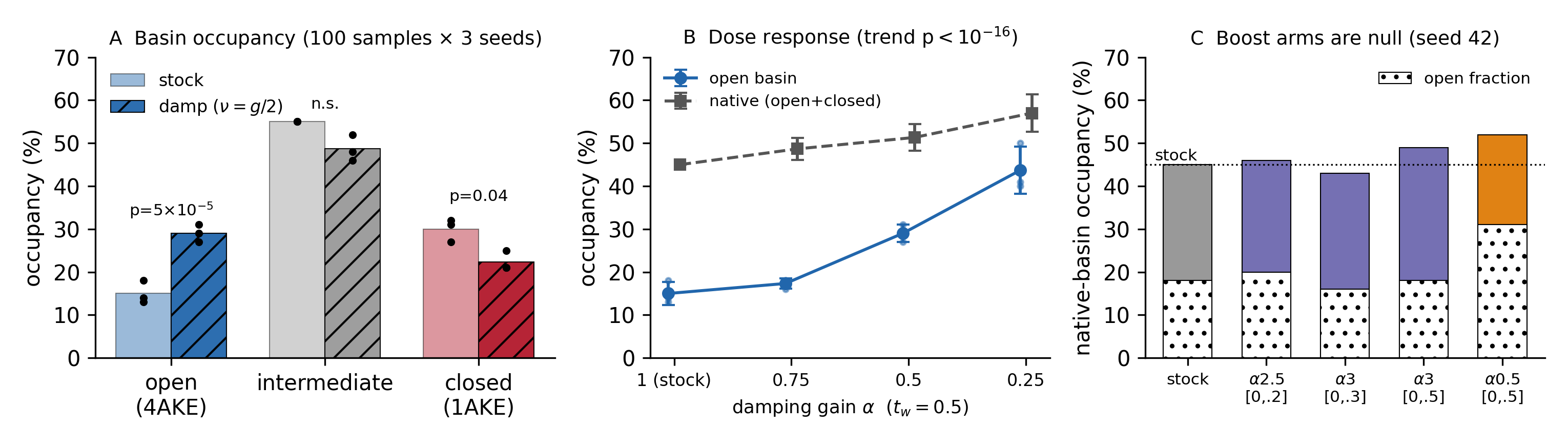}
        \caption{\textbf{Development-era damping redirects ADK ensembles toward the open basin.} These are steered-kernel measurements with the overlapping RMSD readout, not pure-kernel TM-margin cohort results. (A) Basin occupancy for stock and damped ($\alpha=0.5$, $t_w=0.5$) ensembles, 100 trajectories per arm per seed ($n=300$); points show per-seed values. Open-basin occupancy doubles ($p=4.8\times10^{-5}$, two-sided Fisher) and closed-basin occupancy falls ($p=0.04$); the change is replicated in all three seeds. (B) Dose response on $[0,0.5]$: open-basin and native (open$+$closed) occupancy versus damping gain $\alpha$ (mean $\pm$ s.d.\ over three seeds; light points show individual seeds). The trend is monotone in every seed. (C) Boost arms (seed 42) remain at the stock native occupancy (dotted line); hatching marks the open-basin share.}
        \label{fig:adk-damp}
    \end{figure}

    \paragraph{Development results.}
    Table~\ref{tab:adk-full} collects all development-era arms and
    Fig.~\ref{fig:adk-damp} summarizes the response. Under the overlapping
    RMSD readout, exactly $45\%$ of stock trajectories reach a native basin
    in every seed, split $15\%$ open / $30\%$ closed, with $55\%$
    intermediate. Boosting tail noise leaves native occupancy at
    $43$--$49\%$ under these development conditions. Damping on the wide
    window ($t_w=0.5$) instead produces a monotone occupancy response:
    pooled open occupancy rises $15.0\%\to17.3\%\to29.0\%\to43.7\%$ as
    $\alpha$ decreases $1\to0.75\to0.5\to0.25$, with the trend present in
    all three seeds. Closed occupancy falls $30.0\%\to31.3\%\to22.3\%\to13.3\%$.
    Mean C$\alpha$ RMSD to the open reference improves from $5.82$~\AA\ at
    stock to $4.52$~\AA\ at $\alpha=0.25$, while RMSD to the closed reference
    worsens from $3.89$ to $4.60$~\AA. Fold quality is retained: even at
    $\alpha=0.25$, the best model has closed-reference RMSD $0.73$~\AA\ and
    TM score $0.984$.

    \paragraph{Late-window null control.}
    Damping applied to $[0,0.2]$, entirely inside Boltz-2's deterministic
    no-churn region, leaves the ensemble bit-identical to stock for matched
    seeds at $\alpha\in\{0.25,0.5,0.75\}$. The actuator therefore changes
    occupancy only where it actually modifies injected noise. This null is a
    steered-kernel development control and is not counted as a pure-kernel
    cohort measurement.

\begin{table}[h]
        \centering
        \caption{\textbf{ADK ensemble control: full results.} Basin occupancies (\%), mean C$\alpha$ RMSD (\AA), and mean TM-score to the open (4AKE) and closed (1AKE) references. Three-seed rows report pooled values with per-seed ranges in parentheses for basin occupancies (TM-score ranges are given in the text); boost arms use seed 42 ($n=100$). Native $=$ open $+$ closed.}
        \label{tab:adk-full}
        \scriptsize
        \setlength{\tabcolsep}{4pt}
        \begin{tabular}{@{}llcccccccc@{}}
            \toprule
            & & \multicolumn{4}{c}{Basin occupancy (\%)} & \multicolumn{2}{c}{RMSD (\AA)} & \multicolumn{2}{c}{TM-score} \\
            \cmidrule(lr){3-6} \cmidrule(lr){7-8} \cmidrule(lr){9-10}
            Arm & Window & Open & Intermediate & Closed & Native & open & closed & open & closed \\
            \midrule
            Stock & --- & $15.0\ (13$--$18)$ & $55.0\ (55)$ & $30.0\ (27$--$32)$ & $45.0$ & 5.82 & 3.89 & 0.801 & 0.841 \\
            $\alpha=2.5$ & $[0,0.2]$ & 20 & 54 & 26 & 46 & 5.61 & 4.01 & 0.808 & 0.836 \\
            $\alpha=3.0$ & $[0,0.3]$ & 16 & 57 & 27 & 43 & 5.75 & 3.89 & 0.806 & 0.841 \\
            $\alpha=3.0$ & $[0,0.5]$ & 18 & 51 & 31 & 49 & 5.78 & 3.85 & 0.801 & 0.841 \\
            $\alpha=0.75$ & $[0,0.5]$ & $17.3\ (16$--$18)$ & $51.3\ (49$--$54)$ & $31.3\ (28$--$35)$ & $48.7$ & 5.67 & 3.95 & 0.801 & 0.837 \\
            $\alpha=0.5$ & $[0,0.5]$ & $29.0\ (27$--$31)$ & $48.7\ (46$--$52)$ & $22.3\ (21$--$25)$ & $51.3$ & 5.16 & 4.24 & 0.812 & 0.821 \\
            $\alpha=0.25$ & $[0,0.5]$ & $43.7\ (40$--$50)$ & $43.0\ (38$--$46)$ & $13.3\ (12$--$15)$ & $57.0$ & 4.52 & 4.60 & 0.824 & 0.801 \\
            $\alpha=0.25$--$0.75$ & $[0,0.2]$ & \multicolumn{8}{c}{\emph{bit-identical to stock for matched seeds (no-churn region)}} \\
            \bottomrule
        \end{tabular}
    \end{table}

\begin{figure}[h]
        \centering
        \includegraphics[width=0.75\linewidth]{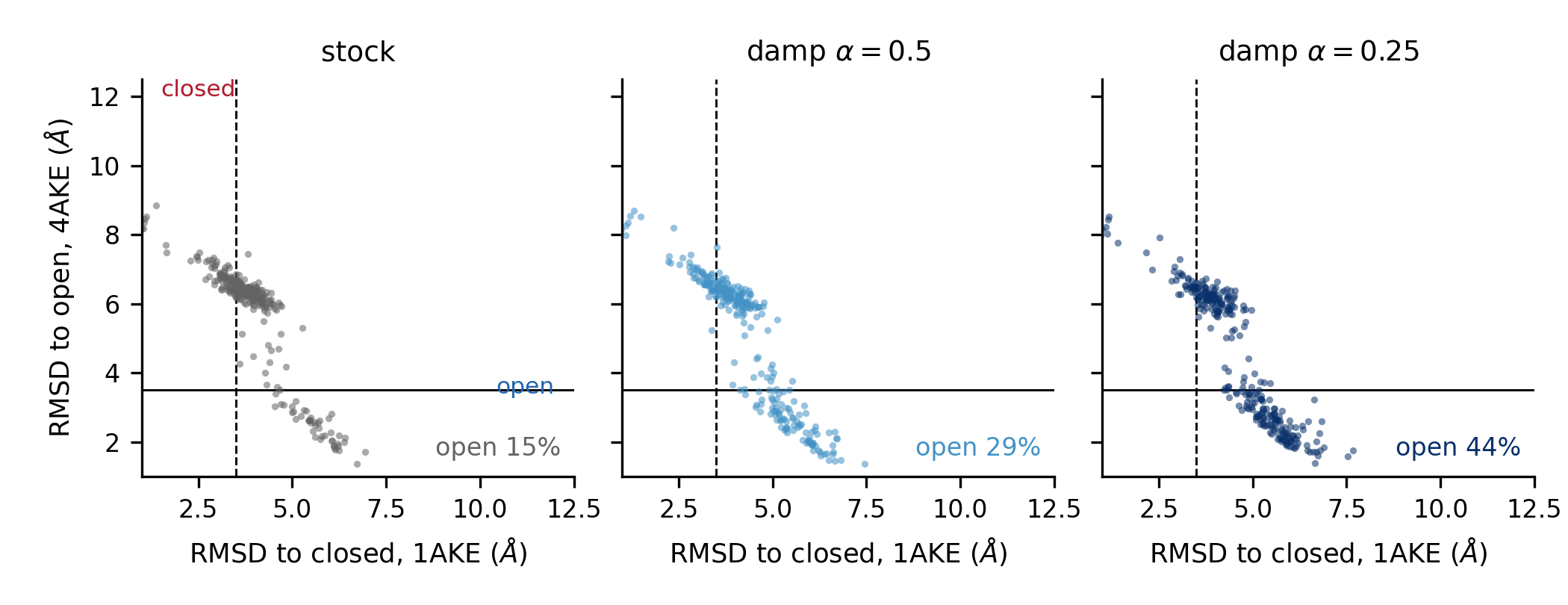}
        \caption{\textbf{Development-era reference-projection view of the damping-induced redistribution.} All panels use the steered kernel and RMSD readout. Each panel shows one arm; each point is one generated trajectory (three seeds pooled, $n=300$ per arm), placed by its C$_\alpha$ RMSD to the closed (1AKE) and open (4AKE) reference structures. Dashed and solid lines mark the $3.5$~\AA\ basin-assignment thresholds used throughout, and the open-basin occupancy of each arm is annotated. The stock ensemble (left) concentrates in the diffuse intermediate region, far from both references. Damping (middle, right) shifts mass downward across the open-basin threshold, monotonically in the gain: open-basin occupancy rises from $15\%$ (stock) to $29\%$ ($\alpha=0.5$) and $44\%$ ($\alpha=0.25$), while closed-basin occupancy falls.}
        \label{fig:adk-projection}
    \end{figure}

    \subsubsection{Development experiments and finite-support evidence}\label{app:development}
    The development campaign comprised separately registered open--closed
    mapping, membrane-transporter stress-test, and fixed-dose experiments.
    Target lists, reference structures, frozen alignments, seeds, endpoints,
    and analysis code were fixed before the corresponding runs; the archive
    pointer is given in Materials and Methods. Each run used 100 trajectories
    per seed and 200 sampling steps, with physical potentials enabled. Screen
    seeds were $\{42,1,2\}$ and arm seeds were $\{42,1,2,7,13\}$. The
    controller was $\nu(t)=\alpha g(t)$ on $[0,0.5]$, with fixed dose ladder
    $\alpha\in\{0.25,0.5,1.5,2.5\}$ plus stock. Development basin assignment
    used Kabsch-aligned C$\alpha$ RMSD, or the fixed TM-score rule for
    fold-switching targets. The complete records are retained in
    Tables~\ref{tab:p1-master}, \ref{tab:p2-master}, and \ref{tab:p3-ladder}.

    \paragraph{Direct evidence from strict stock-zero target basins.}
    Seven intervened development targets had $0/300$ desired-basin labels at
    stock: q9ere7, a0qtt2, p62495, and q9x9p9 in the mapping experiment, and
    T4L, CaM, and Mad2 in the fixed-dose experiment. The one-sided exact 95\%
    upper bound corresponding to $0/300$ is $0.0099$. Each controlled mapping
    arm and each non-stock fixed-dose intervention cell contains 500 trajectories. Six targets had
    $0/500$ target events in every intervention cell, with per-cell upper
    bound $0.0060$. T4L had $1/500$ at $\alpha=1.5$ and $0/500$ at the other
    three doses, giving upper bound $0.0095$ for the nonzero cell. Thus no
    tested intervention produced substantial or sustained recovery, but the
    finite-sample bounds do not establish zero reachability
    (Table~\ref{tab:absent-basin}). RfaH is not counted: its stock record has
    $1/300$ target labels ($0.003$ rounded), with $3/500$ and $1/500$ in the
    two intervention arms. q9x9p9 is included only in the steered-kernel development account; it is excluded from the pure-kernel analysis at the alignment gate.

    \begin{table}[h]
        \centering
        \caption{\textbf{Interventions on strict stock-zero target basins.} Every stock count is $0/300$. The intervention column reports the largest target-basin count in any arm/dose cell; all cells have $N=500$. The final column is the exact one-sided 95\% Clopper--Pearson upper bound for the displayed intervention cell, $B^{-1}_{0.95}(k+1,N-k)$, with no pooling across arms or doses. Six targets have zero events in every cell; T4L's displayed count occurs only at $\alpha=1.5$. Source measurements appear in Tables~\ref{tab:p1-master} and~\ref{tab:p3-ladder}. RfaH is excluded because its stock target count is $1/300$. These finite-sample outcomes do not establish physical inaccessibility.}
        \label{tab:absent-basin}
        \scriptsize
        \setlength{\tabcolsep}{4pt}
        \begin{tabular}{@{}llll@{}}
            \toprule
            Target & Stock target count & Maximum intervention count & One-sided 95\% upper bound \\
            \midrule
            q9ere7 & $0/300$ & $0/500$ & 0.0060 \\
            a0qtt2 & $0/300$ & $0/500$ & 0.0060 \\
            p62495 & $0/300$ & $0/500$ & 0.0060 \\
            q9x9p9 & $0/300$ & $0/500$ & 0.0060 \\
            T4L    & $0/300$ & $1/500$ at $\alpha=1.5$ & 0.0095 \\
            CaM    & $0/300$ & $0/500$ & 0.0060 \\
            Mad2   & $0/300$ & $0/500$ & 0.0060 \\
            \bottomrule
        \end{tabular}
    \end{table}

\begin{table}[h]
        \centering
        \caption{\textbf{Open--closed mapping experiment: full record.} Stock basin occupancies
        (300 models, 3 seeds), screen verdict, diagnosed-arm and
        contra-arm shifts with two-sided Fisher $p$ (5 arm seeds), and
        stock reachability. OC23-large is the primary stratum;
        OC23-small and MS15 rows are descriptive by registration; ADK
        is a development row. The ADK row is the panel-1 screen stock
        ($0.200/0.290/0.510$), a development generation distinct from
        the ADK dose-response stock of Table~\ref{tab:adk-full}
        ($0.150/0.300/0.550$); the two ensembles are not pooled.}
        \label{tab:p1-master}
        \scriptsize
        \setlength{\tabcolsep}{3.5pt}
        \begin{tabular}{@{}lllllll@{}}
            \toprule
            Target & Stratum & Stock ref1/ref2/inter & Verdict & ctrl $\Delta$ ($p$) & contra $\Delta$ ($p$) & Reachability \\
            \midrule
            p31133  & oc23-large & 0.007/0.993/0.000 & boost $\alpha{=}2.5$ & $-0.007$ (0.14) & $-0.005$ (0.56) & both reachable \\
            a0qtt2  & oc23-large & 0.000/0.257/0.743 & damp $\alpha{=}0.5$ & $+0.000$ (1.0) & $+0.000$ (1.0) & ref1 unreachable (2.74$>$2.07) \\
            q9ere7  & oc23-large & 0.000/0.000/1.000 & damp $\alpha{=}0.5$ & $+0.000$ (1.0) & $+0.000$ (1.0) & both unreachable \\
            p62495  & oc23-large & 0.000/0.000/1.000 & damp $\alpha{=}0.5$ & $+0.000$ (1.0) & $+0.000$ (1.0) & both unreachable \\
            q5f9m1  & oc23-large & 0.513/0.487/0.000 & indeterminate & --- & --- & both reachable \\
            q18a65  & oc23-large & 0.090/0.840/0.070 & healthy & \multicolumn{2}{l}{no harm: $+0.084$ (1.0) / $+0.024$ (0.88)} & both reachable \\
            a6uvt1  & oc23-large & 0.950/0.007/0.043 & ceiling & --- & --- & both reachable \\
            q7dau8  & oc23-small & 0.240/0.747/0.013 & boost $\alpha{=}2.5$ & $+0.306$ ($1.1{\times}10^{-17}$) & $+0.252$ ($9.7{\times}10^{-13}$) & both reachable \\
            p71447  & oc23-small & 0.027/0.827/0.147 & boost $\alpha{=}2.5$ & $-0.005$ (0.81) & $+0.083$ ($9.3{\times}10^{-6}$) & both reachable \\
            q9z4n6  & oc23-small & 0.043/0.847/0.110 & boost $\alpha{=}2.5$ & $-0.023$ (0.078) & $+0.051$ ($8.2{\times}10^{-3}$) & both reachable \\
            q53w80  & oc23-small & 0.410/0.000/0.590 & indeterminate & --- & --- & ref2 unreachable \\
            q9ss90  & oc23-small & 0.210/0.670/0.120 & healthy & --- & --- & both reachable \\
            q9x9p9  & oc23-small & 0.000/0.813/0.187 & boost $\alpha{=}2.5$ & $+0.000$ (1.0) & $+0.000$ (1.0) & ref1 unreachable (1.22$>$0.88) \\
            p00558  & oc23-small & 0.767/0.177/0.057 & boost $\alpha{=}2.5$ & $+0.083$ ($7.0{\times}10^{-3}$) & $-0.091$ ($1.9{\times}10^{-4}$) & both reachable \\
            p40131  & oc23-large & 0.100/0.643/0.257 & healthy & \multicolumn{2}{l}{harm flag: $-0.036$ ($p{=}0.045$) / $-0.014$ (0.29)} & both reachable \\
            RfaH    & ms15       & 0.003/0.923/0.073 & boost $\alpha{=}2.5$ & $+0.003$ (1.0) & $-0.001$ (1.0) & ref1 unreachable (9.19$>$3.50) \\
            ADK     & dev        & 0.200/0.290/0.510 & indeterminate & --- & --- & both reachable \\
            \bottomrule
        \end{tabular}%
        
    \end{table}

    \paragraph{Membrane-transporter stress test (13 evaluated holdout targets).}
    Population: the registered TP16 holdout (16 targets; mfsd2a\_out
    and aac3\_out excluded at the pre-screen fetch gate, alignment
    identities 0.77 and 0.78). Table~\ref{tab:p2-master} gives the full record.
    All seven diagnosed targets failed the reach gate, so the
    registered efficacy and sign-law endpoints had zero eligible
    members (frozen power rule) and are inconclusive by design. The
    no-harm endpoint ran on the three healthy targets:
    slc1a1\_out (ctrl $+0.000$, $p{=}1.0$; contra $+0.006$, $p{=}1.0$),
    melb (ctrl $-0.002$, $p{=}0.625$; contra $-0.002$, $p{=}0.625$),
    and a5u30\_003247 (ctrl $-0.014$, $p{=}0.037$; contra $+0.000$,
    $p{=}1.0$)---one marginal flag of three. The a5u30 case is a
    boundary artifact of the frozen decision tree, disclosed per the
    registration: its stock ensemble sits at 100\% expected-state
    occupancy, so any fluctuation is downward, and it escaped the
    ceiling verdict only because the tree nests the ceiling check
    inside the collapsed-ensemble branch while a5u30's ensemble is not
    collapsed (4.46\,\AA\ mean pairwise C$\alpha$ RMSD). The registered
    diagnostic D1 found over-diffuse phenotypes tracking chain length
    (Spearman $\rho=+0.81$) rather than reference-pair geometry
    ($\rho=+0.05$; group comparison $p=0.58$).

\begin{table}[h]
        \centering
        \caption{\textbf{Membrane-transporter stress test: full TP16 holdout record.} Stock
        basin occupancies (ref1 $=$ inward, ref2 $=$ outward; 300
        models, 3 seeds), screen verdict, and reach-gate outcome (best
        stock C$\alpha$ RMSD to expected-state reference vs basin
        radius).}
        \label{tab:p2-master}
        \scriptsize
        \setlength{\tabcolsep}{3.5pt}
        \begin{tabular}{@{}llllll@{}}
            \toprule
            Target & Stock ref1/ref2/inter & Verdict & Reach gate \\
            \midrule
            tm\_0287          & 0.000/0.000/1.000 & damp $\alpha{=}0.5$  & abstained (4.58$>$2.81) \\
            wlab\_out         & 0.000/0.003/0.997 & damp $\alpha{=}0.5$  & abstained (11.46$>$3.50) \\
            tt\_c0976         & 0.000/0.003/0.997 & damp $\alpha{=}0.5$  & abstained (4.02$>$2.98) \\
            cyme\_cmd148c\_out & 0.000/0.003/0.997 & damp $\alpha{=}0.5$ & abstained (4.63$>$3.30) \\
            tm\_0287v2        & 0.000/0.180/0.820 & damp $\alpha{=}0.5$  & abstained (4.83$>$3.04) \\
            pf0708            & 0.000/1.000/0.000 & boost $\alpha{=}2.5$ & abstained (5.13$>$2.68) \\
            slc39             & 0.000/1.000/0.000 & boost $\alpha{=}2.5$ & abstained (5.94$>$3.10) \\
            murj              & 0.243/0.497/0.260 & indeterminate & both reachable; no arms (protocol) \\
            slc1a1\_out       & 0.000/1.000/0.000 & healthy & no-harm arms: unharmed \\
            a5u30\_003247     & 1.000/0.000/0.000 & healthy & no-harm arms: flagged ($-0.014$, $p{=}0.037$) \\
            melb              & 1.000/0.000/0.000 & healthy & no-harm arms: unharmed \\
            mdfa              & 1.000/0.000/0.000 & ceiling & no intervention (protocol) \\
            ptsg              & 1.000/0.000/0.000 & ceiling & no intervention (protocol) \\
            \bottomrule
        \end{tabular}
    \end{table}

    \paragraph{Fixed-dose evidence and limits of the finite-support observation.}
    Table~\ref{tab:p3-ladder} reports the complete per-dose occupancy record.
    The strict stock-zero targets CaM and Mad2 have zero target events at
    every dose: $0/300$ at the $\alpha=1$ stock setting and $0/500$ at each
    intervention dose. T4L has $0/300$ at stock and $0/500$ at every
    intervention dose except $\alpha=1.5$, where the observed mean $0.002$
    corresponds to exactly $1/500$ trajectories; its
    one-sided exact 95\% upper bound is $0.0095$. XCL1 and KaiB, in contrast,
    show strong dose responses from interior stock occupancy. GlnBP shows
    that nonzero occupancy alone is not sufficient: its target basin is
    populated at stock ($0.017$), yet the high-minus-low-gain change is only
    $+0.008$. XCL1 illustrates the same boundary across kernels and readouts: its populated ref1 (open) basin responds strongly in this steered-kernel record, while its empty closed basin has zero labels in every arm of the pure-kernel TM follow-up; the two observations concern different basins of the same target and are mutually consistent.

    \paragraph{Direct pure-kernel XCL1 follow-up.}
    We therefore completed the direct XCL1 test rather than leaving the
    steered-kernel/RMSD cohort as a surrogate. Existing pure-kernel damp and
    boost panels were reused without modification, and supplemental stock on
    seeds 7 and 13 completed five matched pairs $\{42,1,2,7,13\}$, with 100
    trajectories per arm and seed. Closed labels occurred $0/500$ times in
    stock, $0/500$ under damping, and $0/500$ under boosting. The corresponding
    exact one-sided 95\% Clopper--Pearson upper bound is $0.0059736$ for each
    cell, and every arm--stock closed contrast is zero on every seed. The same
    zero closed counts hold at every one of the 25 prespecified TM
    threshold--margin grid points (Table~\ref{tab:xcl1-sensitivity}). This is a
    finite-sample non-detection under the tested pure-kernel protocol, not zero
    probability, physical inaccessibility, or validation of a universal
    seven-target boundary. Open/intermediate redistribution remains present:
    the deposited-label mean open/closed/intermediate occupancies are
    $0.640/0.000/0.360$ (stock), $0.528/0.000/0.472$ (damp), and
    $0.752/0.000/0.248$ (boost), so the absent closed-basin endpoint is not
    equated with absence of all control response.

\begin{table}[h]
        \centering
        \caption{\textbf{Dose-response experiment: per-dose ref1 occupancy} (mean $\pm$
        s.d.\ across seeds; $\alpha=1$ has 3 seeds, other doses 5;
        $n=100$ trajectories per dose--seed point).}
        \label{tab:p3-ladder}
        \scriptsize
        \setlength{\tabcolsep}{4pt}
        \begin{tabular}{@{}lccccccc@{}}
            \toprule
            $\alpha$ & T4L & CaM & GlnBP & Mad2 & XCL1 & MBP & KaiB \\
            \midrule
            0.25 & 0.000 & 0.000 & 0.010 & 0.000 & $0.432\pm0.022$ & 1.000 & $0.438\pm0.040$ \\
            0.50 & 0.000 & 0.000 & 0.012 & 0.000 & $0.512\pm0.034$ & 1.000 & $0.464\pm0.061$ \\
            1.00 & 0.000 & 0.000 & 0.017 & 0.000 & $0.640\pm0.046$ & 1.000 & $0.713\pm0.155$ \\
            1.50 & 0.002 & 0.000 & 0.008 & 0.000 & $0.694\pm0.022$ & 1.000 & $0.654\pm0.034$ \\
            2.50 & 0.000 & 0.000 & 0.018 & 0.000 & $0.764\pm0.053$ & 1.000 & $0.706\pm0.021$ \\
            \bottomrule
        \end{tabular}
    \end{table}

    \paragraph{Post-hoc synthesis.}
    The finite-support interpretation was formulated after unblinding the
    development record and is therefore post-hoc. Across seven strict
    stock-zero targets, six had $0/500$ desired-basin events in every
    intervention cell and T4L had one isolated $1/500$ cell. Per-cell
    one-sided exact 95\% upper bounds were $0.0060$ for zero cells and
    $0.0095$ for the T4L cell; the $0/300$ stock audits have upper bound
    $0.0099$. RfaH is excluded because its stock target count is $1/300$.
    
\end{document}